\documentclass[3p,times,authoryear]{elsarticle}
\usepackage[utf8]{inputenc}
\usepackage{amsmath,amsfonts,amssymb}
\usepackage{graphicx,xcolor,booktabs,multirow,array,placeins}
\usepackage[protrusion=true,expansion=false]{microtype}
\usepackage{algorithm}
\usepackage[noend]{algpseudocode}
\usepackage[colorlinks=true,linkcolor=blue,citecolor=blue,urlcolor=blue]{hyperref}
\makeatletter
\g@addto@macro\UrlBreaks{\do\a\do\b\do\c\do\d\do\e\do\f\do\g\do\h\do\i\do\j\do\k\do\l\do\m\do\n\do\o\do\p\do\q\do\r\do\s\do\t\do\u\do\v\do\w\do\x\do\y\do\z\do\A\do\B\do\C\do\D\do\E\do\F\do\G\do\H\do\I\do\J\do\K\do\L\do\M\do\N\do\O\do\P\do\Q\do\R\do\S\do\T\do\U\do\V\do\W\do\X\do\Y\do\Z}
\makeatother
\algrenewcommand\algorithmicrequire{\textbf{Input:}}
\algrenewcommand\algorithmicensure{\textbf{Output:}}
\newcommand{\runin}[1]{\par\noindent\textbf{#1:}\ }
\newcommand{\cellstack}[1]{\begin{tabular}[c]{@{}c@{}}#1\end{tabular}}
\newtheorem{proposition}{Proposition}
\newtheorem{theorem}{Theorem}
\newtheorem{lemma}{Lemma}
\newtheorem{corollary}{Corollary}
\newtheorem{remark}{Remark}
\journal{Engineering Applications of Artificial Intelligence}
\newcommand{\ReachMixedCompositeRate}{60.0\%}
\newcommand{\ReachMixedCompositeExecution}{4.00}
\newcommand{\ReachMixedCompositePlanning}{5.80}
\newcommand{\ReachMixedCompositeTotal}{9.86}
\newcommand{\ReachMixedHaRate}{0.0\%}
\newcommand{\ReachMixedCcmacRate}{92.0\%}
\newcommand{\ReachMixedCcmacCollision}{0.0\%}
\newcommand{\ReachMixedCcmacMaxExecution}{3.47}
\newcommand{\ReachMixedCcmacExecution}{3.07}
\newcommand{\ReachMixedPooledJointRate}{72.0\%}
\newcommand{\ReachMixedPooledJointCollision}{6.0\%}
\newcommand{\ReachMixedPooledJointExecution}{3.25}
\newcommand{\ReachMixedPriorityRate}{90.0\%}
\newcommand{\ReachMixedPriorityMaxExecution}{5.93}
\newcommand{\ReachMixedPriorityPlanning}{58.24}
\newcommand{\ReachMixedPriorityTotal}{61.33}
\newcommand{\ReachMixedUncoordinatedRate}{94.0\%}
\newcommand{\ReachMixedUncoordinatedMaxExecution}{8.23}
\newcommand{\ReachCubeCompositePlanning}{23.84}
\newcommand{\ReachCubeCompositeTotal}{27.08}
\newcommand{\ReachCubeCcmacRate}{73.8\%}
\newcommand{\ReachCubeCcmacCollision}{3.8\%}
\newcommand{\ReachCubeCcmacExecution}{3.90}
\newcommand{\ReachCubeOrderedJointRate}{40.0\%}
\newcommand{\ReachCubeOrderedJointCollision}{7.5\%}
\newcommand{\ReachCubeOrderedJointGain}{33.8}
\newcommand{\ReachCubeOrderedJointExecution}{4.92}
\newcommand{\ReachCubePooledJointRate}{35.0\%}
\newcommand{\ReachCubePooledJointGain}{38.8}
\newcommand{\ReachCubePooledJointExecution}{4.18}
\newcommand{\ReachCubePriorityPlanning}{40.70}
\newcommand{\ReachCubePriorityTotal}{43.99}
\newcommand{\ReachOverlapCompositePlanning}{25.01}
\newcommand{\ReachOverlapCcmacRate}{73.8\%}
\newcommand{\ReachOverlapCcmacCollision}{1.3\%}
\newcommand{\ReachOverlapCcmacExecution}{3.87}
\newcommand{\ReachOverlapOrderedJointRate}{35.0\%}
\newcommand{\ReachOverlapPooledJointRate}{31.3\%}
\newcommand{\ReachOverlapPooledJointCollision}{6.3\%}
\newcommand{\ReachOverlapPriorityPlanning}{41.14}
\newcommand{\ReachCcmacMaxCollision}{3.8\%}
\newcommand{\ReachCubeSuccess}{\ReachCubeCcmacRate}
\newcommand{\ReachCubePooledSuccess}{\ReachCubePooledJointRate}
\newcommand{\ReachCubeOrderedSuccess}{\ReachCubeOrderedJointRate}
\newcommand{\ReachMixedSuccess}{\ReachMixedCcmacRate}
\newcommand{\ReachMixedPooledSuccess}{\ReachMixedPooledJointRate}
\newcommand{\ReachMixedCompositeSuccess}{\ReachMixedCompositeRate}
\newcommand{\ReachMixedPrioritySuccess}{\ReachMixedPriorityRate}
\newcommand{\ReachMixedUncoordinatedSuccess}{\ReachMixedUncoordinatedRate}
\newcommand{\ReachCubeExecution}{\ReachCubeCcmacExecution}
\newcommand{\ReachMixedExecution}{\ReachMixedCcmacExecution}
\makeatletter
\def\ps@pprintTitle{%
  \let\@oddhead\@empty\let\@evenhead\@empty
  \def\@oddfoot{\footnotesize\itshape Preprint submitted to Engineering Applications of Artificial Intelligence\hfil}%
  \let\@evenfoot\@oddfoot}
\makeatother
\hypersetup{pdftitle={Coordinated Multi-Arm Action Chunks with Factorized Actors and Joint Critics},pdfauthor={Abderraouf Maoudj, Brahim Brahmi, Abdelhadi Aouaichia, Abdelaziz Khater, Azhar Aulia Saputra, Anton Royanto Ahmad, Mouad Boumediene}}
\begin{document}
\begin{frontmatter}
\title{Coordinated Multi-Arm Action Chunks with Factorized Actors and Joint Critics}
\author[ircimr]{Abderraouf Maoudj}
\ead{abderraouf.maoudj@kfupm.edu.sa}
\author[ircimr,ee]{Brahim Brahmi}
\ead{brahim.brahmi@kfupm.edu.sa}
\author[ircimr]{Abdelhadi Aouaichia\corref{cor1}}
\ead{abdelhadi.aouaichia@kfupm.edu.sa}
\author[ircimr]{Abdelaziz Khater}
\ead{abdelaziz.khater@kfupm.edu.sa}
\author[kobe]{Azhar Aulia Saputra}
\ead{azhar@port.kobe-u.ac.jp}
\author[ircimr]{Anton Royanto Ahmad}
\ead{anton.ahmad@kfupm.edu.sa}
\author[kd]{Mouad Boumediene}
\ead{mouadboumediene@yahoo.fr}
\affiliation[ircimr]{organization={Interdisciplinary Research Center for Intelligent Manufacturing and Robotics, King Fahd University of Petroleum \& Minerals},
            city={Dhahran},
            postcode={31261},
            country={Saudi Arabia}}
\affiliation[ee]{organization={Department of Electrical Engineering, King Fahd University of Petroleum \& Minerals},
            city={Dhahran},
            postcode={31261},
            country={Saudi Arabia}}
\affiliation[kobe]{organization={Graduate School of System Informatics, Kobe University},
            city={Kobe},
            country={Japan}}
\affiliation[kd]{organization={KongeDrones ApS},
            country={Denmark}}
\cortext[cor1]{Corresponding author.}
\begin{abstract}
Kitting, assembly, and sorting cells place several robot arms in one workspace to raise throughput and save floor space, and every arm must reach its target without collision. Yet sampling-based planners compute full collision-free paths before any arm moves, a costly search when each arm's safe command depends on the others' future motion, and learned joint-output actors that pool all arms into one embedding must infer which command belongs to which arm. As its artificial-intelligence contribution, this work presents Coordinated Chunking for Multi-Arm Control (CC-MAC), a reinforcement-learning controller in which one shared flow-matching actor writes each arm's commands from that arm's state and its geometry toward each teammate. The actor proposes team action chunks (short command sequences for every arm), and task, coordination, and safety critics, trained from demonstrations and online experience, select the best. With order-invariant critics, relabeling the arms permutes the selected chunk, as our analysis predicts and trained controllers confirm. The engineering application is the coordinated motion of industrial arms that share one workcell. Extensive simulated reaching and pick-and-place evaluations show markedly higher full-team success than joint-output actors receiving the same centralized state, without the planners' path search before motion. A controller trained in a digital twin also transfers successfully to a physical dual-arm Meca500 cell. These results mark a step toward learned multi-arm cells coordinated one team chunk at a time.
\end{abstract}
\end{frontmatter}

\section{Introduction}

Coordinating several robot arms in one workspace raises the throughput of assembly and sorting cells: asynchronous planning and execution sped up the execution of many long-horizon LEGO assembly tasks by $48\%$ compared with sequential planning~\citep{huang2025apex}, and reinforcement-learned picking strategies for multi-robot waste sorting reached up to $16\%$ higher picking rates than a combinatorial game-theory approach in simulation and were validated on a two-robot sorting station~\citep{jermann2024efficient}. In a shared-bin kitting cell, for example, four arms reach toward their own parts in one tote at the same time, and each arm's next motion must leave room for its neighbors. Such cells are difficult to control reliably. The composite configuration space grows with the number of arms, and the arms are coupled through collisions, shared objects, common placement regions, and timing constraints. Classical sampling-based planners, including bidirectional rapidly exploring random tree (RRT) variants such as RRT-Connect, remain effective for many single-query problems~\citep{kuffner2000rrtconnect}. In tightly coupled multi-arm scenes, however, planning becomes expensive because a safe command for one arm may depend on the future motion of the others~\citep{shaoul2024xecbs}.

\begin{figure}[!t]
\centering
\includegraphics[width=0.5\textwidth]{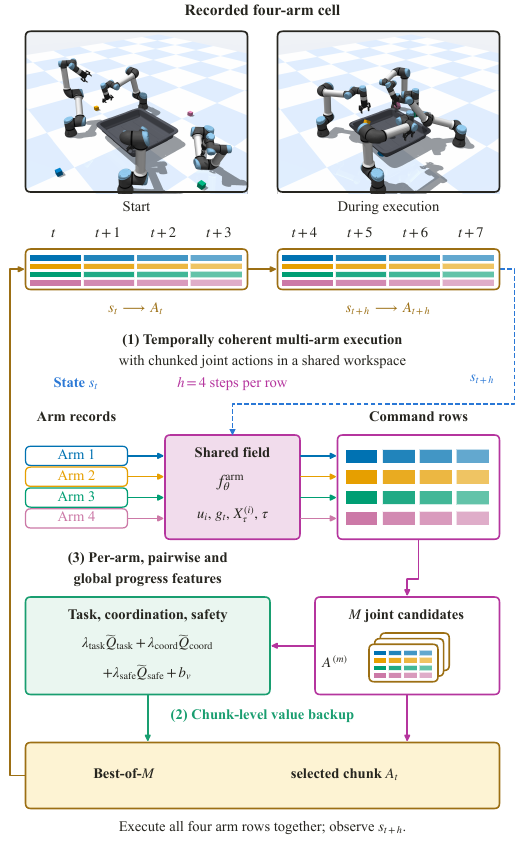}
\caption{\textbf{CC-MAC executes the best of several arm-aligned team chunks:} From state $s_t$, the factorized actor draws candidate joint chunks; task, coordination, and safety critics score each one; and the selected chunk $A_t$ runs for $h$ steps. Labels (1)--(3) mark chunked execution, value backup, and team features.}
\label{fig:overview}
\end{figure}

Reinforcement learning already serves industrial manipulation, for example in force-controlled peg-in-hole assembly~\citep{gai2024localconnection} and in zero-shot transfer of simulation-trained manipulator policies to physical robots~\citep{guittalopez2025sicgan}. Decentralized learned planners predict each arm's next waypoint from local observations~\citep{ha2020decentralized}. Q-chunking instead learns values over short action sequences and selects among candidate chunks~\citep{li2025qchunking}. Extending chunked control to several arms requires the actor to associate commands with arms and the critic to evaluate their complete motion.

We hypothesize that keeping each arm's record aligned with its command row makes coordinated chunks easier to learn than pooling the records before predicting the whole team chunk. Coordinated Chunking for Multi-Arm Control (CC-MAC) uses one shared conditional-flow field for all arm rows, conditioned on local records, directed-pair geometry, and team progress. Task, coordination, and safety critics rank intact team candidates (Fig.~\ref{fig:overview}). Independent row noise supplies proposals; their state context and common score supply coordination. The reaching and pick-and-place headline controllers use flat critics; the critic comparison evaluates invariant scoring, which extends the actor's relabeling symmetry to the selected chunk.

We evaluate this design in three settings, from simulated reaching to a physical cell. Simulated four-arm reaching compares CC-MAC with learned joint-output actors that receive the same centralized state and with sampling-based planners given the task waypoints. A pick-and-place variant adds grasping, transport, and release, and supports component ablations, team-size scaling, pose perturbations, and separation filtering. A two-arm controller trained only in a digital twin then runs on a physical dual-arm Meca500 cell with a shared fixture and tote. In both simulated settings, arm-aligned proposals with joint ranking raise full-team success over joint-output actors, and in all three settings one learned query selects each team chunk instead of a full path search.

The contributions are as follows.
\begin{itemize}
\item \textbf{Arm-aligned proposals with joint selection:} A shared flow field generates per-arm command rows for joint ranking, tested against joint-output actors in reaching and pick-and-place (Figs.~\ref{fig:reach-actors} and~\ref{fig:ceil-headline}).
\item \textbf{Relabeling properties of proposals and selection:} We prove proposal equivariance, conditional row factorization, invariant scoring, and selected-proposal equivariance under their architectural premises, tested by trained-controller relabeling (Fig.~\ref{fig:pick-symmetry}).
\item \textbf{Chunk-aligned learning:} Demonstration and online replay train the actor and component critics with common episode boundaries and a shared bootstrap chunk, tested through component controls (Fig.~\ref{fig:internal-baselines}).
\item \textbf{Physical transfer:} A two-arm controller trained only in a digital twin reaches fixture and shared-tote targets on a dual-Meca500 cell, with an independent monitor checking every executed chunk (Fig.~\ref{fig:meca500-physical}).
\end{itemize}

The remainder of this paper is organized as follows. Section~\ref{sec:related-work} reviews multi-arm planning, multi-agent learning, and chunked flow policies. Section~\ref{sec:formulation} formulates centralized chunked control, Section~\ref{sec:methodology} presents CC-MAC, and Section~\ref{sec:theory} states its relabeling properties. Section~\ref{sec:exp-design} describes the experimental setup, Section~\ref{sec:experiments} reports and discusses the results, and Section~\ref{sec:conclusion} concludes. The appendices contain the proofs (\ref{app:proofs}), implementation details (\ref{app:implementation}), and the complete reaching and pick-and-place measurements (\ref{app:reaching} and~\ref{app:pick}).

\section{Related work}
\label{sec:related-work}
\subsection{Multi-arm motion planning}
Sampling-based planning searches configuration space with collision checks, as in RRT-Connect~\citep{kuffner2000rrtconnect}. CBS-MP resolves conflicts between continuous robot paths~\citep{solis2021cbsmp}, and experience-based search reuses paths generated during multi-arm planning~\citep{shaoul2024xecbs}. Diffusion-guided planning generates arm trajectories and resolves inter-arm collisions~\citep{parimi2025dgmap}; multi-robot diffusion planning composes single-robot models with search~\citep{shaoul2025mmd}. These methods compute geometric paths for a query. CC-MAC learns task-level chunk values and replans from task feedback.

\subsection{Shared policies and centralized critics}
The decentralized planner of \citet{ha2020decentralized} predicts each arm's waypoint from local observations; Latent Theory of Mind uses decentralized diffusion for cooperative manipulation~\citep{he2025latenttom}. Parameter sharing pools experience across agents~\citep{gupta2017sharing}, while centralized permutation-equivariant policies preserve agent correspondence~\citep{xu2025cpe}. Deep Sets provides symmetric pooling~\citep{zaheer2017deepsets}, and permutation-invariant critics evaluate matched state--action records~\citep{liu2020pic}. MADDPG uses centralized action-conditioned critics~\citep{lowe2017maddpg}, MAPPO optimizes cooperative policies~\citep{yu2022mappo}, and QMIX combines agent values monotonically~\citep{rashid2018qmix}. In multi-robot formation navigation, intrinsic-motivation rewards coordinate the exploration of jointly trained policies~\citep{fu2025intrinsic}. CC-MAC shares an arm-level proposal field and decomposes a centralized joint-chunk critic by reward channel; the ordered joint actor controls for access to the complete ordered observation.

\subsection{Action chunks and flow policies}
ACT predicts action chunks for bimanual manipulation~\citep{zhao2023act}, and Diffusion Policy generates action sequences by conditional denoising~\citep{chi2023diffusion}. Flow matching fits a vector field between noise and data~\citep{lipman2023flow}; Q-chunking combines temporally extended value backups with best-of-candidate selection~\citep{li2025qchunking}. ReinFlow fine-tunes flow policies online~\citep{zhang2025reinflow}, while actor--critic learning directly optimizes continuous chunks~\citep{yang2026ac3}. Multi-agent Coordination via Flow Matching distills offline joint behavior into decentralized policies~\citep{lee2026macflow}, and Collaborative Flow Policy Guidance adapts execution-time objectives~\citep{jose2026cfpg}. Flow-Opt refines generated multi-robot trajectories with a safety filter~\citep{idoko2026flowopt}; flow-matching co-generation couples contact formations and trajectories~\citep{shaoul2025gco}. CC-MAC combines arm-aligned flow proposals, intact joint-candidate ranking, and reward-bearing replay; under invariant scoring, selection follows arm relabeling (Theorem~\ref{thm:selected}).

\section{Problem formulation}
\label{sec:formulation}
\subsection{Centralized chunked control}
We model multi-arm manipulation as a centralized control problem over $N$ manipulators with chunk horizon $h$ that share a workspace and interact through geometry, collisions, and task coupling. Although the plant contains multiple arms, the controller observes the full joint state and emits one joint command. Task performance is evaluated within an episode budget $T_{\max}$ using the sparse return
\begin{equation}
J_{\mathrm{eval}}(\pi) = \mathbb{E}_{\pi}\!\left[\sum_{t=0}^{T_{\max}-1}\gamma^t r_t^{\mathrm{sparse}}\right],
\label{eq:overall-objective}
\end{equation}
where $\pi$ is the control policy, $\gamma$ is the discount factor, and $r_t^{\mathrm{sparse}}$ rewards task completion and penalizes collisions. Training fits discounted continuation values for the dense reward components introduced below. The terminal task predicate specifies full-team completion within the decision budget $T_{\max}$: reaching uses end-effector target envelopes, and the pick-and-place variant uses object destinations.

The controller's task interface comprises per-arm task features $x_{\mathrm{task}}^{(i)}$, team-progress features, a terminal success predicate, and task, coordination, and safety reward channels; demonstrations enter its training procedure. The reaching evaluation uses per-arm end-effector targets and first-reach progress. The pick-and-place instantiation uses grasp and destination geometry, joint-increment and gripper commands, placed-object count, arm--arm collision termination, and a placed-count curriculum. For this manipulation variant, the sparse reward is
\begin{align}
r_t^{\mathrm{sparse}}
={}&
\Delta n_t^{\mathrm{place}}
+
\beta_c\,n_t^{\mathrm{req}}\,\mathbb{I}[n_t^{\mathrm{place}} \ge n_t^{\mathrm{req}}] \nonumber\\
&+
\beta_f\,\mathbb{I}[n_t^{\mathrm{place}} = N]
+
\beta_{\mathrm{col}}\,\mathbb{I}[\text{collision}],
\label{eq:sparse-reward}
\end{align}
Here $\Delta n_t^{\mathrm{place}}$ counts newly placed objects, $\beta_c$ and $\beta_f$ weight stage and full-team completion, and $\beta_{\mathrm{col}}$ weights collisions. Dense task, coordination, and safety rewards train the critics (\ref{app:rewards}).

\runin{Chunk boundaries and episode termination}
For each reward component $u\in\{\mathrm{task},\mathrm{coord},\mathrm{safe}\}$, let $T_e\leq T_{\max}$ be the observed episode-end boundary after decision time $t$, induced by stage success, collision, or the fixed cap, and define
\begin{equation}
\begin{aligned}
L_t&=\min(h,T_e-t),\\
w_{t,k}&=\mathbb I[k<L_t],\quad k=0,\ldots,h-1.
\end{aligned}
\label{eq:chunk-prefix}
\end{equation}
Here $\mathbb I[\cdot]$ is the indicator function and $c_t^+$ is the stored continuation. Stage completion and collisions terminate an episode. A generation prefix $v_{t,k}=\mathbb I[k<\min(h,T_{\max}-t)]$ is fixed before proposal noise is drawn. This separates prospective generation inputs from the observed replay prefix $w_t$.

\subsection{Typed observations, actions, and arm relabeling}
\label{sec:structured-spaces}
\runin{Arm record}
At environment step $t$, arm $i \in \{1,\dots,N\}$ contributes a typed observation
\begin{equation}
o_t^{(i)} = \left[x^{(i)}_{\mathrm{prop},t},\; x^{(i)}_{\mathrm{task},t},\; x^{(i)}_{\mathrm{stat},t}\right],
\label{eq:arm-observation}
\end{equation}
with proprioceptive, task, and binary status widths $14$, $24$, and $3$. These comprise joint positions and velocities, gripper state and previous command; end-effector and object poses, task offsets, and lift height; and attachment, placement, and lift flags. \ref{app:observation} gives every field and dimension.

\runin{Directed pairs}
For every \emph{ordered} arm pair $(i,j)$ with $i\neq j$, the centralized observation includes a directed pairwise relation feature
\begin{equation}
\rho_t^{i\leftarrow j} =
\left[p^{(i)}_{\mathrm{ee},t} - p^{(j)}_{\mathrm{ee},t},\;
\left\|p^{(i)}_{\mathrm{ee},t} - p^{(j)}_{\mathrm{ee},t}\right\|_2\right] \in \mathbb{R}^{4}.
\label{eq:pair-feature}
\end{equation}
The arrow notation fixes the sign of the displacement: the vector points from arm $j$ to arm $i$. The arm relabeling of Eq.~\eqref{eq:relabeling-action} preserves this ordered-pair convention.
\runin{Progress record}
The global progress vector is
\begin{equation}
c_t =
\left[
\frac{n_t^{\mathrm{place}}}{N},\;
\frac{n_t^{\mathrm{att}}}{N},\;
\frac{n_t^{\mathrm{req}}}{N},\;
1 - \frac{t}{T_{\max}}
\right] \in \mathbb{R}^{4}.
\label{eq:global-feature}
\end{equation}
Here $n_t^{\mathrm{place}}$ and $n_t^{\mathrm{att}}$ are the numbers of placed objects and of objects attached to grippers, and $n_t^{\mathrm{req}}$ is the number of objects required by the current curriculum stage (Sec.~\ref{sec:training}). Writing the arm-record width as $p$, the full centralized observation is
\begin{equation}
s_t = \left(\{o_t^{(i)}\}_{i=1}^{N},\; \{\rho_t^{i\leftarrow j}\}_{i\neq j},\; c_t\right),
\label{eq:full-state}
\end{equation}
with total dimension $Np + 4N(N{-}1) + 4$.

\runin{Actions and chunks}
The one-step action of arm $i$ is
\begin{equation}
a_t^{(i)} = \left[\Delta q_t^{(i)},\; u_{g,t}^{(i)}\right] \in [-1,1]^7,
\label{eq:per-arm-action}
\end{equation}
where $\Delta q_t^{(i)} \in [-1,1]^6$ is a normalized joint increment and $u_{g,t}^{(i)} \in [-1,1]$ is the gripper command. The joint primitive action is
\begin{equation}
a_t = \left[a_t^{(1)},\dots,a_t^{(N)}\right] \in [-1,1]^{7N},
\label{eq:joint-action}
\end{equation}
and the chunked controller operates on
\begin{equation}
A_t = \left[a_t,\; a_{t+1},\dots,a_{t+h-1}\right] \in [-1,1]^{7Nh}.
\label{eq:chunk-action}
\end{equation}

\runin{Arm relabeling}
For the relabeling analysis, the same chunk is written in arm-row form as
\begin{equation}
A_t=\left(A_t^{(1)},\ldots,A_t^{(N)}\right)
\in\left([-1,1]^{7h}\right)^N,
\label{eq:arm-row-chunk}
\end{equation}
with a fixed coordinate permutation between this form and the time-major vector of Eq.~\eqref{eq:chunk-action}. For $\sigma\in S_N$, the symmetric group of arm permutations, define $(P_\sigma A)^{(i)}=A^{(\sigma^{-1}(i))}$ and relabel arm and directed-pair records by the same rule,
\begin{equation}
(P_\sigma\rho)^{i\leftarrow j}
=\rho^{\sigma^{-1}(i)\leftarrow\sigma^{-1}(j)}.
\label{eq:relabeling-action}
\end{equation}
The global record, candidate indices, and the prefix mask remain fixed. This group action changes record and action indices at fixed physical geometry. Each arm record carries joint states and world-frame end-effector and object features; mounting effects enter implicitly through these relationships rather than through explicit base-pose fields.

\subsection{Reward channels}
Dense training rewards measure task progress, parallel and balanced progress, and close approaches and collisions. Task progress combines object-to-bin, end-effector-to-object, and lift-height increments with grasp, lift, placement, stage-completion, and full-team bonuses. Coordination uses simultaneous progress and the slowest arm's progress; an inactive arm reduces the available bonus. Safety combines end-effector separation and arm--arm collision penalties with negative coefficients. \ref{app:rewards} gives the shaping equations and coefficients, which instantiate the common reward channels used by the chunk-aligned backup.

\section{Method}
\label{sec:methodology}
\subsection{Controller loop and architecture}
\begin{figure*}[!t]
    \centering
    \makebox[\textwidth][c]{\includegraphics[width=\textwidth]{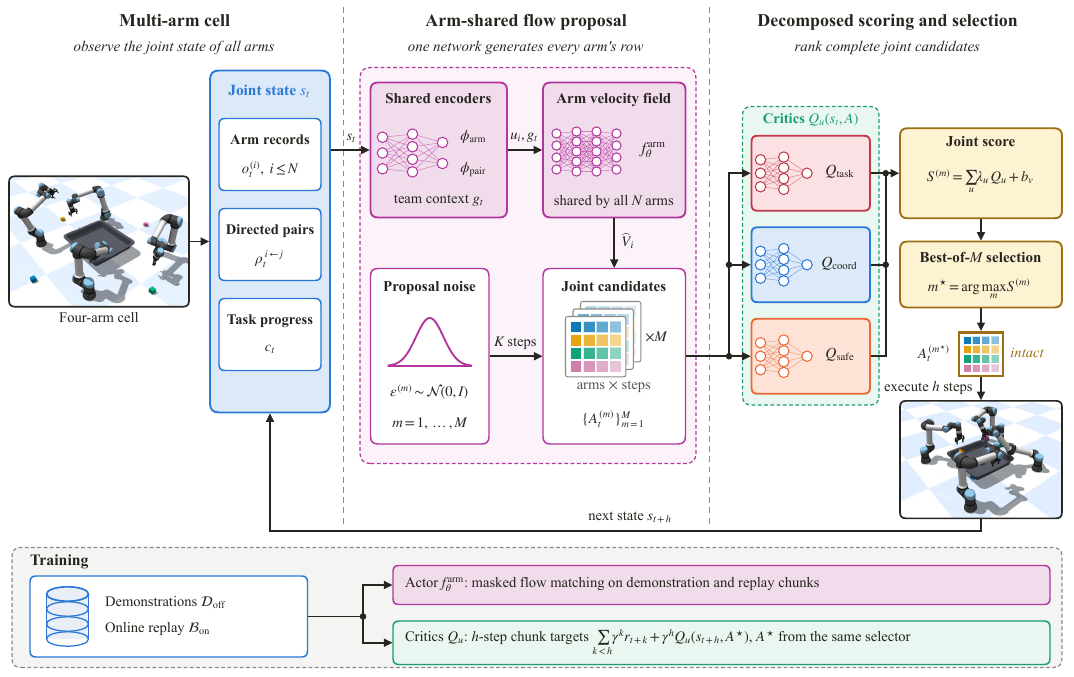}}
    \caption{\textbf{CC-MAC architecture:} Shared encoders and per-arm flow fields turn $M$ noise samples into joint chunks; critics rank candidates for $h$-step execution (Sec.~\ref{sec:invariant-critic}). Critics take the flat form in the main comparisons and the invariant form in the critic comparison. Bottom: flow-matching and chunk-critic training.}
    \label{fig:architecture}
\end{figure*}

Let $M$ denote the number of candidate chunks, $K$ the integration-step count, $\theta$ the actor parameters, and $\phi$ the critic parameters. At each chunk boundary, the controller receives the centralized observation $s_t$, generates and scores joint action chunks, and executes the valid prefix of the highest-scoring candidate open-loop. Its learned input--output maps are
\begin{equation}
\begin{aligned}
 (s_t,x_\tau,\tau)&\longmapsto \hat v\in\mathbb R^{7Nh},\\
 (s_t,A_t)&\longmapsto Q_u(s_t,A_t)\in\mathbb R,
\end{aligned}
\end{equation}
where $x_\tau$ is a chunk state at flow time $\tau\in[0,1]$, $\hat v$ is its predicted velocity, and $u\in\{\mathrm{task},\mathrm{coord},\mathrm{safe}\}$. The factorized actor and component critics are learned networks; the best-of-$M$ selector returns one intact candidate (Fig.~\ref{fig:architecture}).

\subsection{Shared row encoders and symmetric pooling}
\label{sec:encoders}
Shared multilayer perceptrons (MLPs) map each arm's proprioceptive, task, and status features to an arm descriptor,
\begin{equation}
z_t^{(i)}=\phi_{\mathrm{arm}}([\phi_{\mathrm{kin}}(x_{\mathrm{prop},t}^{(i)}),
\phi_{\mathrm{task}}(x_{\mathrm{task},t}^{(i)}),x_{\mathrm{stat},t}^{(i)}])\in\mathbb R^{128}.
\label{eq:arm-latent}
\end{equation}
For every ordered arm pair $i\neq j$, the directed relative end-effector geometry is encoded with the same pair network
\begin{equation}
e_t^{i\leftarrow j} = \phi_{\mathrm{pair}}\!\left(\rho_t^{i\leftarrow j}\right)\in\mathbb{R}^{64}.
\label{eq:pair-latent}
\end{equation}
Because $\phi_{\mathrm{pair}}$ is shared across all $N(N{-}1)$ ordered pairs, encoding cost grows quadratically in the number of arms but the parameter count is constant.

Following Deep Sets~\citep{zaheer2017deepsets}, symmetric summaries retain team information:
\begin{align}
\bar z_t &= \frac{1}{N}\sum_{i=1}^{N} z_t^{(i)}, &
z_t^{\max} &= \max_{i=1,\dots,N} z_t^{(i)}, \\
\bar e_t &= \frac{1}{N(N{-}1)}\sum_{i\neq j} e_t^{i\leftarrow j}, &
e_t^{\max} &= \max_{i\neq j} e_t^{i\leftarrow j}.
\end{align}
These summaries and the global record form the team context; each arm descriptor remains aligned with its action row.

\subsection{Factorized actor and sampler}
\label{sec:factorized-actor}
The shared arm-indexed field maps each arm's record to its command row. Let $\mathcal R$ re-index the time-major chunk into arm rows,
\begin{equation}
X_\tau = \mathcal{R}(x_\tau) \in \mathbb{R}^{N\times 7h},\qquad
X_\tau^{(i)} = \bigl[x^{(i)}_{\tau,0},\dots,x^{(i)}_{\tau,h-1}\bigr],
\label{eq:chunk-reshape}
\end{equation}
where $\mathcal R$ transposes the $h\times N\times7$ coordinates. Using its own shared encoders from Eqs.~\eqref{eq:arm-latent}--\eqref{eq:pair-latent}, the actor forms the arm-local context
\begin{equation}
u_t^{(i)}
=
\left[
z_t^{(i)},\;
\operatorname*{mean}_{j:j\neq i} e_t^{i\leftarrow j},\;
\max_{j:j\neq i} e_t^{i\leftarrow j}
\right],
\label{eq:arm-local-context}
\end{equation}
and a single \emph{team context} computed from the symmetric summaries,
\begin{equation}
g_t = \phi_{\mathrm{team}}\!\left([\bar z_t,\; z_t^{\max},\; \bar e_t,\; e_t^{\max},\; c_t]\right),
\qquad
g_t\in\mathbb{R}^{256},
\label{eq:team-context}
\end{equation}
which is broadcast across arms. The per-arm vector field is then generated by a single weight-shared head $f_\theta^{\mathrm{arm}}$ applied $N$ times,
\begin{equation}
\hat V^{(i)} = f_\theta^{\mathrm{arm}}\!\left(u_t^{(i)},\; g_t,\; X_{\tau}^{(i)},\; \tau\right),
\qquad
\hat V^{(i)} \in \mathbb{R}^{7h},
\label{eq:factor-forward}
\end{equation}
and the joint velocity is recomposed by the inverse re-indexing, which interleaves the per-arm factors time step by time step,
\begin{equation}
\begin{aligned}
\hat v &= \mathcal{R}^{-1}\!\bigl([\hat V^{(1)};\dots;\hat V^{(N)}]\bigr) \in \mathbb{R}^{7Nh},\\
\hat v_k &= \bigl[\hat V^{(1)}_k,\dots,\hat V^{(N)}_k\bigr],
\end{aligned}
\label{eq:factor-recompose}
\end{equation} so that $\hat v$ has the time-major layout of Eq.~\eqref{eq:flattened-chunk}.

For masked conditional flow matching~\citep{lipman2023flow}, define the prefix mask for any step prefix $a$ by
\begin{equation}
m(a)=a\otimes\mathbf1_{7N},\qquad m_t=m(w_t),
\label{eq:expanded-prefix-mask}
\end{equation}
where $\otimes$ is the Kronecker product and $\mathbf1_{7N}$ is the all-ones vector, and $\odot$ denotes elementwise multiplication. The replay target is the stored chunk
\begin{equation}
x_1 = \mathrm{vec}(A_t) \in \mathbb{R}^{7Nh}.
\label{eq:flattened-chunk}
\end{equation}

The noise state, interpolation, and target field use
\begin{equation}
\begin{aligned}
\epsilon&\sim\mathcal N(0,I),\quad \tau\sim\mathcal U(0,1),\quad x_0=\epsilon,\\
x_\tau&=(1-\tau)x_0+\tau x_1,\\
v^\star&=x_1-x_0.
\end{aligned}
\label{eq:interpolated-state}
\end{equation}
The actor takes the structured state $s_t$, the interpolation point $x_\tau$, and the flow time $\tau$, and predicts a velocity in chunk space:
\begin{equation}
\hat v = F_{\theta}\!\left(s_t,\;x_{\tau},\;\tau\right).
\label{eq:actor-forward}
\end{equation}
The shared per-arm field defines $F_{\theta}$ through Eqs.~\eqref{eq:factor-forward}--\eqref{eq:factor-recompose}. For a minibatch of $B$ replay chunks, the objective weights the valid prefix and averages over the fixed chunk tensor:
\begin{equation}
\mathcal{L}_{\mathrm{flow}}
=
\frac{1}{7NhB}
\sum_{b=1}^{B}\sum_{k=0}^{h-1}
w_{b,k}\left\|\hat v_{b,k}-v^\star_{b,k}\right\|_2^2 .
\label{eq:flow-loss}
\end{equation}

At execution, the prefix mask $m_t^{\mathrm{gen}}=m(v_t)$ is fixed before fresh noise is drawn. The sampler integrates $M$ complete candidates with $K$ Euler steps:
\begin{align}
A_0^{(m)} &= m_t^{\mathrm{gen}}\odot\epsilon^{(m)}, \qquad \epsilon^{(m)} \sim \mathcal{N}(0,I), \\
A_{\ell+1}^{(m)}
&=
m_t^{\mathrm{gen}}\odot\left[A_{\ell}^{(m)} + \frac{1}{K}
F_{\theta}\!\left(s_t,A_{\ell}^{(m)},\frac{\ell}{K}\right)\right],
\label{eq:flow-euler}
\end{align}
For $\ell=0,\ldots,K-1$, projection yields $A^{(m)}=m_t^{\mathrm{gen}}\odot\operatorname{clip}(A_K^{(m)},-1,1)$, so the executed proposal is the integrated state rather than its predicted velocity.
The actor update uses flow matching; best-of-$M$ selection~\citep{li2025qchunking} mediates value-based improvement by choosing interaction chunks that enter replay and shape subsequent flow updates. At fixed horizon and feature widths, shared modules give an actor parameter count independent of $N$ and an output of $7h$ per shared call, while the number of shared calls and the quadratic directed-pair work grow with team size (Fig.~\ref{fig:factorized-actor}).

\subsection{Decomposed critics, invariant scoring, and selection}
\label{sec:invariant-critic}
We maintain three centralized chunk critics:
\begin{equation}
Q_{\mathrm{task}}^{(e)}(s_t, A_t), \quad
Q_{\mathrm{coord}}^{(e)}(s_t, A_t), \quad
Q_{\mathrm{safe}}^{(e)}(s_t, A_t),
\label{eq:decomposed-critics}
\end{equation}
where $e=1,\dots,E$, with $E=2$ independently parameterized ensemble members, and $u \in \{\mathrm{task},\mathrm{coord},\mathrm{safe}\}$. The invariant critic conditions each shared row encoder on the corresponding arm-action row. Following the shared-embedding and symmetric-pooling construction of Deep Sets and permutation-invariant centralized critics~\citep{zaheer2017deepsets,liu2020pic}, it forms
\begin{align}
h_{u,i}^{(e)}
&=\eta_u^{(e)}\!\left([o_t^{(i)},A_t^{(i)}]\right), \\
r_{u,ij}^{(e)}
&=\zeta_u^{(e)}\!\left(
[o_t^{(i)},o_t^{(j)},\rho_t^{i\leftarrow j},A_t^{(i)},A_t^{(j)}]\right),
\quad i\ne j,
\label{eq:critic-row-embeddings}
\end{align}
and concatenates the pooled features in a fixed order,
\begin{align}
z_u^{(e)}(s_t,A_t)={}&\left[c_t,\;
\operatorname*{mean}_{i}h_{u,i}^{(e)},\;
\operatorname*{max}_{i}h_{u,i}^{(e)},\right.\nonumber\\
&\left.\hspace{12mm}
\operatorname*{mean}_{i\ne j}r_{u,ij}^{(e)},\;
\operatorname*{max}_{i\ne j}r_{u,ij}^{(e)},\;N\right],\\
Q_u^{(e)}(s_t,A_t)&=q_u^{(e)}\!\left(z_u^{(e)}(s_t,A_t)\right).
\label{eq:symmetric-joint-critic}
\end{align}
Here $\eta_u^{(e)}$ and $\zeta_u^{(e)}$ are the shared arm and directed-pair row encoders, $q_u^{(e)}$ is the output network, and the maxima are coordinatewise.
Each reward component has separate critic networks, each receiving the full joint state and chunk. The invariant construction retains matched state--action rows before pooling.
The ensemble score uses a fixed ensemble reducer $\mathcal A_e$:
\begin{equation}
\widetilde Q_u(s_t,A_t)=\mathcal A_e\,Q_u^{(e)}(s_t,A_t).
\label{eq:critic-aggregate}
\end{equation}
The total chunk score is then:
\begin{align}
Q_{\mathrm{tot}}(s_t, A_t)
={}&
\lambda_{\mathrm{task}}\widetilde Q_{\mathrm{task}}(s_t, A_t)
+
\lambda_{\mathrm{coord}}\widetilde Q_{\mathrm{coord}}(s_t, A_t) \nonumber\\
&+
\lambda_{\mathrm{safe}}\widetilde Q_{\mathrm{safe}}(s_t, A_t),
\label{eq:total-q}
\end{align}
which is a weighted scoring function rather than a separate parameterized network. For a fixed continuation policy $\pi$, a common discount and episode boundary, and integrable discounted returns, linearity of expectation gives $Q^{\pi}_{\sum_u\lambda_u r^u}(s,A)=\sum_u\lambda_u Q^{\pi}_{r^u}(s,A)$; the same bootstrap chunk is therefore used for all component targets. We adopt the additive convention with positive weights in the selector and place the sign of the safety contribution in the reward itself: in the safety reward of Eq.~\eqref{eq:safety-reward} the close-approach and collision coefficients are negative, so unsafe chunks receive a lower safety score.
The selection bias is computed from the motion coordinates exactly as follows. Let $d_{\mathrm{mot}}=6$, let $v_k\in\{0,1\}$ be the generation prefix, and define
\begin{equation}
\bar e_{i,v}
=\frac{\displaystyle\sum_{k=0}^{h-1}v_k
\left\|A_{k,1:d_{\mathrm{mot}}}^{(i)}\right\|_2}
{\displaystyle\max\!\left(\sum_{k=0}^{h-1}v_k,1\right)}.
\label{eq:per-arm-selection-effort}
\end{equation}
Thus each valid step contributes the Euclidean norm of the six joint-motion commands, the temporal mean is formed per arm, and the gripper coordinate is excluded. The selection bias is
\begin{equation}
b_v(A) = -\,\beta_{\mathrm{sel\text{-}bal}}\,\mathrm{Var}_{i}\!\left(\bar e_{i,v}\right)
+ \beta_{\mathrm{sel\text{-}act}}\min_{i}\bar e_{i,v}.
\label{eq:selection-bias}
\end{equation}
The same expression, with each run's coefficients, scores execution and target-network candidates. For current generation prefix $v_t$, the executed chunk is the smallest-index maximizer
\begin{equation}
\begin{aligned}
A_t^\star&=A_t^{(m^*)},\\
m^*&=\min\operatorname*{arg\,max}_{m \in \{1,\dots,M\}}
\left[Q_{\mathrm{tot}}(s_t,A_t^{(m)})+b_{v_t}(A_t^{(m)})\right],
\end{aligned}
\label{eq:best-of-m}
\end{equation}
    and the best-of-$M$ selector in Fig.~\ref{fig:architecture} is a rule rather than an additional learned module. A flat critic encodes the state with a pooled encoder $\psi_u$ and concatenates the ordered chunk,
\begin{equation}
Q_{u,\mathrm{flat}}^{(e)}(s_t,A_t)=g_u^{(e)}\!\left(\left[\psi_u(s_t),\operatorname{vec}(A_t)\right]\right),
\label{eq:flat-critic}
\end{equation}
where $g_u^{(e)}$ is a scalar output network; its ranking can therefore depend on arm order. With the invariant critic of Eq.~\eqref{eq:symmetric-joint-critic}, Eqs.~\eqref{eq:critic-invariance} and~\eqref{eq:selection-bias} give the invariant selection score
\begin{equation}
\begin{aligned}
S(s,A;v)&=Q_{\mathrm{tot}}(s,A)+b_v(A),\\
S(P_\sigma s,P_\sigma A;v)&=S(s,A;v).
\end{aligned}
\label{eq:invariant-selection-score}
\end{equation}
State-derived arm and team contexts incorporate teammate geometry even when proposal noise is conditionally independent across rows. The best-of-$M$ selector ranks complete joint draws, and maximum-score selection can induce dependence among the selected arm commands. For the uncoupled proposal and independent candidate noises, fixed re-pairing of independently generated rows preserves the candidate law. The mechanism is state-conditioned proposal support followed by joint ranking; its completion probability remains bounded by the availability of suitable joint draws.

\subsection{Chunk-aligned value backup}
\label{sec:value-backup}
The observed replay prefix in Eq.~\eqref{eq:chunk-prefix} aligns every reward component with executed transitions. Cumulative rewards and targets are
\begin{align}
R_t^u &= \sum_{k=0}^{h-1}w_{t,k}\gamma^k r_{t+k}^u,
\label{eq:chunk-reward}\\
y_t^u &= R_t^u + \gamma^{L_t}c_t^+
\operatorname{stopgrad}\!\left[
\widetilde Q_u^{-}\!\left(s_{t+L_t},A_{t+L_t}^{\star,-}\right)
\right],
\label{eq:critic-target}
\end{align}
where $\operatorname{stopgrad}$ blocks gradient flow through the bootstrap value and $\widetilde Q_u^{-}$ applies the fixed ensemble reducer $\mathcal A_e$ to target critics updated by Polyak averaging. Target candidates use the next generation prefix
\begin{equation}
v^+_{t,k}=c_t^+\,
\mathbb I\!\left[k<\min\!\left(h,T_{\max}-(t+L_t)\right)\right].
\label{eq:next-prefix}
\end{equation}
The mask uses known time-to-cap and the stored continuation without consulting an outcome after the bootstrap state. The replay prefix aligns rewards, the bootstrap state, and flow-loss weights with the stored episode end.
Target networks generate candidates
\begin{equation}
\{\tilde A^{(m)}_{t+L_t}\}_{m=1}^{M} \sim \pi_{\theta^-}(\cdot\mid s_{t+L_t},v_t^+),
\label{eq:target-candidates}
\end{equation}
and apply the same selection rule: $A_{t+L_t}^{\star,-}=\Pi_M^-(s_{t+L_t},\epsilon_{1:M};v_t^+)$, with actor and critic target parameters $(\theta^-,\phi^-)$ and the same selection bias. Every component target therefore uses the same bootstrap chunk and episode boundary.
\begin{equation}
\mathcal{L}_{Q}
=
\sum_{u \in \{\mathrm{task},\mathrm{coord},\mathrm{safe}\}}
\frac{1}{E}\sum_{e=1}^{E}
\mathbb{E}\!\left[
\delta_H\!\left(Q_u^{(e)}(s_t, A_t), y_t^u\right)
\right],
\label{eq:critic-loss}
\end{equation}
where $\delta_H$ is the Huber loss. This backup propagates task, coordination, and safety information across an entire chunk rather than a single primitive action.

\subsection{Training from demonstrations and online experience}
\label{sec:training}
The implementation extends released Q-chunking~\citep{li2025qchunking}. A fixed successful-demonstration set $\mathcal D_{\mathrm{off}}$ initializes replay $\mathcal B_{\mathrm{on}}$, which then receives online transitions. A placement-count curriculum advances by
\begin{equation}
\begin{gathered}
n_{\mathrm{req}} \leftarrow \min\!\left(N,\; n_{\mathrm{req}}+1\right)\\
\text{once}\quad \frac{1}{|W|}\sum_{e \in W} \mathbb{I}\!\left[\text{success}_e\right] \ge \theta_c ,
\end{gathered}
\label{eq:curriculum-schedule}
\end{equation}
where $W$ is the current stage's recent-outcome window. The requirement starts at $n_{\mathrm{req}}=1$; a minimum stage duration and threshold $\theta_c$ govern advancement.
At each chunk boundary the system either executes a demonstrator chunk with probability $p_{\mathrm{exp}}(u)$, where $u$ counts online interaction steps, or samples a policy chunk via \eqref{eq:flow-euler} and adds Gaussian exploration noise with standard deviation $\sigma_{\mathrm{exp}}(u)$. Training batches are drawn by sampling each chunk independently from a time-varying two-source mixture:
\begin{equation}
\xi \sim \mathcal{M}(u):
\quad
\begin{cases}
\xi \sim \mathcal{D}_{\mathrm{off}} & \text{with probability } \beta_{\mathrm{demo}}(u),\\
\xi \sim \mathcal{B}_{\mathrm{on}} & \text{with probability } 1-\beta_{\mathrm{demo}}(u),
\end{cases}
\label{eq:batch-mixture}
\end{equation}
Actor and critic parameters are separate: the actor follows $\nabla_\theta\mathcal L_{\mathrm{flow}}$, while critic ranking changes executed actions and replay. Algorithm~\ref{alg:ccmac} gives the loop; Table~\ref{tab:training-settings} and \ref{app:schedules} give the replay capacity, schedules, and training settings.

\begin{algorithm}[!t]
\caption{Joint-chunk learning and selection: Demonstration pretraining initializes actor and component critics; online interaction alternates joint-chunk execution, mixed replay updates, and competence-based curriculum advancement using shared episode boundaries.}
\label{alg:ccmac}
\begin{algorithmic}[1]
\Require demonstrations $\mathcal D_{\mathrm{off}}$, replay $\mathcal B_{\mathrm{on}}\leftarrow\mathcal D_{\mathrm{off}}$, $h,K,M$, offline updates $S_{\mathrm{off}}$, stage window $W$, threshold $\theta_c$, minimum $W_{\min}$
\State Initialize actor, component critics, and their target copies
\For{$S_{\mathrm{off}}$ offline updates}
\State Sample within-episode replay prefixes from demonstrations
\State Update critics by \eqref{eq:critic-loss} and actor by \eqref{eq:flow-loss}; Polyak-average targets
\EndFor
\For{each online episode}
\State Reset at requirement $n_{\mathrm{req}}$ with stage perturbations
\While{the episode continues}
\State At an empty queue, fix generation prefix $v_t$; choose a demonstrator chunk with probability $p_{\mathrm{exp}}(u)$, otherwise sample via \eqref{eq:flow-euler}, select via \eqref{eq:best-of-m}, add exploration, and clip
\State Execute the next valid command; increment interaction count $u$; store state, action, component rewards, and boundary status
\State Sample a mixed chunk batch by \eqref{eq:batch-mixture}; update actor, critics, and targets
\EndWhile
\State Append outcome to $W$; when the minimum and threshold hold, advance by \eqref{eq:curriculum-schedule} and clear $W$
\EndFor
\end{algorithmic}
\end{algorithm}

\section{Theoretical properties}
\label{sec:theory}
The statements below concern the inference-time proposal and selection maps at fixed trained parameters, for finite $N\ge2$ and $h,K,M\ge1$, with every network map finite, deterministic, and measurable, and with identities read in exact real arithmetic. Each statement names the architectural conditions it uses.

\subsection{Proposal properties}
\begin{proposition}[noise-conditioned proposal equivariance]\label{prop:equivariance}
Let the arm and directed-pair encoders share weights across their records, with their embeddings pooled symmetrically, so that, under the relabeling of Eq.~\eqref{eq:relabeling-action}, the arm-local and team contexts $u_i(s)$ and $g(s)$ of Eqs.~\eqref{eq:arm-local-context} and~\eqref{eq:team-context} satisfy $u_i(P_\sigma s)=u_{\sigma^{-1}(i)}(s)$ and $g(P_\sigma s)=g(s)$. Let one shared field $f_\theta^{\mathrm{arm}}(u_i(s),g(s),X_\tau^{(i)},\tau)$, as in Eq.~\eqref{eq:factor-forward}, evolve each row $i$ from that row alone, and let masking by the generation prefix $v$, fixed before the noise is drawn, and clipping to $[-1,1]$ act on each row separately. Then the deterministic $K$-step sampler $G_\theta$ of Eq.~\eqref{eq:flow-euler} satisfies
\begin{equation}
G_\theta(P_\sigma s,P_\sigma\epsilon;v)
=P_\sigma G_\theta(s,\epsilon;v).
\label{eq:proposal-equivariance}
\end{equation}
Here $P_\sigma$ consistently relabels the state and the noise rows.
\end{proposition}
\runin{Proof sketch} Shared contexts, masked Euler steps, and projection preserve the relabeling at every integration step; the full induction is given in \ref{app:prop1}.

\begin{proposition}[conditional product law of the factorized proposal]\label{prop:product}
For the displayed architecture with $N\ge2$, let $d=7h$ and fix an observed state $s$, a generation prefix
$v\in\{0,1\}^h$, and trained parameters $\theta$.
Let $\mu_\theta(\cdot\mid s,v)$ denote the fresh-noise sampling
kernel of one candidate before best-of-$M$ selection.
Assume:
\begin{enumerate}
\renewcommand{\theenumi}{P2.\arabic{enumi}}
\renewcommand{\labelenumi}{(\theenumi)}
\item $N,h,K$ are positive finite integers, and $\theta,s,v$ are
fixed before drawing the proposal noise.

\item The contexts $u_i(s)$ and $g(s)$ are deterministic measurable
functions of $s$. The finite, Borel measurable map
$f_\theta^{\mathrm{arm}}$ receives only these contexts, its own
evolving action row, and the prescribed flow time.

\item With
\[
D_v=\operatorname{diag}(v\otimes\mathbf1_7),
\]
sampling uses
\begin{align*}
X_{i,0}&=D_v\epsilon^{(i)},\\
X_{i,\ell+1}
&=D_v\Bigl[X_{i,\ell}+\frac1K\\
&\qquad f_\theta^{\mathrm{arm}}
\left(u_i(s),g(s),X_{i,\ell},\frac{\ell}{K}\right)\Bigr],
\end{align*}
for $0\le\ell<K$, followed by
\[
A^{(i)}=D_v\operatorname{clip}(X_{i,K},-1,1).
\]
This recursion contains all inference-time randomness.

\item The noise rows $\epsilon^{(1)},\ldots,\epsilon^{(N)}$
are independent under these fixed sampling inputs, with respective
Borel probability laws $\nu_1,\ldots,\nu_N$ on $\mathbb R^d$.
The implemented Gaussian sampler takes
$\nu_i=\mathcal N(0,I_d)$.
\end{enumerate}
Then there are row laws $\mu_{\theta,i}(\cdot\mid s,v)$ satisfying
\begin{equation}
\mu_\theta(\mathrm dA\mid s,v)
=
\bigotimes_{i=1}^N
\mu_{\theta,i}(\mathrm dA^{(i)}\mid s,v).
\label{eq:conditional-product}
\end{equation}
These laws may differ across arms.
Independent, identically distributed copies of the complete noise
array produce independent, identically distributed joint candidates.
\end{proposition}

The statement concerns fresh proposals conditional on a generation prefix, which is determined from information available at the decision, such as the time remaining to the episode cap. A replay prefix records a subsequently observed episode end and can depend on the actions, so Proposition~\ref{prop:product} applies to the prospective sampling inputs of condition (P2.1). The proof, by measurable rowwise pushforwards, is given in \ref{app:prop2}.

\subsection{Invariant scoring and selected-proposal equivariance}
\begin{proposition}[invariance of the action-conditioned joint critic]\label{prop:critic}
Let the critic of Eq.~\eqref{eq:symmetric-joint-critic} use arm and directed-pair encoders shared across records, matched state--action rows, symmetric pooling, and a fixed output map. Then, for $N\ge2$, every component $u$, ensemble member $e$, and arm permutation $\sigma$ acting as in Eq.~\eqref{eq:relabeling-action}, the critic satisfies
\begin{equation}
Q_u^{(e)}(P_\sigma s,P_\sigma A)=Q_u^{(e)}(s,A).
\label{eq:critic-invariance}
\end{equation}
Mean and minimum ensemble reductions both preserve Eq.~\eqref{eq:critic-invariance}.
\end{proposition}
\runin{Proof sketch} Consistent relabeling preserves the multisets of arm and directed-pair embeddings, and symmetric pooling preserves their summaries; the proof is given in \ref{app:prop3}.

\begin{lemma}[invariance of the selection score]\label{lem:selection-score}
Under the conditions of Proposition~\ref{prop:critic}, with a fixed measurable ensemble reducer and fixed component weights, and with the selection bias of Eq.~\eqref{eq:selection-bias} computed from the generation prefix and symmetric arm statistics, the selection score satisfies Eq.~\eqref{eq:invariant-selection-score}. Thus candidate ranking depends on the joint command and the physical arm records under consistent relabeling.
\end{lemma}
\runin{Proof sketch} The weighted critic sum is invariant by Proposition~\ref{prop:critic}, and relabeling permutes the per-arm efforts of Eq.~\eqref{eq:per-arm-selection-effort}, whose variance and minimum are symmetric; the proof is given in \ref{app:lemma1}.

\begin{theorem}[equivariance of the selected-proposal map]\label{thm:selected}
Under the conditions of Proposition~\ref{prop:equivariance} and Lemma~\ref{lem:selection-score}, let selection return one intact candidate, with ties broken by the smallest candidate-slot index as in Eq.~\eqref{eq:best-of-m}. Keep candidate slots fixed and apply $P_\sigma$ to every arm row of every candidate-noise array, so
$P_\sigma\epsilon_{1:M}=(P_\sigma\epsilon_1,\ldots,P_\sigma\epsilon_M)$.
Generate $A_m=G_\theta(s,\epsilon_m;v)$ and define
\begin{align}
m^*(s,\epsilon_{1:M};v)
&=\min\operatorname*{arg\,max}_{1\le m\le M}S(s,A_m;v),\nonumber\\
\Pi_M(s,\epsilon_{1:M};v)&=A_{m^*}.
\label{eq:selected-proposal-map}
\end{align}
The selected-proposal map satisfies
\begin{equation}
\Pi_M(P_\sigma s,P_\sigma\epsilon_{1:M};v)
=P_\sigma\Pi_M(s,\epsilon_{1:M};v).
\label{eq:selected-controller-equivariance}
\end{equation}
\end{theorem}
\runin{Proof sketch} Candidate equivariance relabels every slot, the ordered score vector is unchanged, and the smallest-index tie rule keeps the selected slot; the proof is given in \ref{app:thm1}.

\begin{corollary}[distributional equivariance]\label{cor:distributional}
Under the conditions of Theorem~\ref{thm:selected}, let the joint law of all candidate-noise arrays be invariant under simultaneous arm-row permutations, with the same noise law used at relabeled states. Then, at each fixed admissible state and generation prefix, the law of $\Pi_M(P_\sigma s,\epsilon_{1:M};v)$ equals the law of $P_\sigma\Pi_M(s,\epsilon_{1:M};v)$. The sampler's noise rows, independent standard Gaussian vectors for every arm and candidate slot, satisfy this premise.
\end{corollary}
\runin{Proof sketch} The pathwise identity of Theorem~\ref{thm:selected} transfers to laws because the relabeled noise array has the law of the original; the proof is given in \ref{app:cor1}.

The arm record contains no fixed arm-index feature. Mounting geometry affects its observed world-frame relationships implicitly, and the theorem concerns consistent re-indexing of those records at fixed physical geometry. Its algebraic statement requires the declared transformation of records rather than an explicit base field; remounting a robot is a change of physical state distribution. At fixed horizon and feature widths, the symmetry argument also holds for any common per-arm action width.

\subsection{Selection law with atoms and ties}
Maximum-score selection follows standard order-statistic analysis~\citep{david2003order}. Clipping and masking can yield atoms in the proposal measure and ties in the score distribution; under the smallest-index rule, the measurable-set form below covers these cases and describes complete selected chunks.
\begin{remark}[standard best-of-$M$ selection with arbitrary score distributions]\label{rem:selection}
Fix $(s,v)$ and all actor and critic parameters.
Let $A_1,\ldots,A_M$ be independent draws from the same proposal
measure $\mu_{s,v}$, and let $S(s,\cdot;v)$ be a finite measurable
score. Define
\[
\begin{aligned}
Z_m&=S(s,A_m;v),\\
F_{s,v}(q)&=\Pr(Z_m\le q),\\
Z^\star&=\max_{1\le m\le M}Z_m.
\end{aligned}
\]
For every $q\in\mathbb R$,
\begin{equation}
\begin{aligned}
\Pr(Z^\star\le q)&=\Pr(Z_1\le q,\ldots,Z_M\le q)\\
&=F_{s,v}(q)^M.
\end{aligned}
\label{eq:best-of-m-cdf}
\end{equation}
This identity follows directly from independence and holds for
arbitrary score distributions, including atoms and ties.
Writing $F_{s,v}(q^-)=\Pr(Z_m<q)$ also gives
\[
\Pr(Z^\star=q)
=
F_{s,v}(q)^M-F_{s,v}(q^-)^M.
\]

Let
\[
J=\min\operatorname*{arg\,max}_{1\le m\le M}Z_m,
\qquad A^\star=A_J,
\]
and let $\mu_{M,s,v}$ denote the law of $A^\star$.
For every measurable chunk set $C$,
\begin{equation}
\mu_{M,s,v}(C)
\le
1-\bigl[1-\mu_{s,v}(C)\bigr]^M
\le
M\mu_{s,v}(C).
\label{eq:best-of-m-set-bound}
\end{equation}
Indeed, $A^\star\in C$ implies that at least one proposal belongs
to $C$. Independence gives the first upper bound, and the union
bound gives the second.

The smallest-index tie rule also gives an exact density relative
to the proposal measure, including when scores have atoms.
Writing $q=S(s,A;v)$,
\begin{equation}
\begin{aligned}
\frac{\mathrm d\mu_{M,s,v}}{\mathrm d\mu_{s,v}}(A)
&=\sum_{j=1}^{M}F_{s,v}(q^-)^{j-1}F_{s,v}(q)^{M-j}\\
&\le M,
\end{aligned}
\label{eq:selected-chunk-law}
\end{equation}
for $\mu_{s,v}$-almost every $A$, where $0^0=1$.
To verify this expression, integrate over $A_j=A$.
Slot $j$ wins precisely when all earlier scores are strictly less
than $q$ and all later scores are at most $q$.
Independence supplies the displayed factors, and summing over
winning slots gives the density.
\end{remark}

The atomless special case and the corresponding absolute-continuity conditions appear in \ref{app:selection-law}.

\subsection{Scope of the guarantees}
The proposal properties hold at every parameter value of the uncoupled shared actor. Selected-proposal equivariance additionally requires invariant scoring and the fixed tie rule. These are inference-time structural properties; completion and collision rates remain empirical outcomes. Table~\ref{tab:guarantee-coverage} lists the properties that hold for each evaluated configuration (masking variants in \ref{app:masking}), and Section~\ref{sec:critic-comparison} measures selected-candidate agreement of the trained controllers under arm relabeling.

\begin{table}[!t]
\caption{\textbf{Theoretical properties of the evaluated configurations:} A check mark indicates that the property holds at every parameter value of the configuration, and a cross indicates that the configuration lacks a condition of the statement. Parentheses name the experiments that use each configuration.}
\label{tab:guarantee-coverage}
\centering\small\setlength{\tabcolsep}{4pt}
\begin{tabular}{>{\raggedright\arraybackslash}p{0.36\textwidth}ccccccc}
\toprule
Configuration & Prop.~\ref{prop:equivariance} & Prop.~\ref{prop:product} & Rem.~\ref{rem:selection} & Prop.~\ref{prop:critic} & Lem.~\ref{lem:selection-score} & Thm.~\ref{thm:selected} & \shortstack{Suffix\\isolation} \\
\midrule
Factorized actor, flat critic, partial masking (main comparisons, component study, robustness) & \checkmark & \checkmark & \checkmark & $\times$ & $\times$ & $\times$ & $\times$ \\
Factorized actor, invariant critic, full masking (critic comparison) & \checkmark & \checkmark & \checkmark & \checkmark & \checkmark & \checkmark & \checkmark \\
Factorized actor, flat critic, full masking (critic comparison) & \checkmark & \checkmark & \checkmark & $\times$ & $\times$ & $\times$ & \checkmark \\
Pooled and ordered joint actors, flat critic, partial masking (actor comparisons) & $\times$ & $\times$ & \checkmark & $\times$ & $\times$ & $\times$ & $\times$ \\
Ordered joint actor, invariant critic, full masking (structural control of the critic comparison) & $\times$ & $\times$ & \checkmark & \checkmark & \checkmark & $\times$ & \checkmark \\
\bottomrule
\end{tabular}
\end{table}

\section{Experimental setup}
\label{sec:exp-design}
The experiments test the hypothesis that keeping each arm's record aligned with its own command row raises full-team success over joint-output actors that receive the same centralized state. Simulated four-arm reaching on cube and mixed-object tasks compares CC-MAC with learned joint actors and geometric planners. A simulated pick-and-place variant then examines component ablations, team size, robustness, separation filtering, and computational cost, and a two-arm controller trained in a digital twin runs on a physical dual-Meca500 cell with a shared fixture and tote.

\subsection{Tasks and simulated cell}
\label{sec:platform}
The simulated reaching experiments use four Universal Robots UR5 arms in a shared-workspace cell with cube and mixed-object target layouts (Fig.~\ref{fig:overview}). Each arm has an assigned target pose derived from its object's geometry, and reaching succeeds at the first target entry of every arm before an arm--arm collision (Table~\ref{tab:task-interface}); contact and target entry are sampled at decision boundaries. Object assignments, mounting geometry, and object poses remain fixed within each task, while Gaussian initial-joint perturbations have standard deviations of $0.04$\,rad for cubes and $0.08$\,rad for mixed objects. The cube and mixed-object caps are $480$ and $280$ decisions.

\begin{figure}[!t]
\centering
\includegraphics[width=0.94\textwidth]{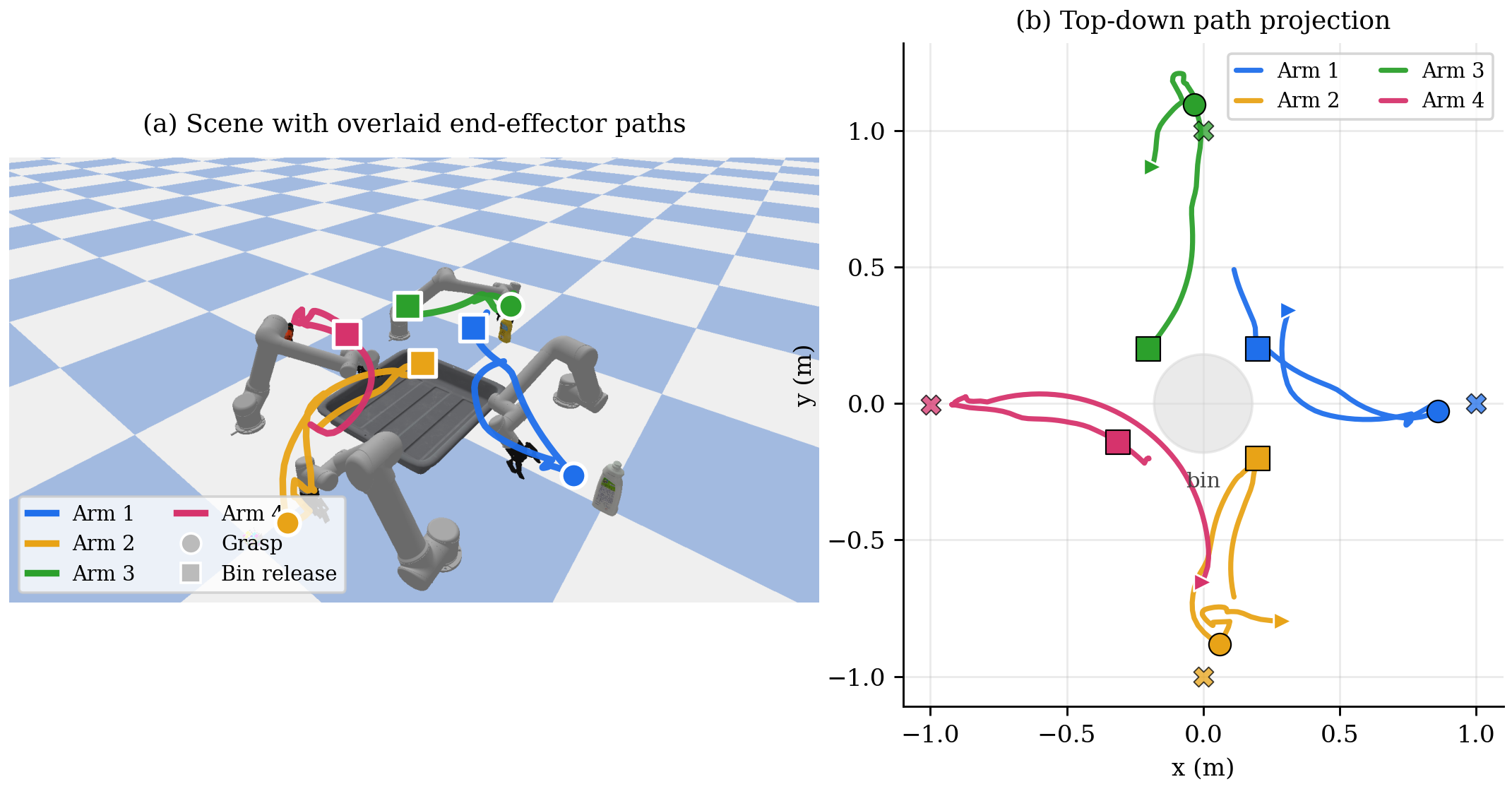}
\caption{\textbf{Four-arm UR5 pick-and-place task:} (a) The shared-workspace scene with the end-effector paths of a successful demonstration; (b) the top view locates object starts, grasp points, and releases at the central bin.}
\label{fig:ma4-demo-paths}
\end{figure}

The pick-and-place variant uses the same task interface with object transfer as its completion predicate (Table~\ref{tab:task-interface} and Fig.~\ref{fig:ma4-demo-paths}). Success requires the persistent placement flag of every assigned object under the attachment and placement model of \ref{app:attachment}. This variant supplies the component, team-size, pose-sensitivity, and geometric-filter measurements, and Section~\ref{sec:meca500-physical} describes the physical dual-Meca500 cell and its trial protocol.

\begin{figure}[!t]
\centering
\includegraphics[width=0.94\textwidth]{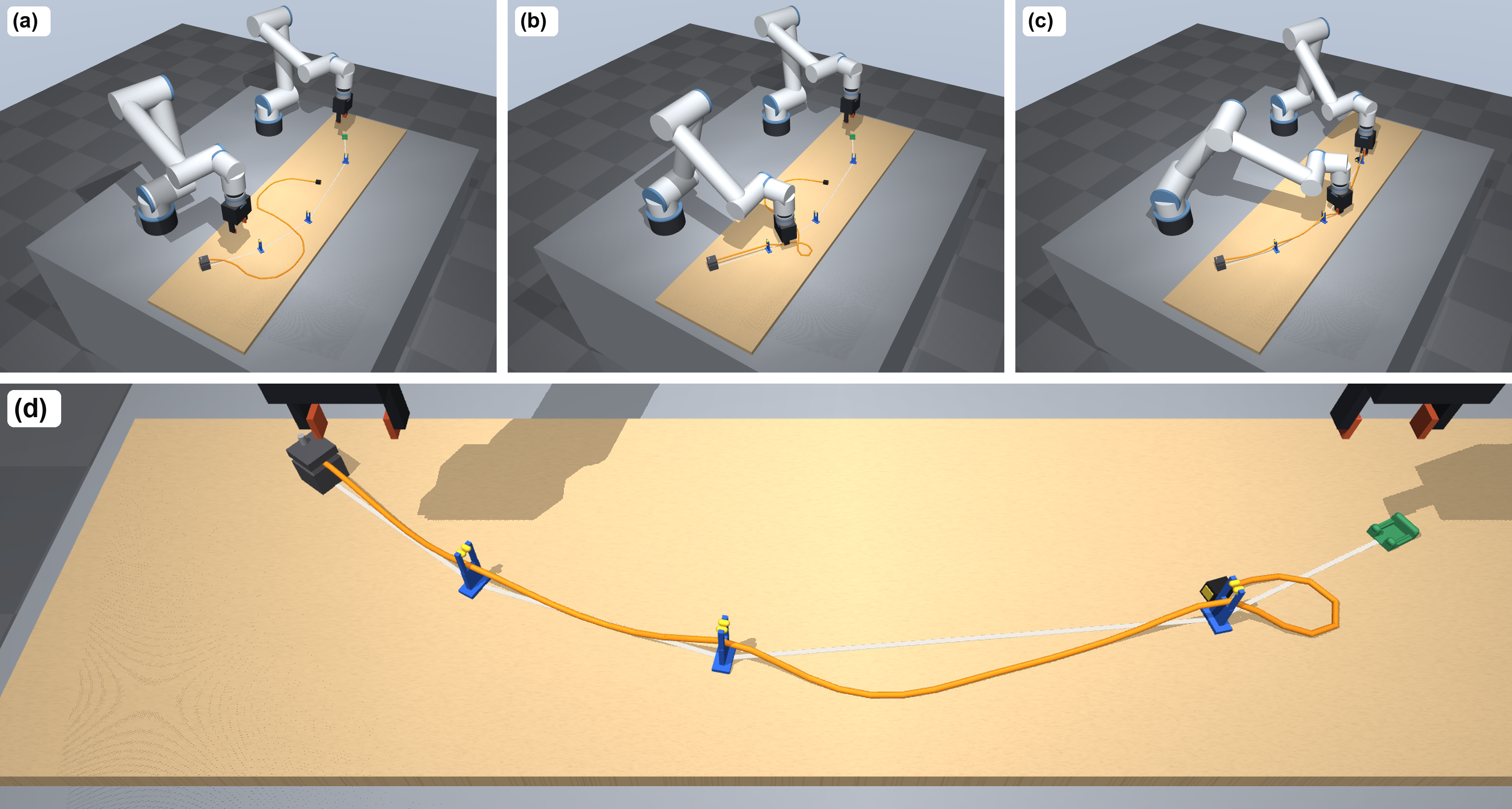}
\caption{\textbf{Cable-routing reference task on a wire-harness board:} A force-guided reference controller progresses from (a) the initial cable through (b) support-arm seating at fork~0 and (c) work-arm seating at fork~2 with a support pin to (d) cable retention after both arms withdraw.}
\label{fig:wire-routing}
\end{figure}

Cable routing on a wire-harness board illustrates a further shared-workspace operation (Fig.~\ref{fig:wire-routing}). In a simulated dual-UR5e cell built on an open-source cable-routing model~\citep{hendi2026wireharnessrepo}, a force-guided reference controller has a support arm route the cable over forks~0 and~1 and pin it while a work arm seats it at fork~2. The two arms share the board, the cable, and the forks, so the task maps onto the per-arm records, team progress, and completion predicate of Section~\ref{sec:formulation} and forms the next application of CC-MAC (Section~\ref{sec:discussion}).

\begin{table}[!t]
\centering\small
\caption{\textbf{One task interface supports reaching and object transfer:} Rows connect the task observations, command representation, and measured completion events of the two simulated evaluations.}
\label{tab:task-interface}
\begin{tabular}{p{0.20\textwidth}p{0.36\textwidth}p{0.36\textwidth}}
\toprule
Interface element & Reaching benchmark & Pick-and-place variant\\
\midrule
Per-arm objective & Assigned end-effector target envelope & Assigned object grasp and bin destination\\
Task observations & Joint and end-effector state, assigned-object geometry, and task status & The same structured state, including attachment, lift, and placement status\\
Interaction observations & Directed end-effector displacements and team context & Directed end-effector displacements and team context\\
Action representation & Joint-increment and gripper command rows in a complete team chunk & Joint-increment and gripper command rows in a complete team chunk\\
Completion event & First target entry for every arm before an arm--arm collision & Persistent placement flag for every assigned object\\
Reported duration & Decisions to first team reach converted to seconds & Native transfer decisions and recorded controller latency\\
\bottomrule
\end{tabular}
\end{table}

\subsection{Evaluation protocol and metrics}
\label{sec:metrics}
In reaching, every evaluated controller faces the same initial configurations: $50$ mixed-object and $80$ held-out cube configurations reserved for testing, and $80$ cube-overlap configurations whose reset identifiers also occur in online training, reported separately. For each task and learned family, a validation panel selects one model, which then stays fixed (\ref{app:reaching}). CC-MAC, the pooled and ordered joint actors, and Flow-BC are trained on the pick-and-place layouts, Flow-BC from demonstrations alone and the online families from demonstrations and online interaction with the rewards and placement curriculum of Section~\ref{sec:training}; the released policy of \citet{ha2020decentralized} runs as published, and all controllers are evaluated with frozen parameters. We report full-team success, the arm--arm collision rate, the execution time of successful trials, and the computation that planners spend before motion (definitions in \ref{app:reaching}). Rates carry $95\%$ Wilson intervals, and \ref{app:seeds} adds training-seed intervals for the pick-and-place policies. The per-arm waypoint controller that supplies the demonstrations serves as a task-informed reference.

\subsection{Baselines}
\label{sec:baselines}
All controllers act on the same initial configurations, targets, decision caps, motor settings, and success predicate, and every command passes through the same control period and target-entry evaluation. The learned actors use the training settings of Table~\ref{tab:training-settings}, including its actor-specific values.
\begin{itemize}
\item \textbf{Pooled joint actor}~\citep{li2025qchunking}: a Q-chunking control that pools the centralized observation into one embedding and predicts the complete team chunk through its whole-chunk flow field.
\item \textbf{Ordered joint actor}~\citep{li2025qchunking}: the joint-output control additionally receives the complete ordered observation, retaining all arm slots.
\item \textbf{Decentralized planner of \citet{ha2020decentralized}}: the released fixed policy, pretrained for $668.2$ million timesteps on procedurally generated multi-arm tasks, maps neighboring robot states, poses, targets, and temporal observations to waypoint commands through a common adapter that keeps its commanded velocity within the shared joint-increment bound.
\item \textbf{Uncoordinated RRT-Connect}~\citep{kuffner2000rrtconnect}: independent arm searches use stored task waypoints and static geometry; the paths execute simultaneously.
\item \textbf{Priority planning}~\citep{erdmann1987multiple}: our sequential search control receives stored waypoints, static geometry, and committed higher-priority trajectories.
\item \textbf{Composite-space planning}~\citep{kuffner2000rrtconnect}: RRT-Connect receives stored waypoints and full-team geometry and searches the joint configuration space.
\item \textbf{Straight-line executor}~\citep{kuffner2000rrtconnect}: our local-connection control interpolates stored joint-space waypoints through the shared executor.
\item \textbf{Flow-BC (offline ablation)}~\citep{lipman2023flow}: CC-MAC's demonstration-fitted factorized actor receives the centralized state; reaching executes one proposal directly, and pick-and-place tests its candidate-selection variants (Section~\ref{sec:internal-baselines}).
\end{itemize}
The planners' native plans cover the task-waypoint sequence, including segments after the reaching target, and execution terminates at first team reach, so recorded path computation measures the complete native query supplied to each planner.

\begin{table}[!t]
\centering\small
\caption{\textbf{Training settings:} Values apply to the mixed-object scaling study and the cube task unless a scope is given; each schedule changes linearly from its start value to its end value over online training.}
\label{tab:training-settings}
\begin{tabular}{p{0.38\textwidth}p{0.54\textwidth}}
\toprule
Setting & Value\\
\midrule
Candidates per decision $M$ & $8$ ($12$ in the critic comparison)\\
Flow-integration steps $K$ & $4$\\
Chunk horizon $h$ & $4$ factorized actor; $5$ pooled joint actor\\
Critic ensemble members $E$ & $2$\\
Batch size, learning rate & $128$, $3\times10^{-4}$ (scaling study)\\
Discount factor, Polyak coefficient & $0.99$, $0.005$ (scaling study)\\
Replay capacity & $120{,}000$ transitions\\
Demonstrations & $48$--$64$ nominal episodes per seed (scaling); $96$ pose-perturbed episodes (cube)\\
Online training & $1{,}000$--$2{,}000$ episodes of $240$--$280$ steps (scaling); $600$ episodes of $480$ steps (cube)\\
Demonstration mixture $\beta_{\mathrm{demo}}$ & $0.9\to0.4$ factorized and $0.7\to0.2$ pooled joint (four-arm scaling); $0.98\to0.85$ (cube)\\
Expert-chunk probability $p_{\mathrm{exp}}$ & $0.7\to0.2$ factorized and $0.5\to0.05$ pooled joint (four-arm scaling); $0.9\to0.6$ (cube)\\
Curriculum & Threshold $\theta_c=0.8$, $100$-episode window, at least $100$ episodes per stage\\
Critic comparison & $15{,}000$ offline updates on $189$ demonstration scenes (\ref{app:critic})\\
\bottomrule
\end{tabular}
\end{table}

\section{Results and discussion}
\label{sec:experiments}
The results first compare CC-MAC with the learned and planning baselines on four-arm reaching (Sections~\ref{sec:reach-comparison} and~\ref{sec:reach-paired}). The pick-and-place variant then tests complete transfers, component ablations, robustness, and computational cost (Sections~\ref{sec:ceil}--\ref{sec:compute}), followed by the physical transfer (Section~\ref{sec:meca500-physical}) and a discussion of the findings (Section~\ref{sec:discussion}).

\subsection{CC-MAC improves reaching over learned joint actors}
\label{sec:reach-comparison}
\begin{figure*}[!t]
\centering
\includegraphics[width=\textwidth]{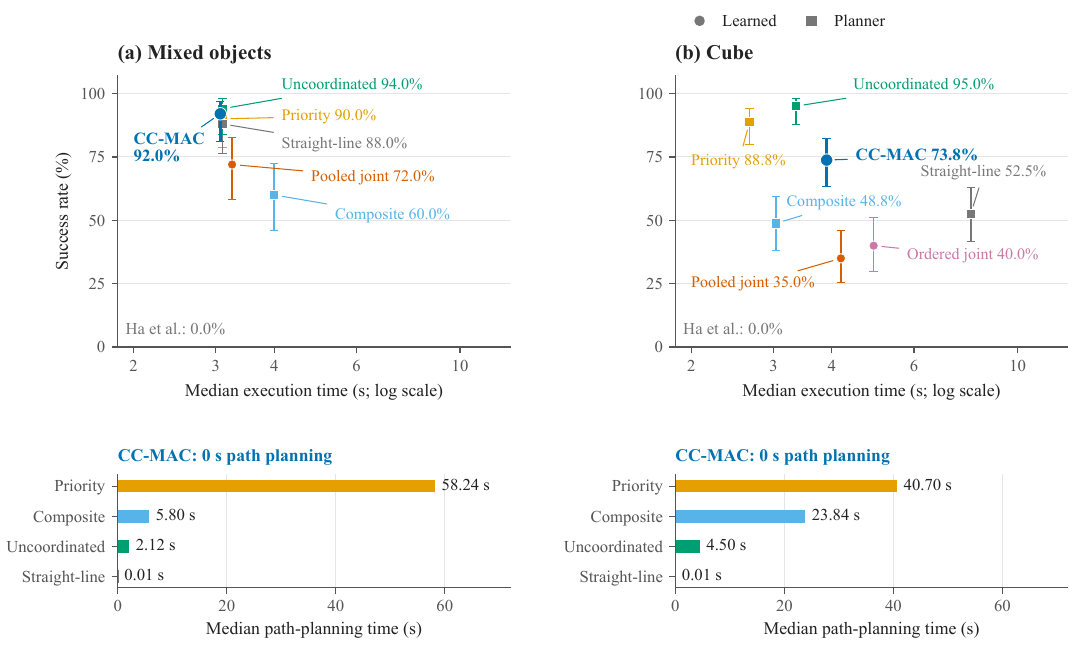}
\caption{\textbf{CC-MAC leads the learned joint controllers in success and execution time:} (a), (b) Simulated full-team success against median successful execution time (logarithmic axis), with success intervals; circles mark learned controllers and squares planners. Bottom: each planner's median path-planning time for its full task-waypoint sequence.}
\label{fig:reach-map}
\end{figure*}

\begin{figure*}[!t]
\centering
\includegraphics[width=\textwidth]{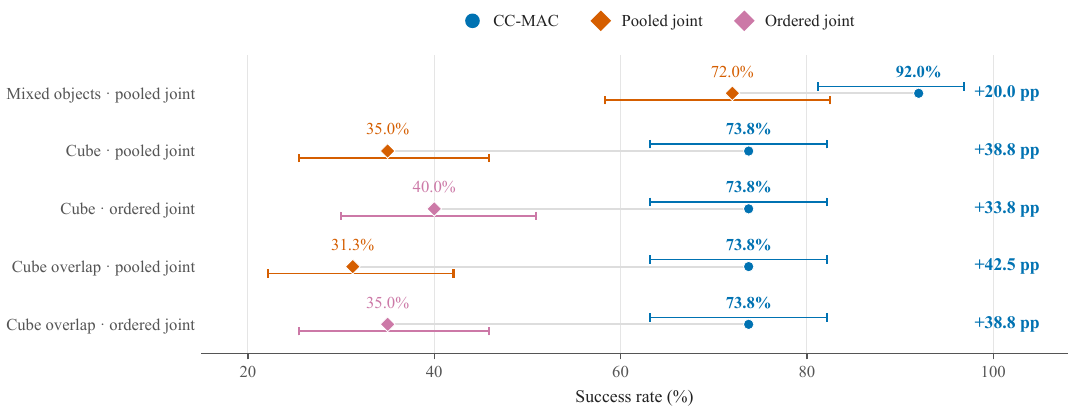}
\caption{\textbf{CC-MAC raises success over each learned joint actor on every task panel:} Each row pairs CC-MAC (circle) with one joint actor (diamond) on one simulated reaching panel; whiskers show success intervals, and right-hand labels give the gain in percentage points.}
\label{fig:reach-actors}
\end{figure*}

\begin{table}[!t]
\centering\small\setlength{\tabcolsep}{5pt}
\caption{\textbf{CC-MAC improves simulated reaching success and execution time over the learned joint actors:} Success rates and median successful execution times of the validation-selected models; $\uparrow$ higher and $\downarrow$ lower is better. Bold marks the best learned controller per column; dashes mark an unevaluated task or a median undefined at zero success. \ref{app:reaching} gives Wilson intervals, collisions, and paired counts.}
\label{tab:reach-main}
\begin{tabular}{lcccc}
\toprule
 & \multicolumn{2}{c}{Mixed objects} & \multicolumn{2}{c}{Cube}\\
\cmidrule(lr){2-3}\cmidrule(lr){4-5}
Controller & Success & Exec. & Success & Exec.\\
 & (\%)\,$\uparrow$ & (s)\,$\downarrow$ & (\%)\,$\uparrow$ & (s)\,$\downarrow$\\
\midrule
\multicolumn{5}{l}{\emph{Learned controllers}}\\
CC-MAC & \textbf{92.0} & \textbf{3.07} & \textbf{73.8} & \textbf{3.90}\\
Pooled joint & 72.0 & 3.25 & 35.0 & 4.18\\
Ordered joint & --- & --- & 40.0 & 4.92\\
Ha et al. & 0.0 & --- & 0.0 & ---\\
\midrule
\multicolumn{5}{l}{\emph{Geometric planners}}\\
Uncoordinated & 94.0 & 3.10 & 95.0 & 3.35\\
Priority & 90.0 & 3.10 & 88.8 & 2.67\\
Composite & 60.0 & 4.00 & 48.8 & 3.03\\
Straight-line & 88.0 & 3.10 & 52.5 & 7.93\\
\bottomrule
\end{tabular}
\end{table}
CC-MAC raises full-team success over both learned joint actors in simulated four-arm reaching (Table~\ref{tab:reach-main}, Figs.~\ref{fig:reach-map}--\ref{fig:reach-actors}). On held-out cubes, its \ReachCubeSuccess\ success exceeds \ReachCubePooledSuccess\ for the pooled actor and \ReachCubeOrderedSuccess\ for the ordered actor by \ReachCubePooledJointGain\ and \ReachCubeOrderedJointGain\ percentage points. On mixed objects, CC-MAC achieves \ReachMixedSuccess, against \ReachMixedPooledSuccess\ for the pooled actor, \ReachMixedCompositeSuccess\ for composite planning, and \ReachMixedHaRate\ for the released decentralized planner. Priority and uncoordinated planning reach \ReachMixedPrioritySuccess\ and \ReachMixedUncoordinatedSuccess, respectively.

The separate cube overlap panel gives \ReachOverlapCcmacRate\ success for CC-MAC, against \ReachOverlapPooledJointRate\ and \ReachOverlapOrderedJointRate\ for the pooled and ordered actors. Although uncoordinated and priority planning and offline Flow-BC reach higher cube success (Table~\ref{tab:reach-full-2}), CC-MAC leads the learned joint actors on both cube panels and mixed objects.

\runin{Successful motion and path computation}
CC-MAC's median successful execution is \ReachCubeExecution\,s on held-out cubes, \ReachOverlapCcmacExecution\,s on cube overlap, and \ReachMixedExecution\,s on mixed objects. The pooled and ordered actors take \ReachCubePooledJointExecution\,s and \ReachCubeOrderedJointExecution\,s on held-out cubes; the pooled actor and composite planner take \ReachMixedPooledJointExecution\,s and \ReachMixedCompositeExecution\,s on mixed objects. The common control period makes these differences a comparison of the commands needed for team reaching.

Priority planning spends a median \ReachCubePriorityPlanning\,s, \ReachOverlapPriorityPlanning\,s, and \ReachMixedPriorityPlanning\,s computing its full task-waypoint sequence on held-out cubes, cube overlap, and mixed objects. Composite planning spends \ReachCubeCompositePlanning\,s, \ReachOverlapCompositePlanning\,s, and \ReachMixedCompositePlanning\,s. Adding computation and execution within successful trials gives median totals of \ReachCubePriorityTotal\,s and \ReachMixedPriorityTotal\,s for priority planning on held-out cubes and mixed objects, and \ReachCubeCompositeTotal\,s and \ReachMixedCompositeTotal\,s for composite planning. CC-MAC chooses each chunk with one learned query.

\begin{figure*}[!t]
\centering
\includegraphics[width=0.90\textwidth]{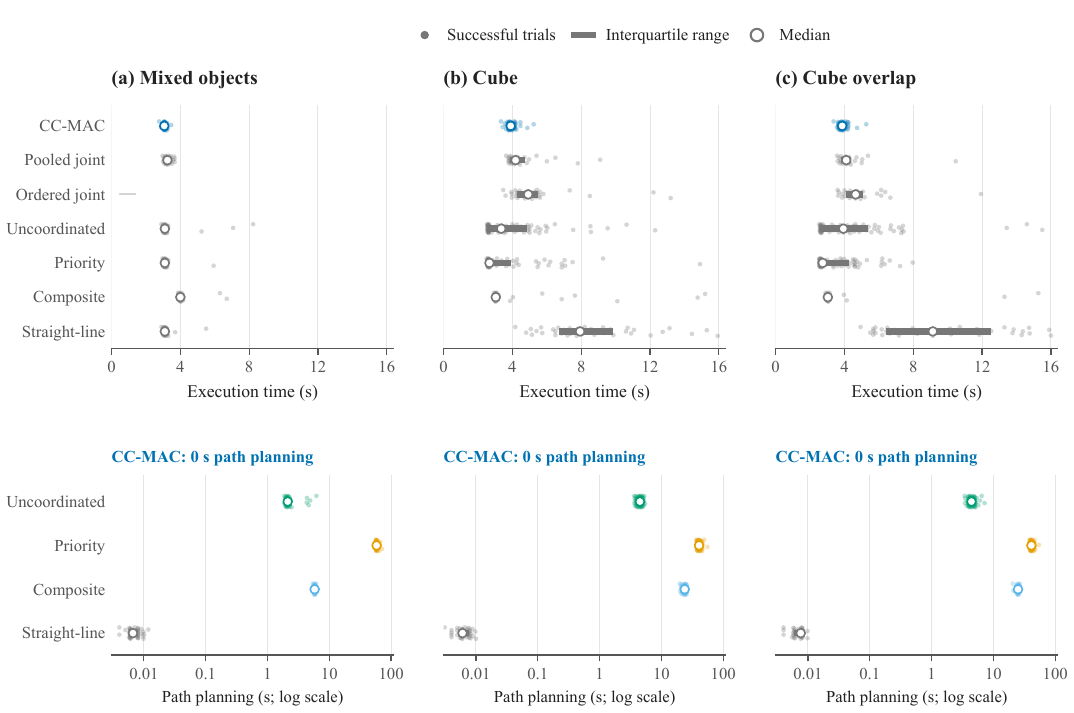}
\caption{\textbf{CC-MAC's slowest successful motion is the shortest on every task panel:} Task panels separate simulated execution distributions from planner path computation, with a logarithmic scale for computation. Points represent successful trials, bars the interquartile range, and highlighted markers the median; the shared control period converts decisions into seconds.}
\label{fig:reach-distributions}
\end{figure*}

Notably, every successful CC-MAC motion on mixed objects finishes within \ReachMixedCcmacMaxExecution\,s, the shortest worst case among these controllers, against \ReachMixedUncoordinatedMaxExecution\,s for uncoordinated planning and \ReachMixedPriorityMaxExecution\,s for priority planning at similar success rates (Fig.~\ref{fig:reach-distributions}). The distributions separate executed motion from the planners' preceding path search.

\subsection{Paired configurations show the source of the success gains}
\label{sec:reach-paired}
\begin{figure*}[!t]
\centering
\includegraphics[width=\textwidth]{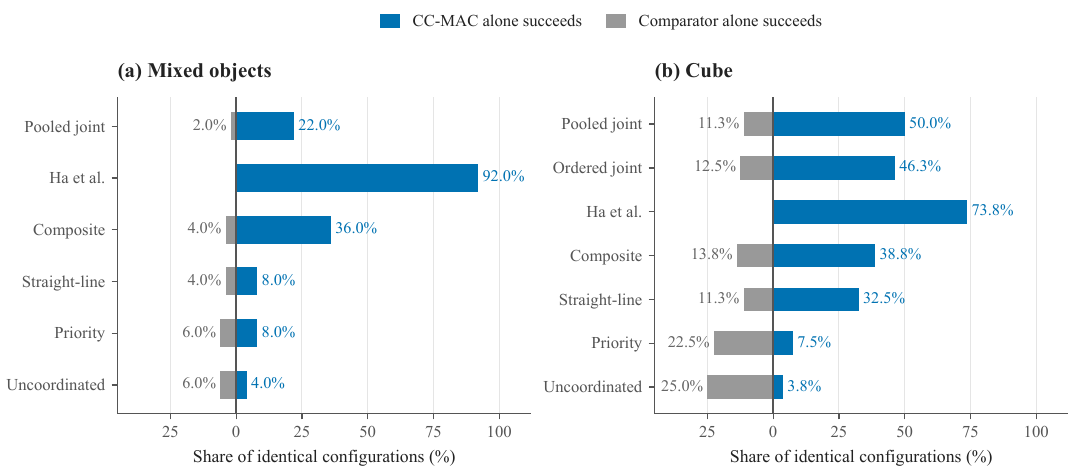}
\caption{\textbf{CC-MAC adds successful configurations beyond learned joint actors:} Diverging bars show the shares of identical simulated initial states reached by CC-MAC alone (right) and by each comparator alone (left); Table~\ref{tab:reach-paired-full} gives all paired outcome counts.}
\label{fig:reach-paired}
\end{figure*}

Pairing controller outcomes on identical initial configurations shows that CC-MAC solves a larger share than each learned joint actor (Fig.~\ref{fig:reach-paired}). It also adds successful configurations beyond composite planning and straight-line execution on cubes, and beyond composite planning on mixed objects; the mixed-object priority and uncoordinated comparisons give smaller paired differences. Table~\ref{tab:reach-paired-full} reports both controllers' exclusive successes and all paired counts.

\begin{figure*}[!t]
\centering
\includegraphics[width=\textwidth]{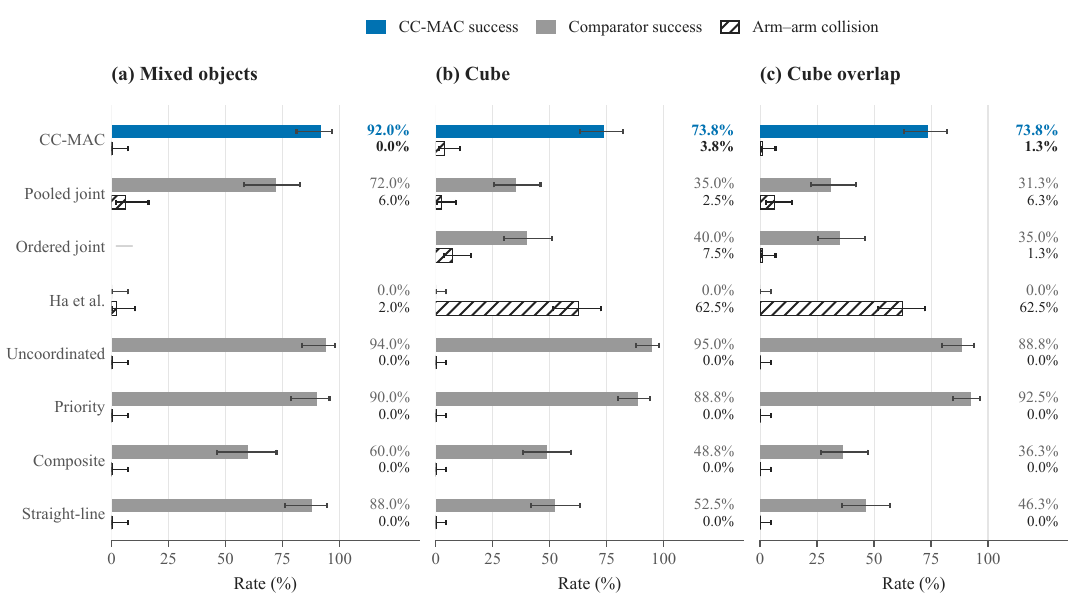}
\caption{\textbf{CC-MAC keeps arm--arm collisions at or below \ReachCcmacMaxCollision\ while reaching:} Bars show simulated full-team success and arm--arm collision rates per controller, with success and collision intervals over the same initial configurations; contact is sampled at decision boundaries.}
\label{fig:reach-contact}
\end{figure*}

\runin{Reaching and contact outcomes}
CC-MAC's arm--arm collision rates are \ReachMixedCcmacCollision\ on mixed objects, \ReachOverlapCcmacCollision\ on cube overlap, and \ReachCubeCcmacCollision\ on held-out cubes (Fig.~\ref{fig:reach-contact}); uncoordinated, priority, and composite planning each record $0\%$ on all three panels. CC-MAC's rates are below the pooled actor's \ReachMixedPooledJointCollision\ and \ReachOverlapPooledJointCollision\ on the first two panels and the ordered actor's \ReachCubeOrderedJointCollision\ on held-out cubes. The highest learned success on mixed objects accompanies collision-free reaching under the sampled contact predicate.

\begin{figure*}[!t]
\centering
\includegraphics[width=\textwidth]{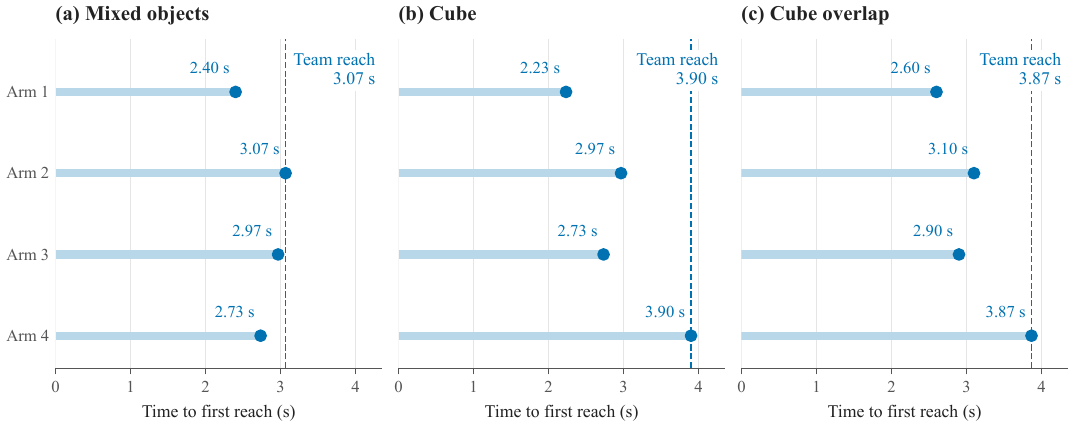}
\caption{\textbf{CC-MAC completes reaching through per-arm target entries:} Lines end at each arm's recorded first reach in representative successful simulated trials. The shared time axis links individual arrivals to team completion, using examples selected by proximity to each task's median successful duration.}
\label{fig:reach-timeline}
\end{figure*}

\runin{First-reach progress}
Figure~\ref{fig:reach-timeline} shows each arm's first target entry in representative successful trials. The final entry determines team completion, linking individual progress to the short executed motions.

\subsection{Pick-and-place variant: factorized proposals raise complete transfers}
\label{sec:ceil}
The simulated pick-and-place variant tests complete approach, grasp, transport, and release sequences, with success requiring every object's persistent placement flag. \ref{app:pick} gives the training-seed uncertainty, the critic-comparison protocol, the candidate-count sweep, and the perturbation and filter settings.

\begin{figure}[!t]
\centering
\includegraphics[width=0.6\textwidth]{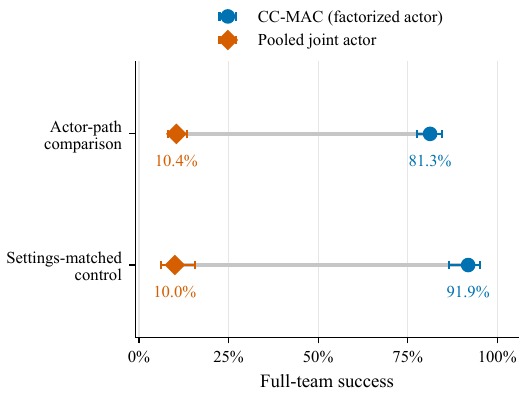}
\caption{\textbf{Factorized proposals increase complete cube transfers:} Filled points show full-team success for the actor-path comparison and its settings-matched control in the simulated pick-and-place variant. Horizontal intervals show success intervals, and connecting lines identify the corresponding actor pairs.}
\label{fig:ceil-headline}
\end{figure}

\runin{Cube transfers}
The factorized actor completes $81.3\%$ of trials, against $10.4\%$ for the pooled actor (Fig.~\ref{fig:ceil-headline}). Holding the horizon, critic weights, and training schedules common gives $91.9\%$ against $10.0\%$. The two comparisons retain the same direction across the actor-specific and common training settings; policy variation appears in Table~\ref{tab:seed-intervals}, curriculum exposure in \ref{app:schedules}, and network sizes in Table~\ref{tab:parameters}.

\runin{Mixed-object transfers}
\label{sec:external-comparison}
On thirty common four-arm nominal configurations, the factorized actor completes $60.0\%$ of transfers within the nominal $280$-decision allowance, against $3.3\%$ for composite planning and $0\%$ for the released decentralized planner. Uncoordinated planning, straight-line execution, and priority planning complete $86.7\%$, $80.0\%$, and $73.3\%$ using stored inverse-kinematics waypoints for every stage. The composite planner returns a nominal plan in $100\%$ of attempts, whereas the priority planner returns a complete plan in $6.7\%$ of attempts, so its completion comes mainly from its fallback trajectories. Extending the allowance by about $3.6$ times raises composite and released-planner completion to $66.7\%$ and $70.0\%$, showing the effect of trajectory duration on completion.

\begin{figure*}[!t]
\centering
\includegraphics[width=\textwidth]{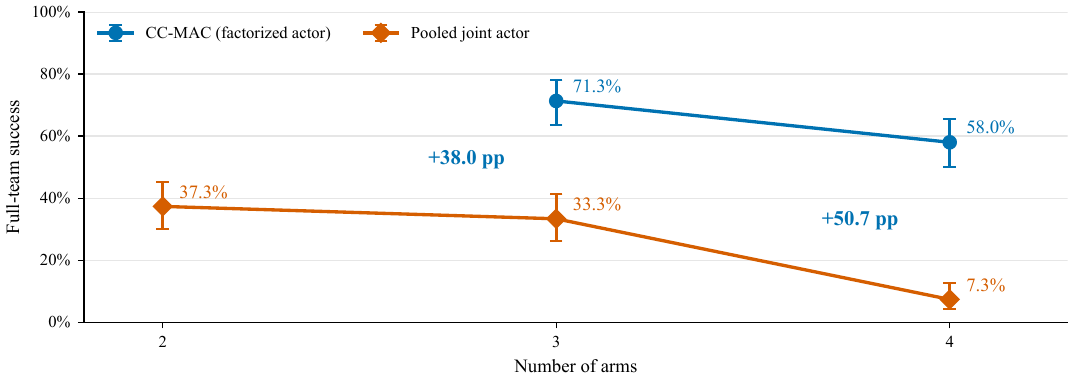}
\caption{\textbf{Factorized proposals sustain higher completion as teams grow:} Points show full-team success for three- and four-arm factorized actors and two- to four-arm pooled joint actors in simulated mixed-object pick-and-place. Vertical bars show success intervals; labels give the factorized gains in percentage points.}
\label{fig:scaleup-main}
\end{figure*}

\runin{Team size}
\label{sec:q3-scale}
With three and four arms, factorized full-team success is $71.3\%$ and $58.0\%$, against $33.3\%$ and $7.3\%$ for the pooled actors under their respective training settings: gains of $38.0$ and $50.7$ percentage points (Fig.~\ref{fig:scaleup-main}). The pooled two-arm actor reaches $37.3\%$, and the candidate budget is fixed at $M=8$ for $N=3$ and $N=4$. Online object assignments randomize from the two-object stage, and every arm's early-stage placements train the same shared row map. Full-team evaluation fixes $n_{\mathrm{req}}=N$; \ref{app:schedules} gives curriculum exposure and full-team demonstration coverage. Actor size stays fixed at the evaluated feature width and horizon, while directed-pair computation and flat-critic inputs grow with team size (Section~\ref{sec:compute}).

\subsection{Ablations: the full recipe gives the highest completion}
\begin{figure*}[!t]
\centering
\includegraphics[width=\textwidth]{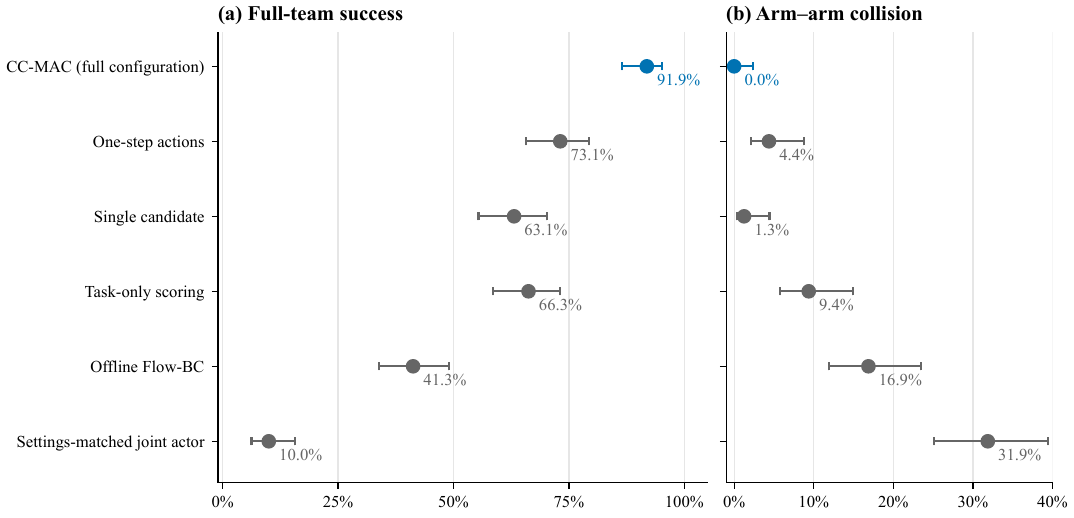}
\caption{\textbf{The full CC-MAC recipe gives the highest cube-transfer success (91.9\%) and 0\% collisions:} (a) Full-team success and (b) arm--arm collision rate for each control in simulated cube pick-and-place; dots give rates, bars intervals, and blue marks the full configuration.}
\label{fig:internal-baselines}
\end{figure*}

\runin{Learning, candidates, chunking, and critic channels}
\label{sec:internal-baselines}
Each component control changes one part of the full cube-transfer recipe. The full configuration reaches $91.9\%$ success, against $73.1\%$ for one-step actions, $63.1\%$ for one candidate, $66.3\%$ for task-only scoring, $41.3\%$ for offline Flow-BC, and $10.0\%$ for the settings-matched pooled actor (Fig.~\ref{fig:internal-baselines}): at least $18.8$ percentage points above every control. Increasing the evaluation candidate count of the single-candidate-trained policy raises success from $63.1\%$ to $70.0\%$, isolating the inference response of that fitted proposal distribution.

The full configuration records $0\%$ arm--arm collisions, against $9.4\%$ for task-only scoring. Relative to offline Flow-BC, the full recipe combines demonstrations with online interaction, expert assistance, curriculum progression, and value-based selection. These changes affect both executed proposals and subsequent replay; Table~\ref{tab:pick-mechanisms} names the operation changed in each control.

\begin{table*}[!t]
\caption{\textbf{The full configuration gives the highest completion and the lowest collision rate among the component controls:} Rows identify the operation changed in each simulated cube pick-and-place control and give its full-team success and arm--arm collision rates. Bold rates mark the highest completion and lowest collision rate in this comparison.}
\label{tab:pick-mechanisms}
\centering\small\setlength{\tabcolsep}{5pt}
\begin{tabular}{p{4.0cm}p{8.2cm}cc}
\toprule
Configuration & Operation & Success $\uparrow$ & Collision $\downarrow$\\
\midrule
CC-MAC (full configuration) & Chunked factorized proposals, joint ranking, and online replay & \textbf{91.9\%} & \textbf{0.0\%}\\
\midrule
One-step actions & Replace the action chunk with one primitive action & 73.1\% & 4.4\%\\
Single candidate & Execute one proposal during acquisition and evaluation & 63.1\% & 1.3\%\\
Task-only scoring & Rank candidates with the task channel alone & 66.3\% & 9.4\%\\
Offline Flow-BC & Fit the factorized actor on the offline demonstration data & 41.3\% & 16.9\%\\
Settings-matched joint actor & Predict the joint chunk from pooled observations & 10.0\% & 31.9\%\\
\bottomrule
\end{tabular}
\end{table*}

\runin{Critic architecture}
\label{sec:critic-comparison}
The controlled comparison uses offline-trained policies and fixes the factorized actor, waypoint-augmented observations, full masking, demonstrations, and candidate budget. On the configurations used to select the critic architecture, invariant scoring reaches $48.3\%$ success against $41.2\%$ for flat scoring, with $27.2\%$ and $30.2\%$ collisions. This $7.1$-percentage-point gain selected invariant scoring. Structural controls reach $48.3\%$ with factorized chunks, $7.7\%$ with one-step actions, and $0.3\%$ with the ordered actor; the latter falls below the training-fit criterion for admission to the critic comparison (\ref{app:critic}).

\runin{Arm relabeling of trained controllers}
Candidate proposals agree under consistent relabeling within the stated numerical tolerances throughout the evaluated policies. At least one relabeling changes the selected candidate at $99.8\%$ of measured states for flat-critic cube controllers and $99.7\%$ for fully masked flat-critic controllers. Invariant scoring retains the selected candidate at $100\%$ of measured states, connecting the fitted controllers to the selected-proposal theorem.

\begin{figure*}[!t]
\centering
\includegraphics[width=\textwidth]{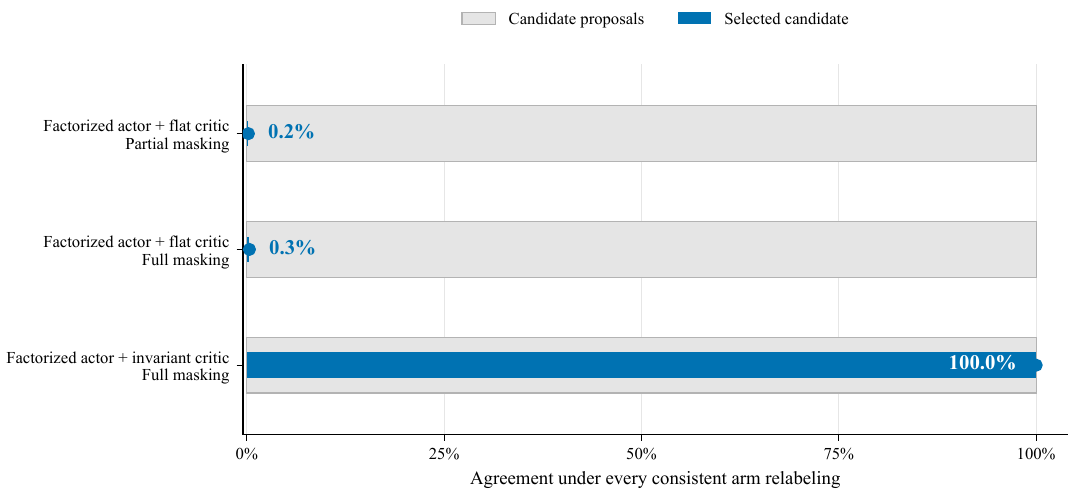}
\caption{\textbf{Invariant scoring preserves agreement through joint selection:} Gray bars show proposal agreement and blue bars show selected-candidate agreement under consistent arm relabeling in the simulated pick-and-place controllers. A state contributes to agreement when every evaluated relabeling preserves the corresponding output.}
\label{fig:pick-symmetry}
\end{figure*}

Figure~\ref{fig:pick-symmetry} separates the consistency of proposal generation from that of joint selection. Each relabeling transforms the arm records, directed-pair records, command rows, and candidate-noise rows together. The physical geometry and the task stay fixed, so the transformation represents the same decision with different arm indices. Coupling the candidate noises makes agreement a comparison of corresponding proposals at the same state.

The state-level agreement criterion requires consistency under every evaluated relabeling. For the flat critics, the same equivariant proposal set is scored through ordered action coordinates, allowing the chosen candidate to depend on the indexing. Full masking isolates invalid suffixes while retaining that ordered scoring map. For the invariant critic, matched state--action embeddings and symmetric pooling carry proposal consistency through ranking. This comparison connects the architectural premises of Theorem~\ref{thm:selected} to a directly measured property of the fitted controllers.

\runin{Candidate count}
\label{sec:candidate-count}
Coordination is already present with one candidate: on the candidate-sweep configurations, three-arm success rises from $67.3\%$ at $M=1$ to $71.3\%$ at $M=8$, and four-arm success from $48.0\%$ to $53.3\%$. State-conditioned rows therefore carry most of the measured coordination, with joint selection adding $4.0$ and $5.3$ percentage points. The single-candidate-trained cube policy similarly rises from $63.1\%$ to $70.0\%$ when evaluation uses eight candidates; the full eight-candidate-trained recipe reaches $91.9\%$. Table~\ref{tab:candidate-sweep} gives the complete, nonmonotonic sweep, and Section~\ref{sec:compute} reports the latency of this selection.

\subsection{Robustness and safety: completion persists under pose offsets and separation filtering}
\label{sec:robustness}
\begin{figure*}[!t]
\centering
\includegraphics[width=\textwidth]{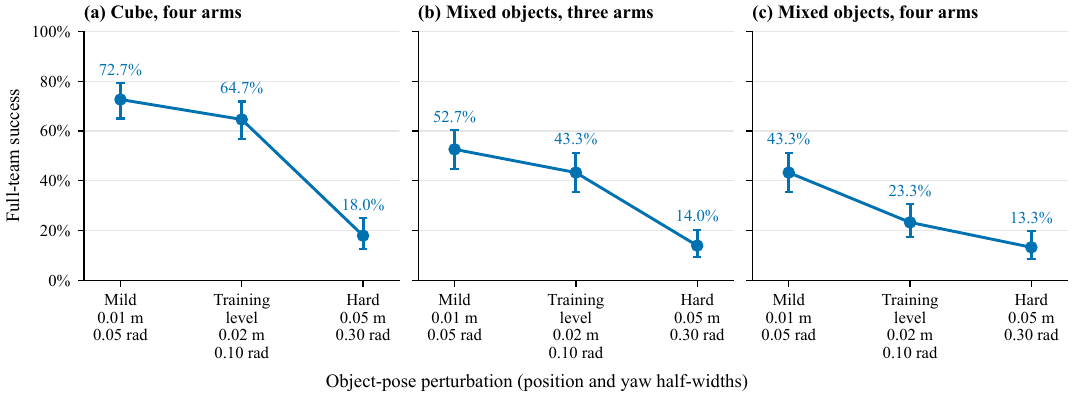}
\caption{\textbf{Complete transfers persist under wider object-pose offsets:} Curves show full-team success across mild, training-level, and hard perturbations for simulated cube and mixed-object pick-and-place. Points give policy rates and bars show success intervals, with separate panels for each task and team size.}
\label{fig:robustness-sweep}
\end{figure*}

At the $0.05$~m position half-width, three- and four-arm mixed-object success is $14.0\%$ and $13.3\%$ (Fig.~\ref{fig:robustness-sweep}). This is five times the largest position offset reached during online training and $2.5$ times the final scheduled bound. Fixed task assignments and mounting geometry make this a test of object-pose sensitivity within the cell.

Across mild, training-level, and hard perturbations, cube success is $72.7\%$, $64.7\%$, and $18.0\%$; three-arm mixed-object success is $52.7\%$, $43.3\%$, and $14.0\%$; and four-arm success is $43.3\%$, $23.3\%$, and $13.3\%$. \ref{app:pose-filter} gives the perturbation settings.

\begin{figure*}[!t]
\centering
\includegraphics[width=\textwidth]{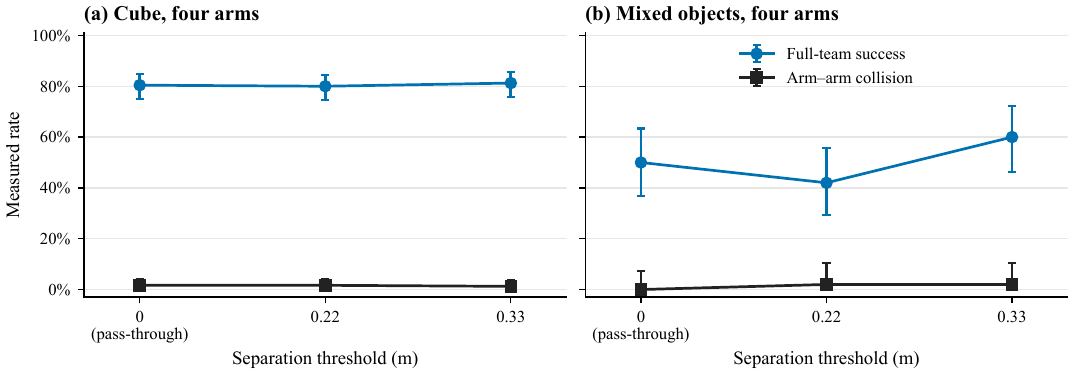}
\caption{\textbf{The 0.33\,m separation threshold gives the highest observed completion on both tasks, with collisions at or below 2.0\%:} Points show full-team success and arm--arm collision rates for the pass-through control and two separation thresholds in simulated pick-and-place; bars show intervals for (a) cube and (b) mixed-object tasks.}
\label{fig:safety-filter}
\end{figure*}

\runin{End-effector separation filter}
\label{sec:safety-filter}
For pass-through, $0.22$~m, and $0.33$~m thresholds, cube completion is $80.4\%$, $80.0\%$, and $81.3\%$, with $1.7\%$, $1.7\%$, and $1.3\%$ collisions (Fig.~\ref{fig:safety-filter}). One four-arm mixed-object policy gives $50.0\%$, $42.0\%$, and $60.0\%$ completion, with $0\%$, $2.0\%$, and $2.0\%$ collisions. The stricter threshold gives the highest observed completion in both tasks.

At $0.33$~m, the filter rejects the highest-scoring proposal on $25.2\%$ of cube selection decisions and uses maximum-separation fallback on $23.5\%$; the mixed-object rates are $19.3\%$ and $18.0\%$. Value ranking therefore operates within the admissible set, with a geometric fallback when every candidate crosses the threshold (settings in \ref{app:pose-filter}).

\runin{Sampled swept-geometry filter}
A separate filter checks complete arm and carried-object geometry at initial, endpoint, and intermediate configurations. Its recorded latency is $357$--$570$~ms per selection, against a $0.133$~s chunk. \ref{app:pose-filter} specifies its samples and fallback, which define this richer geometric test.

\subsection{Computational cost}
\label{sec:compute}
CC-MAC selects each four-decision chunk with one proposal-and-selection query. With eight candidates and four flow-integration steps on one CPU device of an Intel64 Family~6 Model~143 host, with compilation warm-up excluded and other training processes active, the median latency per decision is $17.60$\,ms with three arms and $21.16$\,ms with four arms (Table~\ref{tab:runtime-measured}). A four-decision chunk spans $0.133$\,s of execution, so a four-arm query takes $15.9\%$ of the command duration it selects. In reaching, priority planning first spends a median \ReachCubePriorityPlanning\,s on held-out cubes and \ReachMixedPriorityPlanning\,s on mixed objects computing its full task-waypoint sequence (Fig.~\ref{fig:reach-map}). Learned selection therefore takes a small fraction of the execution time it commands, whereas planner computation precedes motion.

\begin{table}[!t]
\caption{\textbf{CPU latency over ten episodes per policy with eight candidates, four integration steps, and four-decision chunks:} Inference is measured per chunk-selection decision and simulation per environment step, with compilation warm-up excluded and concurrent training active. All entries are milliseconds.}
\label{tab:runtime-measured}
\centering\small
\begin{tabular}{cccc}
\toprule
Arms & Inference median & Inference mean & Simulation mean\\
\midrule
3 & 17.60 & 17.64 & 28.82\\
4 & 21.16 & 21.33 & 32.41\\
\bottomrule
\end{tabular}
\end{table}

The factorized actor uses $557{,}468$ learned parameters on the cube task, compared with $681{,}100$ for the pooled joint actor, $666{,}736$ for its matched-horizon control, and $722{,}032$ for the ordered joint actor (Table~\ref{tab:parameters}). In the scaling study the factorized actor keeps $557{,}468$ parameters at both three and four arms, while each flat reward critic grows from $919{,}810$ to $934{,}146$ parameters with the joint-chunk input, giving $3{,}316{,}898$ and $3{,}359{,}906$ learned controller parameters. A constant actor size thus accompanies quadratic directed-pair work and team-size-dependent critic inputs.

\begin{table}[!t]
\caption{\textbf{Learned parameters of the four-arm cube controllers:} Counts include a separate encoder and two ensemble members for each reward critic; the three reward critics have equal sizes within a row, and counts exclude target copies.}
\label{tab:parameters}
\centering\small\setlength{\tabcolsep}{4pt}
\begin{tabular}{lrrr}
\toprule
Actor & $h$ & Actor parameters & Each critic\\
\midrule
Factorized actor & 4 & \textbf{557,468} & 934,146\\
Pooled joint actor & 5 & 681,100 & 948,482\\
Settings-matched joint actor & 4 & 666,736 & 934,146\\
Ordered joint actor & 4 & 722,032 & 934,146\\
\bottomrule
\end{tabular}
\end{table}

\subsection{Physical transfer to a dual-arm Meca500 cell}
\label{sec:meca500-physical}
\begin{figure}[!t]
\centering
\begin{minipage}[t]{0.32\textwidth}
\centering\includegraphics[width=\linewidth]{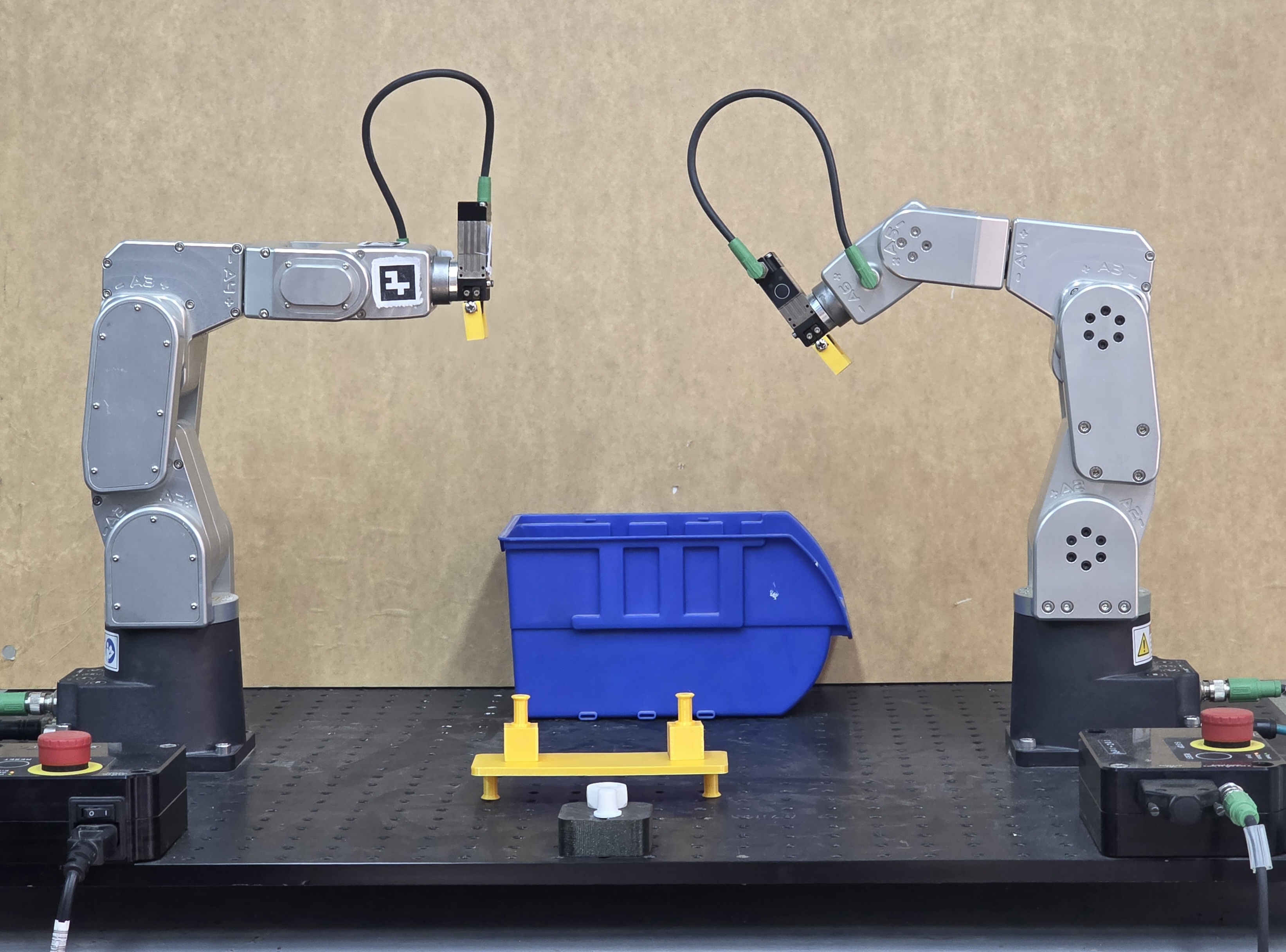}
\small (a) Dual-arm cell
\end{minipage}\hfill
\begin{minipage}[t]{0.32\textwidth}
\centering\includegraphics[width=\linewidth]{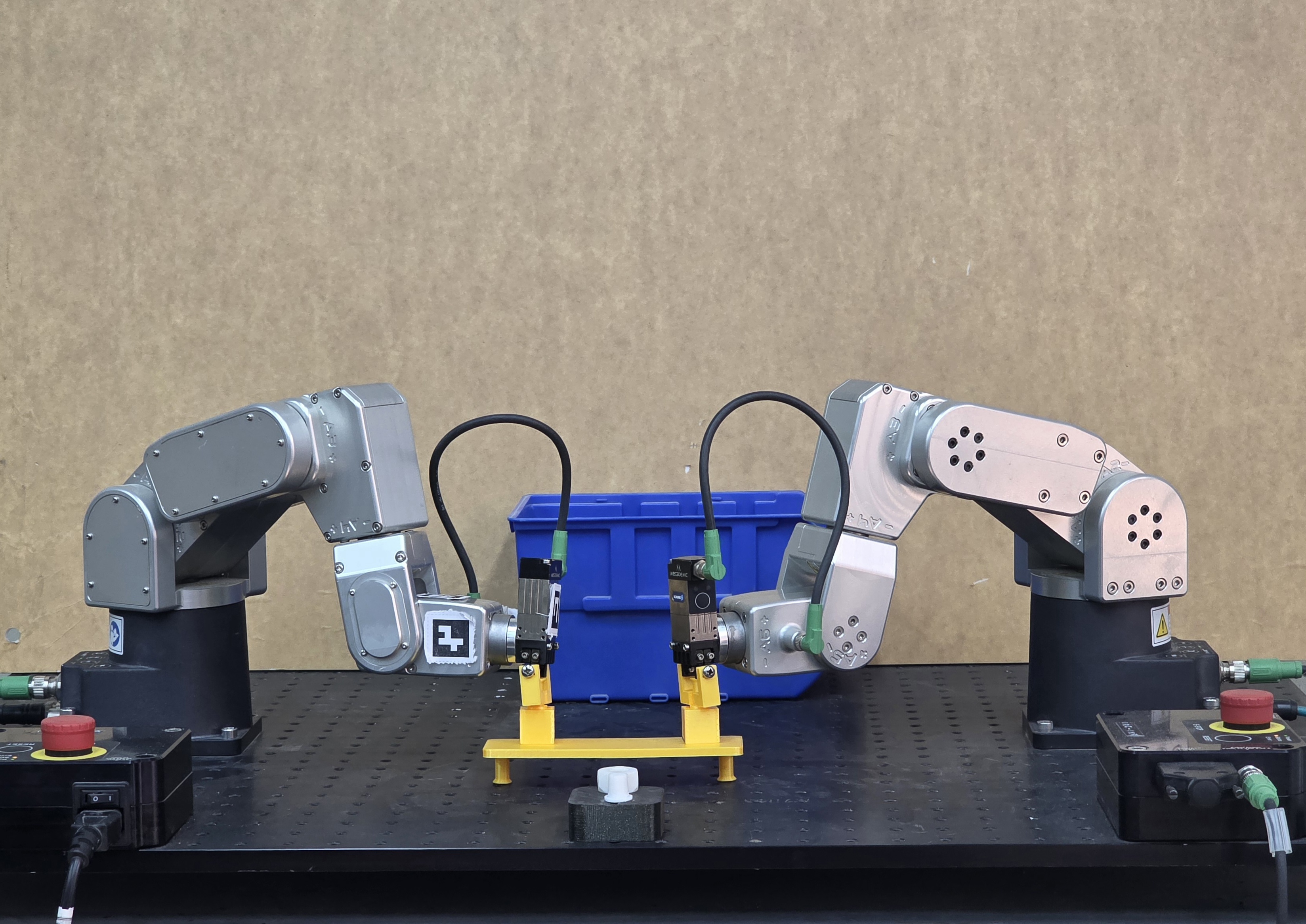}
\small (b) Fixture-access layout
\end{minipage}\hfill
\begin{minipage}[t]{0.32\textwidth}
\centering\includegraphics[width=\linewidth]{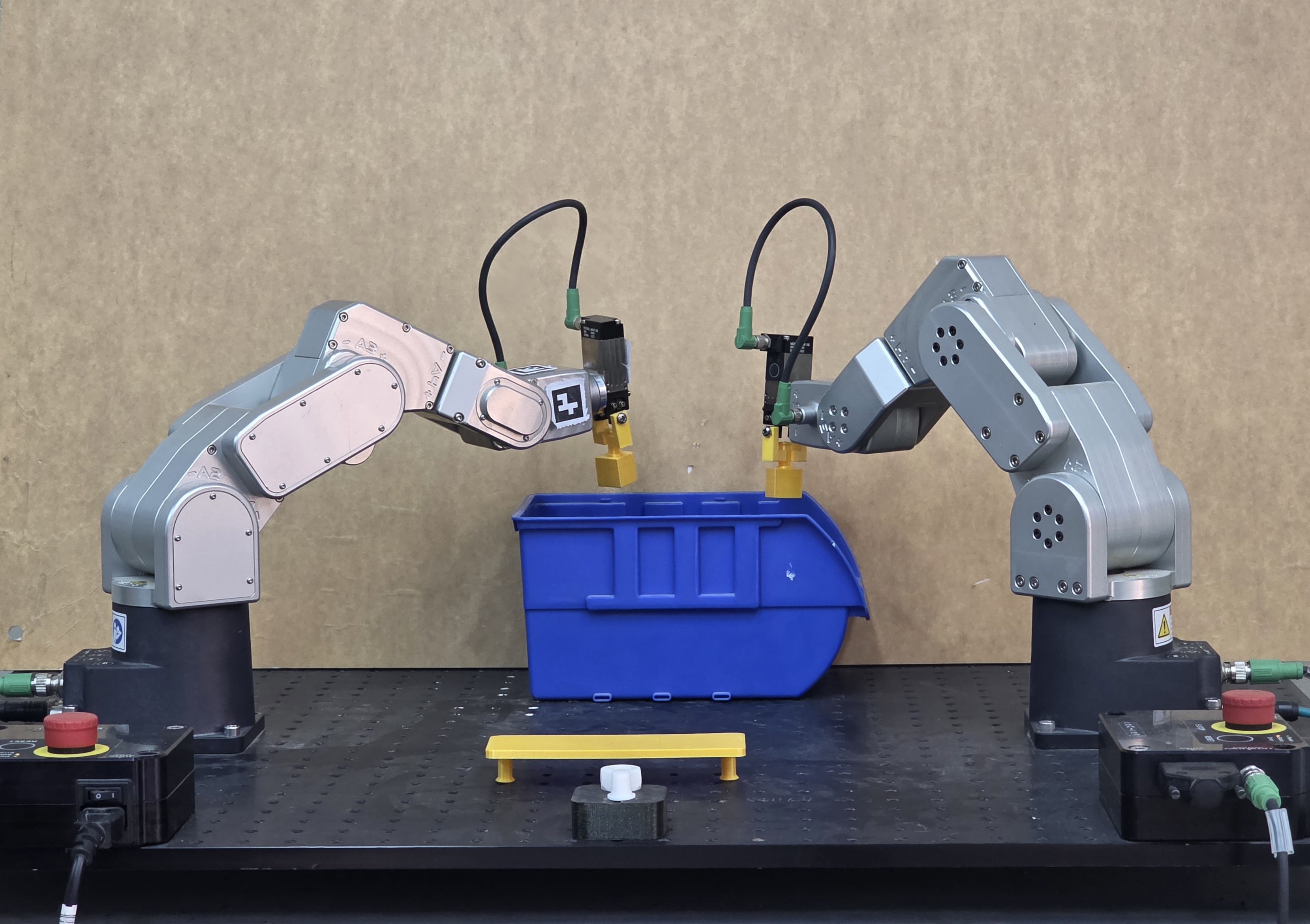}
\small (c) Shared-tote layout
\end{minipage}
\caption{\textbf{Physical transfer cell:} (a) Overview with the fixture between the arms and the tote at the center; (b) fixture-access targets, one fixture position per gripper; (c) shared-tote targets, with both grippers inside the tote region simultaneously.}
\label{fig:meca500-physical}
\end{figure}

\runin{Cell and digital twin}
Two opposed Meca500 R3 arms with parallel grippers share a two-position fixture and a central tote (Fig.~\ref{fig:meca500-physical}). One cell computer reads both arms' joint angles and sends joint-position waypoints to both arms. The world frame is the base frame of the first arm, and the base transform of the second arm comes from the cell calibration. The fixture-access layout assigns one fixture position to each arm, and the shared-tote layout places both targets in the tote region at the same time; targets are taught poses of the physical cell. The digital twin uses the calibrated base transforms, joint limits, and taught target poses.

\runin{Training and selection}
The two-arm controller keeps the reaching interface with $N=2$: per-arm joint positions and velocities, world tool-point pose, and target pose; directed-pair geometry; team progress; and per-step joint increments. Demonstrations come from the per-arm waypoint controller on inverse-kinematics targets, and online training follows the reaching recipe with the transfer settings of Table~\ref{tab:hardware-settings}: joint-angle noise of $\pm0.5^\circ$, a command delay of up to one control step, speed scaling of $0.8$--$1.2$, and base-transform errors of $\pm2$\,mm and $\pm0.5^\circ$. One controller is selected from three training runs on $40$ twin validation resets by success, then fewest collisions, then shortest successful time.

\runin{Execution and protection}
At each decision, the cell computer reads the joint angles, computes the observation by forward kinematics, draws $M=8$ proposals, and selects one chunk with the critics. An independent monitor checks each of the four waypoint pairs against joint limits, workspace boxes, a $30$\,mm inter-arm clearance on a sphere model of both arms, and a joint-speed cap. A rejected chunk holds both arms for that decision, and the next decision draws new proposals. Accepted waypoints run with synchronized timing while the monitor tracks clearance. The joint velocity setting stays fixed for the whole campaign, and an operator held the emergency stop in every trial.

\begin{table}[!t]
\caption{\textbf{Physical transfer settings:} Control, transfer, and safety settings of the dual-Meca500 campaign, fixed before training.}
\label{tab:hardware-settings}
\centering\small
\begin{tabular}{ll}
\toprule
Setting & Value\\
\midrule
Arms & $N=2$ Meca500 R3\\
Control rate and chunk & $30$\,Hz, $h=4$ steps ($0.133$\,s)\\
Proposals per decision & $M=8$\\
Decision cap & $280$\\
Success envelope & $10$\,mm and $0.10$\,rad per tool point\\
Joint-angle noise & $\pm0.5^\circ$\\
Command delay & $0$--$1$ control step\\
Speed scaling & $0.8$--$1.2$\\
Base-transform error & $\pm2$\,mm, $\pm0.5^\circ$\\
Inter-arm clearance & $30$\,mm (sphere model)\\
Joint-speed cap & $2.0$\,rad/s\\
Trials & $2$ layouts $\times$ $15$ configurations\\
\bottomrule
\end{tabular}
\end{table}

\runin{Trials and outcomes}
Thirty initial joint configurations, fifteen at the fixture and fifteen at the shared tote, come from the twin reset distribution with reset identifiers outside the training and validation sets. Each was checked collision-free in the twin, and the list and its random order were fixed before the first trial. A trial succeeds when both tool points enter their $10$\,mm and $0.10$\,rad envelopes before the decision cap, with no arm--arm contact and no safety stop. Holds, monitor stops, faults, and timeouts count as failures; a trial is void only for an external cause, namely a link loss, a power loss, or an emergency stop because a person entered the cell, and a void trial is repeated once from the same configuration. Success is measured from encoder joint angles through forward kinematics.

CC-MAC succeeded in every trial, at both the fixture and the shared tote, carrying the twin-trained coordination to the physical cell under independent contact protection.

\subsection{Discussion}
\label{sec:discussion}
The reaching results and the settings-matched pick-and-place control support keeping arm records aligned with command rows. The ordered actor retains the complete observation yet trails CC-MAC on cubes, connecting the gain to the tested combination of row structure, sharing, fitting, and selection. Cube development comprised seven factorized-actor, five pooled-joint-actor, and one ordered-joint-actor recipes, so the cube comparison evaluates row structure, weight sharing, correspondence, fitting, and development allocation together.

Coordination enters twice: teammate geometry conditions each row proposal, and critics rank intact team candidates. Conditional independence describes fresh row noise at a fixed state, while the selected rows share a joint score. The candidate sweep (Table~\ref{tab:candidate-sweep}) and Remark~\ref{rem:selection} emphasize proposal support alongside ranking: a single candidate already reaches most of the measured success, and joint selection adds $4.0$ and $5.3$ percentage points at three and four arms. Invariant scoring adds relabeling symmetry, while the flat-critic comparisons establish the measured performance of their stated configurations.

For cell integration, these measurements place CC-MAC as a per-chunk coordination layer above an existing robot controller and its safety system. One learned query selects each chunk within $15.9\%$ of the commanded chunk duration, whereas the reaching planners complete a full path search before motion. The actor size stays fixed as arms are added, and the candidate interface admits external geometric checks: the endpoint filter in simulation and the independent monitor on the physical cell both act on complete team chunks without retraining the controller.

The controller asks of a task only per-arm task features, team-progress features, a completion predicate, and the task, coordination, and safety reward channels (Section~\ref{sec:formulation}). Target reaching with four arms, complete grasp, transport, and release sequences with three and four arms, and fixture and shared-tote reaching on the physical two-arm cell instantiate this interface with one architecture and different completion predicates. Pick-and-place is therefore one instance of the formulation, which equally describes other shared-workspace operations such as assembly, kitting, sorting, and cable routing.

We will extend the measured reaching range from varied initial joint configurations at fixed object poses and assignments to fresh task layouts, using equally allocated learning recipes and a common computation budget. Mixed-object pick-and-place success of $14.0\%$ and $13.3\%$ for three and four arms at the hard $0.05$\,m pose offset, following nominal-scene demonstrations, and exploratory reaching success of $0\%$ on fresh-assignment scenes (Table~\ref{tab:reach-development-mixed}) will guide that extension. Physical trials will extend from two-arm reaching to pick-and-place at the shared fixture and tote, measuring completion, cycle time, and contact events. CC-MAC will also be trained on the cable-routing task of Fig.~\ref{fig:wire-routing}, where a support arm and a work arm share three routing forks. Whole-link clearance and motion between control boundaries will extend candidate filtering, building on the measured reaching rates and short executed motions.

\section{Conclusion}
\label{sec:conclusion}
CC-MAC aligns each arm's record with its command row through one shared actor and ranks complete team chunks with joint critics. In simulated four-arm reaching from held-out initial joint configurations at fixed object poses and assignments, success is \ReachCubeSuccess\ on cubes against \ReachCubePooledSuccess\ and \ReachCubeOrderedSuccess\ for pooled and ordered joint actors, and \ReachMixedSuccess\ on mixed objects against \ReachMixedPooledSuccess\ for the pooled actor. Successful motions take median \ReachCubeExecution\,s and \ReachMixedExecution\,s. With training settings held common in simulated cube pick-and-place, completion is $91.9\%$ against $10.0\%$ for the pooled actor. These headline controllers use flat critics; the critic comparison evaluates invariant scoring, which makes the selected chunk follow consistent arm relabeling. A two-arm controller trained only in a digital twin transfers to a physical dual-Meca500 cell, succeeding in every reaching trial under independent contact protection. Within the measured cell layouts, these results support arm-aligned proposals and joint ranking for learned multi-arm coordination.

\FloatBarrier

\section*{CRediT authorship contribution statement}
\begin{sloppypar}\textbf{Abderraouf Maoudj:} Conceptualization, Methodology, Software, Investigation, Writing -- original draft. \textbf{Brahim Brahmi, Abdelhadi Aouaichia, Abdelaziz Khater, Azhar Aulia Saputra, Anton Royanto Ahmad, and Mouad Boumediene:} Supervision, Investigation, Writing -- review \& editing.\end{sloppypar}

\section*{Declaration of competing interest}
The authors declare that they have no known competing financial interests or personal relationships that could have appeared to influence the work reported in this paper.

\section*{Funding}
This research did not receive any specific grant from funding agencies in the public, commercial, or not-for-profit sectors.

\section*{Acknowledgements}
The authors acknowledge the support of King Fahd University of Petroleum \& Minerals (KFUPM).
\section*{Data availability}
The code, evaluation reset panels, trained models, demonstrations, and per-episode records will be available from the corresponding author on request.

\appendix
\makeatletter
\@addtoreset{figure}{section}
\@addtoreset{table}{section}
\makeatother
\setcounter{figure}{0}
\setcounter{table}{0}
\section{Proofs of the theoretical properties}
\label{app:proofs}
This appendix gives the complete proofs of the properties stated in Section~\ref{sec:theory}. The notation follows Sections~\ref{sec:structured-spaces}--\ref{sec:invariant-critic}.

\subsection{Proof of Proposition~\ref{prop:equivariance}}
\label{app:prop1}
Shared arm and ordered-pair maps make the arm-local context equivariant, while symmetric pooling makes the team context invariant. In arm-row coordinates, write $\mathcal F_\theta(s,X,\tau)=\mathcal R F_{\theta,\mathrm{fact}}(s,\mathcal R^{-1}X,\tau)$. If the evolving chunk rows at integration step $\ell$ satisfy $X'_\ell=P_\sigma X_\ell$, the shared field obeys
\begin{equation}
\mathcal F_\theta(P_\sigma s,P_\sigma X_\ell,\tau_\ell)
=P_\sigma\mathcal F_\theta(s,X_\ell,\tau_\ell).
\label{eq:field-equivariance}
\end{equation}
Write $E=\mathcal R(\epsilon)$ for the conversion from time-major noise to arm rows and define $(\mathcal M_vE)^{(i)}=D_vE^{(i)}$ with the common row mask $D_v=\operatorname{diag}(v\otimes\mathbf1_7)$. The masked initialization gives
\[
X'_0
=\mathcal M_v(P_\sigma E)
=P_\sigma\mathcal M_v(E)
=P_\sigma X_0.
\]
The common Euler update and prefix mask preserve the induction hypothesis at every step. Coordinatewise projection also commutes with $P_\sigma$, establishing Eq.~\eqref{eq:proposal-equivariance} in exact real arithmetic.\hfill$\square$

\subsection{Proof of Proposition~\ref{prop:product}}
\label{app:prop2}
Suppress the fixed inputs in the notation. For $z\in\mathbb R^d$, define
\[
H_{i,0}(z)=D_vz,\qquad
H_{i,\ell+1}(z)
=D_v\Bigl[H_{i,\ell}(z)+\frac1K
f_\theta^{\mathrm{arm}}
\Bigl(u_i(s),g(s),H_{i,\ell}(z),\frac{\ell}{K}\Bigr)\Bigr],
\]
and
\[
T_i(z)=D_v\operatorname{clip}(H_{i,K}(z),-1,1).
\]
The map $H_{i,0}$ is linear and measurable. If $H_{i,\ell}$ is measurable, composition with the measurable field, addition, and multiplication by $D_v$ show that $H_{i,\ell+1}$ is measurable. Finite induction and continuous coordinate clipping therefore establish that $T_i$ is Borel measurable.

Induction in the sampling recursion gives
\[
X_{i,\ell}=H_{i,\ell}(\epsilon^{(i)}),
\qquad
A^{(i)}=T_i(\epsilon^{(i)}).
\]
Define the row law by the pushforward
\[
\mu_{\theta,i}(\cdot\mid s,v)=(T_i)_\#\nu_i.
\]
For arbitrary Borel sets $C_1,\ldots,C_N\subseteq[-1,1]^d$, independence of the noise rows gives
\[
\mu_\theta(C_1\times\cdots\times C_N\mid s,v)
=\Pr\Bigl(\bigcap_{i=1}^N\{\epsilon^{(i)}\in T_i^{-1}(C_i)\}\Bigr)
=\prod_{i=1}^N\nu_i(T_i^{-1}(C_i))
=\prod_{i=1}^N\mu_{\theta,i}(C_i\mid s,v).
\]
Borel rectangles form a generating $\pi$-system for the finite product Borel sigma algebra. Uniqueness of probability measures agreeing on that system proves Eq.~\eqref{eq:conditional-product}.

The complete candidate is a deterministic measurable function of its complete noise array. Applying the same function to independent, identically distributed arrays proves the assertion about candidate slots.

Shared parameters and state-derived context are fixed throughout the argument. Masking and coordinate clipping are already incorporated in each $T_i$, so the conclusion includes degenerate row laws and atoms on masked coordinates or action boundaries. Dependence between time coordinates within one row is compatible with the product law across rows.\hfill$\square$

\subsection{Proof of Proposition~\ref{prop:critic}}
\label{app:prop3}
A consistent arm relabeling reorders the outputs of the shared arm encoder $\eta_u^{(e)}$ and shared directed-pair encoder $\zeta_u^{(e)}$. Their means and coordinatewise maxima remain unchanged. The global record $c_t$ and scalar $N$ are fixed by relabeling, so the ordered summary $z_u^{(e)}$ and its scalar output remain unchanged, giving Eq.~\eqref{eq:critic-invariance}.\hfill$\square$

\subsection{Proof of Lemma~\ref{lem:selection-score}}
\label{app:lemma1}
The component weights $\lambda_u$ and the ensemble reducer $\mathcal A_e$ are fixed and do not depend on the arm labels, so Proposition~\ref{prop:critic} gives $\widetilde Q_u(P_\sigma s,P_\sigma A)=\widetilde Q_u(s,A)$ for every component and hence $Q_{\mathrm{tot}}(P_\sigma s,P_\sigma A)=Q_{\mathrm{tot}}(s,A)$ in Eq.~\eqref{eq:total-q}. The per-arm effort of Eq.~\eqref{eq:per-arm-selection-effort} depends only on the arm's own action row and on the common prefix $v$, so $\bar e_{i,v}(P_\sigma A)=\bar e_{\sigma^{-1}(i),v}(A)$. The variance and the minimum over arms in Eq.~\eqref{eq:selection-bias} are symmetric functions of the multiset of efforts, which gives $b_v(P_\sigma A)=b_v(A)$. Adding the two terms proves Eq.~\eqref{eq:invariant-selection-score}. The score is a composition of measurable critic networks, the measurable reducer, fixed weights, and the continuous bias, so it is finite and measurable.\hfill$\square$

\subsection{Proof of Theorem~\ref{thm:selected}}
\label{app:thm1}
Proposition~\ref{prop:equivariance} maps the candidate in each fixed slot $m$ to its relabeled version. Score invariance leaves the ordered score vector unchanged, and the smallest-index tie rule preserves $m^*$. Applying Proposition~\ref{prop:equivariance} to that selected slot proves Eq.~\eqref{eq:selected-controller-equivariance}, including when several candidate scores coincide.\hfill$\square$

\subsection{Proof of Corollary~\ref{cor:distributional}}
\label{app:cor1}
Let $\mathcal E$ denote the complete array of candidate noises. The joint-law premise gives $P_\sigma\mathcal E\overset{d}{=}\mathcal E$ under the same sampling law at the two states. The selected-proposal map is measurable in the noise because each candidate is a measurable function of its noise array (\ref{app:prop2}), the score is measurable (\ref{app:lemma1}), and the smallest-index maximizer is a measurable function of the score vector. Applying the pathwise identity of Theorem~\ref{thm:selected} therefore gives
\[
\Pi_M(P_\sigma s,\mathcal E;v)
\overset{d}{=}
P_\sigma\Pi_M(s,\mathcal E;v),
\]
which is the distributional claim.\hfill$\square$

\subsection{Atomless special case of the selection law}
\label{app:selection-law}
If the score law in Remark~\ref{rem:selection} is atomless, then $F_{s,v}(q^-)=F_{s,v}(q)$, and Eq.~\eqref{eq:selected-chunk-law} reduces to
\[
\frac{\mathrm d\mu_{M,s,v}}{\mathrm d\mu_{s,v}}(A)
=
M F_{s,v}(S(s,A;v))^{M-1}.
\]
This is a Radon--Nikodym density relative to the proposal measure. Score atomlessness suffices for this identity even when the proposal measure is singular.

For a Lebesgue density formula for the maximum score, the additional hypothesis is absolute continuity of the score distribution: if $F_{s,v}$ has density $f_{s,v}$, then
\[
f_{M,s,v}(q)
=
M F_{s,v}(q)^{M-1}f_{s,v}(q)
\]
for Lebesgue-almost every $q$. Atomlessness alone permits singular continuous score distributions. Likewise, a Lebesgue density formula for the selected chunk additionally requires a Lebesgue density for the proposal on the chosen action space. Clipping and masking are compatible with Eqs.~\eqref{eq:best-of-m-cdf}--\eqref{eq:best-of-m-set-bound}. Selection preserves absolute continuity relative to the proposal measure and can induce dependence between selected arm rows.
\FloatBarrier
\section{Implementation details}
\label{app:implementation}
This appendix specifies the observation fields, episode boundaries, reward channels, training schedules, and comparator networks used in Sections~\ref{sec:exp-design} and~\ref{sec:experiments}.

\subsection{Observation fields and dimensions}
\label{app:observation}
The per-arm record of Eq.~\eqref{eq:arm-observation} has proprioceptive, task, and binary status components,
\begin{align}
x^{(i)}_{\mathrm{prop},t}
&=\left[q_t^{(i)},\; \dot q_t^{(i)},\; g_t^{(i)},\; \bar g_t^{(i)}\right] \in \mathbb{R}^{14}, \\
x^{(i)}_{\mathrm{task},t}
&=\bigl[p^{(i)}_{\mathrm{ee},t},\; r^{(i)}_{\mathrm{ee},t},\; p^{(i)}_{\mathrm{obj},t},\; r^{(i)}_{\mathrm{obj},t},\;
p^{(i)}_{\mathrm{obj},t} - p^{(i)}_{\mathrm{ee},t},\;
p_{\mathrm{bin}} - p^{(i)}_{\mathrm{obj},t},\;
p_{\mathrm{bin}} - p^{(i)}_{\mathrm{ee},t},\;
h_t^{(i)}\bigr] \in \mathbb{R}^{24}, \\
x^{(i)}_{\mathrm{stat},t}
&=\left[b^{(i)}_{\mathrm{att},t},\; b^{(i)}_{\mathrm{place},t},\; b^{(i)}_{\mathrm{lift},t}\right] \in \{0,1\}^{3}.
\end{align}
Here $q_t^{(i)}$ and $\dot q_t^{(i)}$ are the six joint positions and velocities, $g_t^{(i)}$ is the gripper state, $\bar g_t^{(i)}$ is the previous gripper command, $p^{(i)}_{\mathrm{ee},t}\in\mathbb{R}^{3}$ is the end-effector position and $r^{(i)}_{\mathrm{ee},t}\in\mathbb{R}^{4}$ its unit-quaternion orientation, $p^{(i)}_{\mathrm{obj},t}\in\mathbb{R}^{3}$ and $r^{(i)}_{\mathrm{obj},t}\in\mathbb{R}^{4}$ are the object position and unit-quaternion orientation, $p_{\mathrm{bin}}\in\mathbb{R}^{3}$ is the bin position, $h_t^{(i)}$ is the lift height relative to reset, and the binary flags indicate whether arm $i$'s object is attached to the gripper, placed, and lifted.

The base arm-record width is therefore $p=41$. The controlled critic comparison appends five six-dimensional joint-difference vectors to task waypoints, adding $30$ task-input values and giving $p=71$; these features preserve arm-row correspondence and provide the same additional task information to both compared critics. Base poses and mounting transforms are absent from the arm record, so mounting effects enter through joint states and world-frame end-effector and object relationships. With the four-dimensional directed-pair records and the four global values of Eq.~\eqref{eq:global-feature}, the centralized observation has width $Np+4N(N-1)+4$, giving $94$, $151$, and $216$ for base records at $N\in\{2,3,4\}$, and $336$ for waypoint-augmented records at $N=4$. Table~\ref{tab:notation-dimensions} lists the record and embedding widths.

An arm action consists of six normalized joint increments and one gripper command. The simulator rescales the joint subvector by a fixed factor before joint integration and maps the final scalar to a gripper open--close target. With $N=4$ and $h=4$, the joint primitive action has width $28$ and the chunk has width $112$. A fixed coordinate permutation $\mathcal R$ converts the time-major chunk to an $N\times7h$ array, preserving each arm's commands across time.

\begin{table}[!t]
\caption{\textbf{Record and embedding dimensions:} The pooled joint actor and the factorized actor use separate parameters; their arm descriptors have different widths, while their directed-pair descriptors share the listed width.}
\label{tab:notation-dimensions}
\centering\small
\begin{tabular}{lr}
\toprule
Quantity & Width\\
\midrule
Base arm record & $41$\\
Waypoint-augmented arm record & $71$\\
Proprioceptive embedding & $64$\\
Task embedding & $64$\\
Pooled joint actor arm descriptor & $256$\\
Factorized actor arm descriptor & $128$\\
Directed-pair descriptor & $64$\\
Pooled joint actor latent & $256$\\
Factorized actor team context & $256$\\
Primitive command per arm & $7$\\
Chunk row per arm & $7h$\\
\bottomrule
\end{tabular}
\end{table}

\subsection{Episode boundaries and masking variants}
\label{app:masking}
The stored continuation $c_t^+\in\{0,1\}$ equals zero at stage success and collision and one otherwise. An episode terminates at the curriculum objective, an arm--arm collision, or the fixed cap. A curriculum success below the full team count is an absorbing boundary for that stage; the required count and normalized time remaining make this stage-conditional finite-horizon state explicit. A generation prefix $v$ is fixed from information available before fresh proposal noise is drawn, whereas the replay prefix $w$ of Eq.~\eqref{eq:chunk-prefix} records the subsequently observed episode end and supplies the valid coordinates for supervised losses and value targets.

\runin{Fully masked implementation}
For a replayed chunk $A$ with replay prefix $w$, training uses the mask $m=w\otimes\mathbf1_{7N}$; with Gaussian noise $\epsilon$ and flow time $\tau\sim\mathcal U(0,1)$, the training inputs are
\begin{equation}
x_1=m\odot\operatorname{vec}(A),\quad x_0=m\odot\epsilon,\quad
x_\tau=m\odot[(1-\tau)x_0+\tau x_1],\quad v^\star=m\odot(x_1-x_0).
\end{equation}
The predicted velocity is $\hat v=m\odot F_\theta(s,x_\tau,\tau)$. For a batch of $B$ chunks, the loss is
\begin{equation}
\mathcal L_{\mathrm{flow}}=
\frac{\sum_{b=1}^{B}\sum_{k=0}^{h-1}w_{b,k}\|\hat v_{b,k}-v^\star_{b,k}\|_2^2}
{(7N)\max(1,\sum_{b=1}^{B}\sum_{k=0}^{h-1}w_{b,k})}.
\label{eq:app-flow-loss}
\end{equation}
Generation masks the noise, every Euler state, the projected output, the critic inputs, and the selection bias. Stored samples also zero invalid coordinates, and sampled windows contain consecutive transitions of one episode throughout their valid prefix. Changing the pre-mask contents of an invalid suffix therefore leaves the loss, candidate scores, selected valid coordinates, and target unchanged. This implementation is used in every run of the controlled critic comparison, including its flat-critic runs, and in the numerical equivariance check; it stores zero continuation at the fixed episode cap, so value targets at the cap carry no bootstrap term.

\runin{Partially masked implementation}
The actor-path scaling study, cube task, component study, and robustness sweep multiply the per-coordinate squared flow error by the replay prefix $w_{b,k}$ and average over the fixed $Bh(7N)$ tensor. Execution and target candidates span all $h$ slots ($v_t=v_t^+=\mathbf1$), and environment termination stops execution at the episode boundary. The replay prefix weights rewards and flow error and locates the bootstrap state, while the critic input and flow interpolation retain stored suffix rows. For the cube-task and component-study policies, the replay prefix also ends at the fixed cap, and value targets there bootstrap from the state reached at the cap. For the mixed-object scaling-study policies, the replay prefix ends only at stage success or collision, so a replay window that reaches the cap takes its remaining rewards, flow targets, and bootstrap state from the next stored episode. Relabeling symmetry and suffix isolation have separate premises: partial masking preserves row-relabeling symmetry because its operations commute with the permutation, while suffix isolation additionally requires valid coordinates to be independent of invalid suffix contents (Table~\ref{tab:guarantee-coverage}).

\subsection{Reward channels}
\label{app:rewards}
The dense task, coordination, and safety channels train separate chunk critics. With $n_t^{\mathrm{place}}$ the placed-object count and $n_t^{\mathrm{req}}$ the curriculum requirement, the task reward is
\begin{align}
r_t^{\mathrm{task}}
={}&\sum_{i=1}^{N}\Bigl[\alpha_p\Delta d_t^{\mathrm{bin},(i)}
+\alpha_r\Delta d_t^{\mathrm{reach},(i)}
+\alpha_h\Delta h_t^{(i)}
+\beta_g\mathbb I[\text{new grasp}_i]
+\beta_l\mathbb I[\text{first lift}_i]
+\beta_p\mathbb I[\text{new placement}_i]\Bigr]\nonumber\\
&+\beta_c n_t^{\mathrm{req}}\mathbb I[n_t^{\mathrm{place}}\ge n_t^{\mathrm{req}}]
+\beta_f\mathbb I[n_t^{\mathrm{place}}=N].
\label{eq:task-reward}
\end{align}
For arm $i$, $\Delta d_t^{\mathrm{bin},(i)}$ is object-to-bin progress, $\Delta d_t^{\mathrm{reach},(i)}$ is end-effector-to-object progress, and $\Delta h_t^{(i)}$ is lift-height progress. Each per-step progress increment is clipped to $\pm0.05$\,m ($\pm0.03$\,m for lift) before weighting. The coefficients are $(\alpha_p,\alpha_r,\alpha_h)=(1.5,0.3,0.8)$ and $(\beta_g,\beta_l,\beta_p,\beta_c,\beta_f)=(0.8,0.6,2.5,4.0,10)$.

The coordination reward is
\begin{equation}
r_t^{\mathrm{coord}}
=\beta_{\mathrm{par}}\max(0,n_t^{\mathrm{active}}-1)
+\beta_{\mathrm{bal}}\max\!\Bigl(0,
\min_i\Delta d_t^{\mathrm{bin},(i)}
+\min_i\Delta d_t^{\mathrm{reach},(i)}
+\tfrac12\min_i\Delta h_t^{(i)}\Bigr),
\label{eq:coord-reward}
\end{equation}
where $n_t^{\mathrm{active}}$ counts arms whose object-to-bin progress exceeds a small positive threshold. The first term favors parallel progress; the minimum in the second term expresses the slowest-arm dependence of full-team success, so an inactive arm reduces the available coordination bonus.

The safety reward is
\begin{equation}
r_t^{\mathrm{safe}}
=\beta_{\mathrm{close}}\sum_{i<j}\mathbb I[d_t^{(i,j)}<d_0]
\frac{d_0-d_t^{(i,j)}}{d_0}
+\beta_{\mathrm{col}}\mathbb I[\text{collision}],
\label{eq:safety-reward}
\end{equation}
where $d_t^{(i,j)}$ is the Euclidean distance between the end effectors of arms $i$ and $j$, $(\beta_{\mathrm{close}},\beta_{\mathrm{col}})=(-0.1,-4.0)$, and $d_0=0.22$\,m. Positive safety critic weights therefore favor chunks with smaller predicted collision and close-approach penalties.

\subsection{Demonstrations, exploration, and curriculum}
\label{app:schedules}
Let $\mathcal D_{\mathrm{off}}$ be the fixed successful-demonstration dataset and $\mathcal B_{\mathrm{on}}$ the online buffer initialized from it. The buffer holds $120{,}000$ transitions; each new transition then overwrites the oldest, starting with the seeded demonstrations, while $\mathcal D_{\mathrm{off}}$ remains fixed. A training sample comes from $\mathcal D_{\mathrm{off}}$ with probability $\beta_{\mathrm{demo}}(u)$ and from $\mathcal B_{\mathrm{on}}$ otherwise. At a training chunk boundary, the controller executes a demonstrator chunk with probability $p_{\mathrm{exp}}(u)$; otherwise it selects a policy chunk and adds Gaussian noise of standard deviation $\sigma_{\mathrm{exp}}(u)$ before clipping. With normalized online progress $p_u=\min(1,m/(M_{\mathrm{ep}}-1))$, where $m$ is the online episode index and $M_{\mathrm{ep}}$ its budget, the schedules are linear,
\begin{equation}
\beta_{\mathrm{demo}}(u)=\beta_0+(\beta_1-\beta_0)p_u,\quad
p_{\mathrm{exp}}(u)=p_0+(p_1-p_0)p_u,\quad
\sigma_{\mathrm{exp}}(u)=\sigma_0+(\sigma_1-\sigma_0)p_u,
\label{eq:linear-schedules}
\end{equation}
where Table~\ref{tab:training-settings} gives the endpoint values of $\beta_{\mathrm{demo}}$ and $p_{\mathrm{exp}}$. Until the buffer overwrites them, the second source also contains demonstration transitions, so $\beta_{\mathrm{demo}}(u)$ is a lower bound on the conditional probability of drawing a demonstration transition. Both sources enter online replay, and evaluation selects policy chunks from the observed state alone. The training records retain the scheduled probabilities; realized expert-chunk injections and the source of each stored transition are outside the logged quantities.

The curriculum starts at $n_{\mathrm{req}}=1$ and advances after the stage-window success fraction reaches $\theta_c=0.8$, with a $100$-episode window and at least $100$ episodes per stage. Object-pose perturbation bounds ramp with $(n_{\mathrm{req}}-1)/(N-1)$ toward final scheduled bounds of $0.02$\,m and $0.10$\,rad. Scaling-study training ended at the second stage, giving realized bounds of at most $0.010$\,m and $0.05$\,rad; its online records contain $12$ third-placement threshold crossings, all during the two-object stage, and no fourth-placement crossing, while the full-team demonstrations cover placements three and four. The factorized cube policies record $300$, $341$, and $300$ stage-four episodes at the three training seeds, the corresponding pooled joint policies record none, and the settings-matched joint and ordered joint controls each record $300$.

\subsection{Comparator networks and the factorized actor layout}
\label{app:comparators}
\begin{figure}[!t]
\centering
\includegraphics[width=0.62\textwidth]{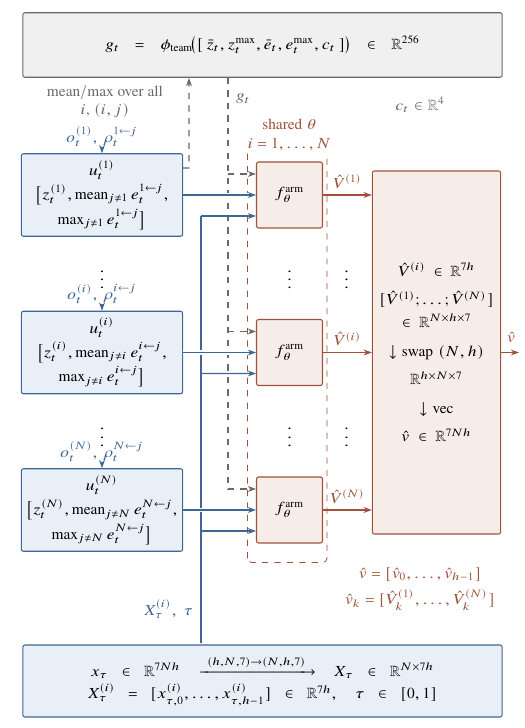}
\caption{\textbf{Factorized actor:} Each shared vector-field call combines an arm's context and evolving action row with the team context; re-indexing the output rows forms the time-major joint action velocity.}
\label{fig:factorized-actor}
\end{figure}

The pooled joint actor and the flat critic have separate state encoders of the same construction. Multilayer perceptrons map each proprioceptive and task record to $k_t^{(i)}=\phi_{\mathrm{kin}}(x_{\mathrm{prop},t}^{(i)})\in\mathbb R^{64}$ and $\tau_t^{(i)}=\phi_{\mathrm{task}}(x_{\mathrm{task},t}^{(i)})\in\mathbb R^{64}$, and form the arm and directed-pair descriptors
\begin{equation}
z_t^{(i)}=\phi_{\mathrm{arm}}([k_t^{(i)},\tau_t^{(i)},x_{\mathrm{stat},t}^{(i)}])\in\mathbb R^{256},\qquad
e_t^{i\leftarrow j}=\phi_{\mathrm{pair}}(\rho_t^{i\leftarrow j})\in\mathbb R^{64}.
\end{equation}
With $\bar z_t$ and $z_t^{\max}$ the mean and coordinatewise maximum of the arm descriptors, and $\bar e_t$ and $e_t^{\max}$ the corresponding summaries over all ordered pairs, the pooled latent is
\begin{equation}
\psi(s_t)=\phi_{\mathrm{fuse}}([\bar z_t,z_t^{\max},\bar e_t,e_t^{\max},c_t])\in\mathbb R^{256}.
\label{eq:fused-state}
\end{equation}
The pooled joint actor flow is $F_{\theta,\mathrm{mono}}(s,x,\tau)=f_\theta^{\mathrm{mono}}(\psi_\pi(s),x,\tau)$, where $\psi_\pi$ is the actor's encoder and $x\in\mathbb R^{7Nh}$ is the evolving chunk; the ordered joint actor additionally receives the complete ordered raw observation. The flat component critic is
\begin{equation}
Q_{u,\mathrm{flat}}^{(e)}(s_t,A_t)
=g_u^{(e)}([\psi_u(s_t),\operatorname{vec}(A_t)]),
\label{eq:critic-forward}
\end{equation}
where $\psi_u$ is the component's pooled encoder and $g_u^{(e)}$ its scalar output network. Pooling before action conditioning removes the explicit correspondence between arm records and action rows; the factorized actor retains it through shared row modules (Fig.~\ref{fig:factorized-actor}). In the factorized actor, the per-arm embeddings $z_t^{(i)}\in\mathbb{R}^{128}$ and directed-pair embeddings $e_t^{i\leftarrow j}\in\mathbb{R}^{64}$ of Eqs.~\eqref{eq:arm-latent}--\eqref{eq:pair-latent} form the arm-local context, and each row $X_\tau^{(i)}$ collects arm $i$'s seven-dimensional command at every chunk offset. Sharing the pair encoder over all $N(N-1)$ ordered pairs keeps its parameter count fixed while the encoding cost grows quadratically with team size.

\subsection{Attachment and placement model}
\label{app:attachment}
The pick-and-place simulator uses proximity-triggered rigid attachment. An unattached, unplaced object attaches when its desired grasp pose has position error below $0.075$\,m and orientation error below $0.6$\,rad relative to its arm's measured end-effector pose and the gripper command exceeds $0.2$; attachment snaps the object to the stored grasp transform, and a command below $-0.2$ releases it. Attachment is polled once after the eight physics substeps of each decision, giving $30$\,Hz polling at $240$\,Hz physics. With $\ell$ and $u$ the bin's axis-aligned bounding-box limits and $x$ the object's base position, an unattached object sets its persistent placement flag when
\begin{equation}
\ell_x\leq x_x\leq u_x,\quad
\ell_y\leq x_y\leq u_y,\quad
x_z\leq u_z+0.15\,\mathrm{m}.
\end{equation}
Full-team success uses the persistent placement flags of every arm. The episode collision predicate checks contact points between distinct arm bodies, including gripper links, once after each decision's eight physics substeps; arm--bin, arm--ground, arm--object, and self contacts are outside that termination predicate.
\FloatBarrier
\section{Complete reaching outcomes}
\label{app:reaching}
This appendix reports every controller's reaching outcome with its interval, the paired outcomes behind Fig.~\ref{fig:reach-paired}, and the validation outcomes used for model selection. Held-out cube configurations use reset identifiers 60000--60079, the cube overlap panel uses 50000--50079, and mixed-object configurations use 20000--20049; the cube overlap identifiers also occur in online training. Tables~\ref{tab:reach-full-1}--\ref{tab:reach-full-3} give the test outcomes, Table~\ref{tab:reach-paired-full} the paired outcomes, Tables~\ref{tab:reach-validation-cube} and~\ref{tab:reach-validation-mixed} the validation outcomes, and Table~\ref{tab:reach-development-mixed} every controller on thirty exploratory mixed-object development configurations (identifiers 300--329).

Validation selects the greatest success count, followed by the fewest collisions, the smallest successful median decision count, and the smallest model index. The selected cube and mixed-object models remain fixed across the respective test panels, so validation outcomes have a selection role and the test panels supply the reported comparison. The demonstrator row is a task-informed reference.

\runin{Simulation settings and timing definitions}
Each decision executes eight physics steps at $240$\,Hz, giving a control period of $8/240$\,s, and joint increments are bounded by $0.08$\,rad. A target entry requires a position error of at most $0.075$\,m and an orientation error of at most $0.6$\,rad. Execution time is the number of executed decisions to first team success multiplied by the control period. For planners, recorded computation is the native path-planning time for the supplied full task-waypoint sequence. The tables give successful-trial medians with exact binomial order-statistic intervals of at least $95\%$ coverage, and the execution-plus-computation median is calculated after adding the two measurements within each successful trial. Learned controllers select each chunk with one proposal-and-selection query, whose latency is measured separately (Section~\ref{sec:compute}).

\runin{Paired outcomes}
Each paired row joins controllers by the initial-configuration identifier, so paired trials share the same recorded scene geometry. The contingency cells report both controllers succeeding, CC-MAC alone succeeding, the comparator alone succeeding, and both failing.

\begin{table*}[!t]
\centering\small\setlength{\tabcolsep}{3.0pt}\renewcommand{\arraystretch}{1.15}
\caption{\textbf{Mixed objects reaching outcomes and successful completion times:} Wilson $95\%$ intervals accompany rates; exact binomial $95\%$ intervals accompany successful medians. Online denotes planning or inference. Dashes indicate zero successes; NR denotes unrecorded computation. Bold counts identify the highest success and lowest collision rates among the compared controllers; the demonstrator row is a task-informed reference.}
\label{tab:reach-full-1}
\begin{tabular}{lcccccc}
\toprule
Controller & \shortstack{Success $\uparrow$\\$k/n$ [Wilson $95\%$]} & \shortstack{Collisions $\downarrow$\\$k/n$ [Wilson $95\%$]} & Decisions $\downarrow$ & Execution (s) $\downarrow$ & Online (s) $\downarrow$ & Total (s) $\downarrow$\\
\midrule
\textbf{CC-MAC} & \cellstack{$46/50$ (92.0\%)\\{\scriptsize[81.2--96.8]}} & \cellstack{$\mathbf{0/50}$\\{\scriptsize[0.0--7.1]}} & \cellstack{92\\{\scriptsize[92--93]}} & \cellstack{3.07\\{\scriptsize[3.07--3.10]}} & \textit{NR} & \textit{NR}\\
Pooled joint & \cellstack{$36/50$ (72.0\%)\\{\scriptsize[58.3--82.5]}} & \cellstack{$3/50$\\{\scriptsize[2.1--16.2]}} & \cellstack{97.5\\{\scriptsize[95--99]}} & \cellstack{3.25\\{\scriptsize[3.17--3.30]}} & \textit{NR} & \textit{NR}\\
Ha et al. & \cellstack{$0/50$ (0.0\%)\\{\scriptsize[0.0--7.1]}} & \cellstack{$1/50$\\{\scriptsize[0.4--10.5]}} & --- & --- & --- & ---\\
\midrule
Uncoordinated & \cellstack{$\mathbf{47/50}$ (94.0\%)\\{\scriptsize[83.8--97.9]}} & \cellstack{$\mathbf{0/50}$\\{\scriptsize[0.0--7.1]}} & \cellstack{93\\{\scriptsize[92--94]}} & \cellstack{3.10\\{\scriptsize[3.07--3.13]}} & \cellstack{2.12\\{\scriptsize[2.05--2.18]}} & \cellstack{5.22\\{\scriptsize[5.14--5.30]}}\\
Priority & \cellstack{$45/50$ (90.0\%)\\{\scriptsize[78.6--95.7]}} & \cellstack{$\mathbf{0/50}$\\{\scriptsize[0.0--7.1]}} & \cellstack{93\\{\scriptsize[92--94]}} & \cellstack{3.10\\{\scriptsize[3.07--3.13]}} & \cellstack{58.24\\{\scriptsize[57.47--58.64]}} & \cellstack{61.33\\{\scriptsize[60.56--61.80]}}\\
Composite & \cellstack{$30/50$ (60.0\%)\\{\scriptsize[46.2--72.4]}} & \cellstack{$\mathbf{0/50}$\\{\scriptsize[0.0--7.1]}} & \cellstack{120\\{\scriptsize[120--122]}} & \cellstack{4.00\\{\scriptsize[4.00--4.07]}} & \cellstack{5.80\\{\scriptsize[5.73--5.90]}} & \cellstack{9.86\\{\scriptsize[9.73--9.96]}}\\
Straight-line & \cellstack{$44/50$ (88.0\%)\\{\scriptsize[76.2--94.4]}} & \cellstack{$\mathbf{0/50}$\\{\scriptsize[0.0--7.1]}} & \cellstack{93\\{\scriptsize[92--94]}} & \cellstack{3.10\\{\scriptsize[3.07--3.13]}} & \cellstack{0.01\\{\scriptsize[0.01--0.01]}} & \cellstack{3.11\\{\scriptsize[3.07--3.14]}}\\
\midrule
Demonstrator & \cellstack{$48/50$ (96.0\%)\\{\scriptsize[86.5--98.9]}} & \cellstack{$1/50$\\{\scriptsize[0.4--10.5]}} & \cellstack{90.5\\{\scriptsize[90--91]}} & \cellstack{3.02\\{\scriptsize[3.00--3.03]}} & \textit{NR} & \textit{NR}\\
\bottomrule
\end{tabular}
\end{table*}

\begin{table*}[!t]
\centering\small\setlength{\tabcolsep}{3.0pt}\renewcommand{\arraystretch}{1.10}
\caption{\textbf{Cube reaching outcomes and successful completion times:} Wilson $95\%$ intervals accompany rates; exact binomial $95\%$ intervals accompany successful medians. Online denotes planning or inference. Dashes indicate zero successes; NR denotes unrecorded computation. Bold counts identify the highest success and lowest collision rates among the compared controllers; the demonstrator row is a task-informed reference.}
\label{tab:reach-full-2}
\begin{tabular}{lcccccc}
\toprule
Controller & \shortstack{Success $\uparrow$\\$k/n$ [Wilson $95\%$]} & \shortstack{Collisions $\downarrow$\\$k/n$ [Wilson $95\%$]} & Decisions $\downarrow$ & Execution (s) $\downarrow$ & Online (s) $\downarrow$ & Total (s) $\downarrow$\\
\midrule
\textbf{CC-MAC} & \cellstack{$59/80$ (73.8\%)\\{\scriptsize[63.2--82.1]}} & \cellstack{$3/80$\\{\scriptsize[1.3--10.5]}} & \cellstack{117\\{\scriptsize[114--119]}} & \cellstack{3.90\\{\scriptsize[3.80--3.97]}} & \textit{NR} & \textit{NR}\\
Pooled joint & \cellstack{$28/80$ (35.0\%)\\{\scriptsize[25.5--45.9]}} & \cellstack{$2/80$\\{\scriptsize[0.7--8.7]}} & \cellstack{125.5\\{\scriptsize[118--136]}} & \cellstack{4.18\\{\scriptsize[3.93--4.53]}} & \textit{NR} & \textit{NR}\\
Ordered joint & \cellstack{$32/80$ (40.0\%)\\{\scriptsize[30.0--51.0]}} & \cellstack{$6/80$\\{\scriptsize[3.5--15.4]}} & \cellstack{147.5\\{\scriptsize[129--163]}} & \cellstack{4.92\\{\scriptsize[4.30--5.43]}} & \textit{NR} & \textit{NR}\\
Ha et al. & \cellstack{$0/80$ (0.0\%)\\{\scriptsize[0.0--4.6]}} & \cellstack{$50/80$\\{\scriptsize[51.5--72.3]}} & --- & --- & --- & ---\\
\midrule
Uncoordinated & \cellstack{$\mathbf{76/80}$ (95.0\%)\\{\scriptsize[87.8--98.0]}} & \cellstack{$\mathbf{0/80}$\\{\scriptsize[0.0--4.6]}} & \cellstack{100.5\\{\scriptsize[79--121]}} & \cellstack{3.35\\{\scriptsize[2.63--4.03]}} & \cellstack{4.50\\{\scriptsize[4.39--4.66]}} & \cellstack{7.93\\{\scriptsize[7.29--8.65]}}\\
Priority & \cellstack{$71/80$ (88.8\%)\\{\scriptsize[80.0--94.0]}} & \cellstack{$\mathbf{0/80}$\\{\scriptsize[0.0--4.6]}} & \cellstack{80\\{\scriptsize[79--92]}} & \cellstack{2.67\\{\scriptsize[2.63--3.07]}} & \cellstack{40.70\\{\scriptsize[39.99--41.36]}} & \cellstack{43.99\\{\scriptsize[43.08--44.66]}}\\
Composite & \cellstack{$39/80$ (48.8\%)\\{\scriptsize[38.1--59.5]}} & \cellstack{$\mathbf{0/80}$\\{\scriptsize[0.0--4.6]}} & \cellstack{91\\{\scriptsize[90--93]}} & \cellstack{3.03\\{\scriptsize[3.00--3.10]}} & \cellstack{23.84\\{\scriptsize[23.02--24.37]}} & \cellstack{27.08\\{\scriptsize[26.55--28.12]}}\\
Straight-line & \cellstack{$42/80$ (52.5\%)\\{\scriptsize[41.7--63.1]}} & \cellstack{$\mathbf{0/80}$\\{\scriptsize[0.0--4.6]}} & \cellstack{238\\{\scriptsize[217--264]}} & \cellstack{7.93\\{\scriptsize[7.23--8.80]}} & \cellstack{0.01\\{\scriptsize[0.01--0.01]}} & \cellstack{7.94\\{\scriptsize[7.24--8.81]}}\\
\midrule
Flow-BC & \cellstack{$75/80$ (93.8\%)\\{\scriptsize[86.2--97.3]}} & \cellstack{$\mathbf{0/80}$\\{\scriptsize[0.0--4.6]}} & \cellstack{116\\{\scriptsize[114--117]}} & \cellstack{3.87\\{\scriptsize[3.80--3.90]}} & \textit{NR} & \textit{NR}\\
\midrule
Demonstrator & \cellstack{$79/80$ (98.8\%)\\{\scriptsize[93.3--99.8]}} & \cellstack{$0/80$\\{\scriptsize[0.0--4.6]}} & \cellstack{117\\{\scriptsize[116--118]}} & \cellstack{3.90\\{\scriptsize[3.87--3.93]}} & \textit{NR} & \textit{NR}\\
\bottomrule
\end{tabular}
\end{table*}

\begin{table*}[!t]
\centering\small\setlength{\tabcolsep}{3.0pt}\renewcommand{\arraystretch}{1.10}
\caption{\textbf{Cube overlap reaching outcomes and successful completion times:} Wilson $95\%$ intervals accompany rates; exact binomial $95\%$ intervals accompany successful medians. Online denotes planning or inference. Dashes indicate zero successes; NR denotes unrecorded computation. Bold counts identify the highest success and lowest collision rates among the compared controllers; the demonstrator row is a task-informed reference.}
\label{tab:reach-full-3}
\begin{tabular}{lcccccc}
\toprule
Controller & \shortstack{Success $\uparrow$\\$k/n$ [Wilson $95\%$]} & \shortstack{Collisions $\downarrow$\\$k/n$ [Wilson $95\%$]} & Decisions $\downarrow$ & Execution (s) $\downarrow$ & Online (s) $\downarrow$ & Total (s) $\downarrow$\\
\midrule
\textbf{CC-MAC} & \cellstack{$59/80$ (73.8\%)\\{\scriptsize[63.2--82.1]}} & \cellstack{$1/80$\\{\scriptsize[0.2--6.7]}} & \cellstack{116\\{\scriptsize[114--117]}} & \cellstack{3.87\\{\scriptsize[3.80--3.90]}} & \textit{NR} & \textit{NR}\\
Pooled joint & \cellstack{$25/80$ (31.3\%)\\{\scriptsize[22.2--42.1]}} & \cellstack{$5/80$\\{\scriptsize[2.7--13.8]}} & \cellstack{123\\{\scriptsize[117--129]}} & \cellstack{4.10\\{\scriptsize[3.90--4.30]}} & \textit{NR} & \textit{NR}\\
Ordered joint & \cellstack{$28/80$ (35.0\%)\\{\scriptsize[25.5--45.9]}} & \cellstack{$1/80$\\{\scriptsize[0.2--6.7]}} & \cellstack{139.5\\{\scriptsize[129--148]}} & \cellstack{4.65\\{\scriptsize[4.30--4.93]}} & \textit{NR} & \textit{NR}\\
Ha et al. & \cellstack{$0/80$ (0.0\%)\\{\scriptsize[0.0--4.6]}} & \cellstack{$50/80$\\{\scriptsize[51.5--72.3]}} & --- & --- & --- & ---\\
\midrule
Uncoordinated & \cellstack{$71/80$ (88.8\%)\\{\scriptsize[80.0--94.0]}} & \cellstack{$\mathbf{0/80}$\\{\scriptsize[0.0--4.6]}} & \cellstack{118\\{\scriptsize[94--137]}} & \cellstack{3.93\\{\scriptsize[3.13--4.57]}} & \cellstack{4.42\\{\scriptsize[4.20--4.64]}} & \cellstack{8.33\\{\scriptsize[7.80--8.91]}}\\
Priority & \cellstack{$\mathbf{74/80}$ (92.5\%)\\{\scriptsize[84.6--96.5]}} & \cellstack{$\mathbf{0/80}$\\{\scriptsize[0.0--4.6]}} & \cellstack{82\\{\scriptsize[79--110]}} & \cellstack{2.73\\{\scriptsize[2.63--3.67]}} & \cellstack{41.14\\{\scriptsize[40.58--41.40]}} & \cellstack{44.91\\{\scriptsize[44.18--45.52]}}\\
Composite & \cellstack{$29/80$ (36.3\%)\\{\scriptsize[26.6--47.2]}} & \cellstack{$\mathbf{0/80}$\\{\scriptsize[0.0--4.6]}} & \cellstack{91\\{\scriptsize[90--93]}} & \cellstack{3.03\\{\scriptsize[3.00--3.10]}} & \cellstack{25.01\\{\scriptsize[24.35--25.71]}} & \cellstack{28.25\\{\scriptsize[27.46--28.99]}}\\
Straight-line & \cellstack{$37/80$ (46.3\%)\\{\scriptsize[35.7--57.1]}} & \cellstack{$\mathbf{0/80}$\\{\scriptsize[0.0--4.6]}} & \cellstack{274\\{\scriptsize[208--338]}} & \cellstack{9.13\\{\scriptsize[6.93--11.27]}} & \cellstack{0.01\\{\scriptsize[0.01--0.01]}} & \cellstack{9.14\\{\scriptsize[6.94--11.27]}}\\
\midrule
Flow-BC & \cellstack{$\mathbf{74/80}$ (92.5\%)\\{\scriptsize[84.6--96.5]}} & \cellstack{$\mathbf{0/80}$\\{\scriptsize[0.0--4.6]}} & \cellstack{115\\{\scriptsize[114--116]}} & \cellstack{3.83\\{\scriptsize[3.80--3.87]}} & \textit{NR} & \textit{NR}\\
\midrule
Demonstrator & \cellstack{$80/80$ (100.0\%)\\{\scriptsize[95.4--100.0]}} & \cellstack{$0/80$\\{\scriptsize[0.0--4.6]}} & \cellstack{116\\{\scriptsize[115--117]}} & \cellstack{3.87\\{\scriptsize[3.83--3.90]}} & \textit{NR} & \textit{NR}\\
\bottomrule
\end{tabular}
\end{table*}

\begin{table*}[!t]
\centering\small\setlength{\tabcolsep}{5pt}
\caption{\textbf{Paired reaching outcomes identify complementary successes:} Each row compares identical initial configurations. The two exclusive columns count configurations solved by one controller, and the shared columns count joint successes and joint failures. The demonstrator is a separate reference in the full outcome tables.}
\label{tab:reach-paired-full}
\begin{tabular}{llrrrrr}
\toprule
Task & Comparator & Both succeed & CC-MAC alone & Comparator alone & Both fail & Paired $n$\\
\midrule
Mixed objects & Pooled joint & 35 & 11 & 1 & 3 & 50\\
Mixed objects & Ha et al. & 0 & 46 & 0 & 4 & 50\\
Mixed objects & Uncoordinated & 44 & 2 & 3 & 1 & 50\\
Mixed objects & Priority & 42 & 4 & 3 & 1 & 50\\
Mixed objects & Composite & 28 & 18 & 2 & 2 & 50\\
Mixed objects & Straight-line & 42 & 4 & 2 & 2 & 50\\
\midrule
Cube & Pooled joint & 19 & 40 & 9 & 12 & 80\\
Cube & Ordered joint & 22 & 37 & 10 & 11 & 80\\
Cube & Ha et al. & 0 & 59 & 0 & 21 & 80\\
Cube & Uncoordinated & 56 & 3 & 20 & 1 & 80\\
Cube & Priority & 53 & 6 & 18 & 3 & 80\\
Cube & Composite & 28 & 31 & 11 & 10 & 80\\
Cube & Straight-line & 33 & 26 & 9 & 12 & 80\\
Cube & Flow-BC & 55 & 4 & 20 & 1 & 80\\
\midrule
Cube overlap & Pooled joint & 18 & 41 & 7 & 14 & 80\\
Cube overlap & Ordered joint & 20 & 39 & 8 & 13 & 80\\
Cube overlap & Ha et al. & 0 & 59 & 0 & 21 & 80\\
Cube overlap & Uncoordinated & 52 & 7 & 19 & 2 & 80\\
Cube overlap & Priority & 55 & 4 & 19 & 2 & 80\\
Cube overlap & Composite & 23 & 36 & 6 & 15 & 80\\
Cube overlap & Straight-line & 28 & 31 & 9 & 12 & 80\\
Cube overlap & Flow-BC & 55 & 4 & 19 & 2 & 80\\
\bottomrule
\end{tabular}
\end{table*}
\begin{table*}[!t]
\centering\small\setlength{\tabcolsep}{3pt}\renewcommand{\arraystretch}{1.15}
\caption{\textbf{Cube validation outcomes:} Wilson $95\%$ intervals accompany rates; exact binomial $95\%$ intervals accompany successful medians. Letters distinguish trained models; asterisks mark the selected model. Online denotes planning or inference. Dashes indicate zero successes; NR denotes unrecorded computation.}
\label{tab:reach-validation-cube}
\begin{tabular}{lcccccc}
\toprule
Controller & \shortstack{Success $\uparrow$\\$k/n$ [Wilson $95\%$]} & \shortstack{Collisions $\downarrow$\\$k/n$ [Wilson $95\%$]} & Decisions $\downarrow$ & Execution (s) $\downarrow$ & Online (s) $\downarrow$ & Total (s) $\downarrow$\\
\midrule
CC-MAC model A & \cellstack{$19/80$\\{\scriptsize[15.8--34.1]}} & \cellstack{$0/80$\\{\scriptsize[0.0--4.6]}} & \cellstack{111\\{\scriptsize[107--119]}} & \cellstack{3.70\\{\scriptsize[3.57--3.97]}} & \textit{NR} & \textit{NR}\\
CC-MAC model B & \cellstack{$8/80$\\{\scriptsize[5.2--18.5]}} & \cellstack{$23/80$\\{\scriptsize[20.0--39.5]}} & \cellstack{120\\{\scriptsize[115--126]}} & \cellstack{4.00\\{\scriptsize[3.83--4.20]}} & \textit{NR} & \textit{NR}\\
CC-MAC model C $\ast$ & \cellstack{$62/80$\\{\scriptsize[67.2--85.3]}} & \cellstack{$3/80$\\{\scriptsize[1.3--10.5]}} & \cellstack{115\\{\scriptsize[114--119]}} & \cellstack{3.83\\{\scriptsize[3.80--3.97]}} & \textit{NR} & \textit{NR}\\
Pooled joint model A $\ast$ & \cellstack{$24/80$\\{\scriptsize[21.1--40.8]}} & \cellstack{$6/80$\\{\scriptsize[3.5--15.4]}} & \cellstack{124.5\\{\scriptsize[119--131]}} & \cellstack{4.15\\{\scriptsize[3.97--4.37]}} & \textit{NR} & \textit{NR}\\
Pooled joint model B & \cellstack{$24/80$\\{\scriptsize[21.1--40.8]}} & \cellstack{$8/80$\\{\scriptsize[5.2--18.5]}} & \cellstack{131\\{\scriptsize[123--142]}} & \cellstack{4.37\\{\scriptsize[4.10--4.73]}} & \textit{NR} & \textit{NR}\\
Pooled joint model C & \cellstack{$0/80$\\{\scriptsize[0.0--4.6]}} & \cellstack{$9/80$\\{\scriptsize[6.0--20.0]}} & --- & --- & --- & ---\\
Ordered joint model A $\ast$ & \cellstack{$37/80$\\{\scriptsize[35.7--57.1]}} & \cellstack{$2/80$\\{\scriptsize[0.7--8.7]}} & \cellstack{138\\{\scriptsize[127--150]}} & \cellstack{4.60\\{\scriptsize[4.23--5.00]}} & \textit{NR} & \textit{NR}\\
Ordered joint model B & \cellstack{$0/80$\\{\scriptsize[0.0--4.6]}} & \cellstack{$43/80$\\{\scriptsize[42.9--64.3]}} & --- & --- & --- & ---\\
Ordered joint model C & \cellstack{$4/80$\\{\scriptsize[2.0--12.2]}} & \cellstack{$52/80$\\{\scriptsize[54.1--74.5]}} & \cellstack{144\\{\scriptsize[0--$\infty$]}} & \cellstack{4.80\\{\scriptsize[0--$\infty$]}} & \textit{NR} & \textit{NR}\\
Ha et al. & \cellstack{$0/80$\\{\scriptsize[0.0--4.6]}} & \cellstack{$44/80$\\{\scriptsize[44.1--65.4]}} & --- & --- & --- & ---\\
\midrule
Uncoordinated & \cellstack{$73/80$\\{\scriptsize[83.0--95.7]}} & \cellstack{$0/80$\\{\scriptsize[0.0--4.6]}} & \cellstack{112\\{\scriptsize[81--137]}} & \cellstack{3.73\\{\scriptsize[2.70--4.57]}} & \cellstack{4.33\\{\scriptsize[4.21--4.54]}} & \cellstack{8.13\\{\scriptsize[7.54--8.78]}}\\
Priority & \cellstack{$76/80$\\{\scriptsize[87.8--98.0]}} & \cellstack{$0/80$\\{\scriptsize[0.0--4.6]}} & \cellstack{80.5\\{\scriptsize[79--104]}} & \cellstack{2.68\\{\scriptsize[2.63--3.47]}} & \cellstack{42.22\\{\scriptsize[40.83--43.08]}} & \cellstack{46.01\\{\scriptsize[44.83--46.87]}}\\
Composite & \cellstack{$35/80$\\{\scriptsize[33.4--54.7]}} & \cellstack{$0/80$\\{\scriptsize[0.0--4.6]}} & \cellstack{92\\{\scriptsize[91--94]}} & \cellstack{3.07\\{\scriptsize[3.03--3.13]}} & \cellstack{24.28\\{\scriptsize[23.50--25.79]}} & \cellstack{27.79\\{\scriptsize[27.14--29.61]}}\\
Straight-line & \cellstack{$45/80$\\{\scriptsize[45.3--66.6]}} & \cellstack{$0/80$\\{\scriptsize[0.0--4.6]}} & \cellstack{224\\{\scriptsize[202--259]}} & \cellstack{7.47\\{\scriptsize[6.73--8.63]}} & \cellstack{0.01\\{\scriptsize[0.01--0.01]}} & \cellstack{7.47\\{\scriptsize[6.74--8.64]}}\\
\midrule
Flow-BC model A $\ast$ & \cellstack{$78/80$\\{\scriptsize[91.3--99.3]}} & \cellstack{$2/80$\\{\scriptsize[0.7--8.7]}} & \cellstack{114.5\\{\scriptsize[114--116]}} & \cellstack{3.82\\{\scriptsize[3.80--3.87]}} & \textit{NR} & \textit{NR}\\
Flow-BC model B & \cellstack{$77/80$\\{\scriptsize[89.5--98.7]}} & \cellstack{$0/80$\\{\scriptsize[0.0--4.6]}} & \cellstack{117\\{\scriptsize[117--119]}} & \cellstack{3.90\\{\scriptsize[3.90--3.97]}} & \textit{NR} & \textit{NR}\\
Flow-BC model C & \cellstack{$0/80$\\{\scriptsize[0.0--4.6]}} & \cellstack{$23/80$\\{\scriptsize[20.0--39.5]}} & --- & --- & --- & ---\\
\midrule
Demonstrator & \cellstack{$80/80$\\{\scriptsize[95.4--100.0]}} & \cellstack{$0/80$\\{\scriptsize[0.0--4.6]}} & \cellstack{116\\{\scriptsize[115--117]}} & \cellstack{3.87\\{\scriptsize[3.83--3.90]}} & \textit{NR} & \textit{NR}\\
\bottomrule
\end{tabular}
\end{table*}

\begin{table*}[!t]
\centering\small\setlength{\tabcolsep}{3pt}\renewcommand{\arraystretch}{1.15}
\caption{\textbf{Mixed-object validation outcomes:} Wilson $95\%$ intervals accompany rates; exact binomial $95\%$ intervals accompany successful medians. Letters distinguish trained models; asterisks mark the selected model. Online denotes planning or inference. Dashes indicate zero successes; NR denotes unrecorded computation.}
\label{tab:reach-validation-mixed}
\begin{tabular}{lcccccc}
\toprule
Controller & \shortstack{Success $\uparrow$\\$k/n$ [Wilson $95\%$]} & \shortstack{Collisions $\downarrow$\\$k/n$ [Wilson $95\%$]} & Decisions $\downarrow$ & Execution (s) $\downarrow$ & Online (s) $\downarrow$ & Total (s) $\downarrow$\\
\midrule
CC-MAC model A & \cellstack{$49/50$\\{\scriptsize[89.5--99.6]}} & \cellstack{$0/50$\\{\scriptsize[0.0--7.1]}} & \cellstack{91\\{\scriptsize[91--92]}} & \cellstack{3.03\\{\scriptsize[3.03--3.07]}} & \textit{NR} & \textit{NR}\\
CC-MAC model B $\ast$ & \cellstack{$50/50$\\{\scriptsize[92.9--100.0]}} & \cellstack{$0/50$\\{\scriptsize[0.0--7.1]}} & \cellstack{92\\{\scriptsize[91--93]}} & \cellstack{3.07\\{\scriptsize[3.03--3.10]}} & \textit{NR} & \textit{NR}\\
CC-MAC model C & \cellstack{$50/50$\\{\scriptsize[92.9--100.0]}} & \cellstack{$0/50$\\{\scriptsize[0.0--7.1]}} & \cellstack{93\\{\scriptsize[91--93]}} & \cellstack{3.10\\{\scriptsize[3.03--3.10]}} & \textit{NR} & \textit{NR}\\
Pooled joint model A $\ast$ & \cellstack{$32/50$\\{\scriptsize[50.1--75.9]}} & \cellstack{$0/50$\\{\scriptsize[0.0--7.1]}} & \cellstack{98\\{\scriptsize[97--104]}} & \cellstack{3.27\\{\scriptsize[3.23--3.47]}} & \textit{NR} & \textit{NR}\\
Pooled joint model B & \cellstack{$20/50$\\{\scriptsize[27.6--53.8]}} & \cellstack{$0/50$\\{\scriptsize[0.0--7.1]}} & \cellstack{104\\{\scriptsize[100--106]}} & \cellstack{3.47\\{\scriptsize[3.33--3.53]}} & \textit{NR} & \textit{NR}\\
Pooled joint model C & \cellstack{$27/50$\\{\scriptsize[40.4--67.0]}} & \cellstack{$0/50$\\{\scriptsize[0.0--7.1]}} & \cellstack{98\\{\scriptsize[94--103]}} & \cellstack{3.27\\{\scriptsize[3.13--3.43]}} & \textit{NR} & \textit{NR}\\
Ha et al. & \cellstack{$0/50$\\{\scriptsize[0.0--7.1]}} & \cellstack{$5/50$\\{\scriptsize[4.3--21.4]}} & --- & --- & --- & ---\\
\midrule
Uncoordinated & \cellstack{$45/50$\\{\scriptsize[78.6--95.7]}} & \cellstack{$0/50$\\{\scriptsize[0.0--7.1]}} & \cellstack{93\\{\scriptsize[92--94]}} & \cellstack{3.10\\{\scriptsize[3.07--3.13]}} & \cellstack{1.96\\{\scriptsize[1.90--2.04]}} & \cellstack{5.11\\{\scriptsize[5.02--5.14]}}\\
Priority & \cellstack{$45/50$\\{\scriptsize[78.6--95.7]}} & \cellstack{$0/50$\\{\scriptsize[0.0--7.1]}} & \cellstack{93\\{\scriptsize[92--94]}} & \cellstack{3.10\\{\scriptsize[3.07--3.13]}} & \cellstack{60.77\\{\scriptsize[60.49--61.37]}} & \cellstack{63.92\\{\scriptsize[63.61--64.83]}}\\
Composite & \cellstack{$34/50$\\{\scriptsize[54.2--79.2]}} & \cellstack{$0/50$\\{\scriptsize[0.0--7.1]}} & \cellstack{120\\{\scriptsize[119--122]}} & \cellstack{4.00\\{\scriptsize[3.97--4.07]}} & \cellstack{6.36\\{\scriptsize[6.15--6.66]}} & \cellstack{10.46\\{\scriptsize[10.21--10.68]}}\\
Straight-line & \cellstack{$42/50$\\{\scriptsize[71.5--91.7]}} & \cellstack{$0/50$\\{\scriptsize[0.0--7.1]}} & \cellstack{93\\{\scriptsize[92--94]}} & \cellstack{3.10\\{\scriptsize[3.07--3.13]}} & \cellstack{0.01\\{\scriptsize[0.01--0.01]}} & \cellstack{3.11\\{\scriptsize[3.07--3.14]}}\\
\midrule
Demonstrator & \cellstack{$49/50$\\{\scriptsize[89.5--99.6]}} & \cellstack{$0/50$\\{\scriptsize[0.0--7.1]}} & \cellstack{91\\{\scriptsize[90--92]}} & \cellstack{3.03\\{\scriptsize[3.00--3.07]}} & \textit{NR} & \textit{NR}\\
\bottomrule
\end{tabular}
\end{table*}

\begin{table*}[!t]
\centering\small\setlength{\tabcolsep}{3pt}\renewcommand{\arraystretch}{1.15}
\caption{\textbf{Mixed-object development outcomes:} Wilson $95\%$ intervals accompany rates; exact binomial $95\%$ intervals accompany successful medians. Online denotes planning or inference. Dashes indicate zero successes; NR denotes unrecorded computation.}
\label{tab:reach-development-mixed}
\begin{tabular}{lcccccc}
\toprule
Controller & \shortstack{Success $\uparrow$\\$k/n$ [Wilson $95\%$]} & \shortstack{Collisions $\downarrow$\\$k/n$ [Wilson $95\%$]} & Decisions $\downarrow$ & Execution (s) $\downarrow$ & Online (s) $\downarrow$ & Total (s) $\downarrow$\\
\midrule
CC-MAC & \cellstack{$0/30$\\{\scriptsize[0.0--11.4]}} & \cellstack{$6/30$\\{\scriptsize[9.5--37.3]}} & --- & --- & --- & ---\\
Pooled joint & \cellstack{$0/30$\\{\scriptsize[0.0--11.4]}} & \cellstack{$11/30$\\{\scriptsize[21.9--54.5]}} & --- & --- & --- & ---\\
Ha et al. & \cellstack{$0/30$\\{\scriptsize[0.0--11.4]}} & \cellstack{$16/30$\\{\scriptsize[36.1--69.8]}} & --- & --- & --- & ---\\
\midrule
Uncoordinated & \cellstack{$6/30$\\{\scriptsize[9.5--37.3]}} & \cellstack{$3/30$\\{\scriptsize[3.5--25.6]}} & \cellstack{176.5\\{\scriptsize[102--267]}} & \cellstack{5.88\\{\scriptsize[3.40--8.90]}} & \cellstack{27.16\\{\scriptsize[1.96--39.73]}} & \cellstack{34.38\\{\scriptsize[5.36--45.86]}}\\
Priority & \cellstack{$5/30$\\{\scriptsize[7.3--33.6]}} & \cellstack{$1/30$\\{\scriptsize[0.6--16.7]}} & \cellstack{164\\{\scriptsize[0--$\infty$]}} & \cellstack{5.47\\{\scriptsize[0--$\infty$]}} & \cellstack{86.37\\{\scriptsize[0--$\infty$]}} & \cellstack{91.84\\{\scriptsize[0--$\infty$]}}\\
Composite & \cellstack{$0/30$\\{\scriptsize[0.0--11.4]}} & \cellstack{$2/30$\\{\scriptsize[1.8--21.3]}} & --- & --- & --- & ---\\
Straight-line & \cellstack{$1/30$\\{\scriptsize[0.6--16.7]}} & \cellstack{$3/30$\\{\scriptsize[3.5--25.6]}} & \cellstack{102\\{\scriptsize[0--$\infty$]}} & \cellstack{3.40\\{\scriptsize[0--$\infty$]}} & \cellstack{0.01\\{\scriptsize[0--$\infty$]}} & \cellstack{3.41\\{\scriptsize[0--$\infty$]}}\\
\midrule
Demonstrator & \cellstack{$5/30$\\{\scriptsize[7.3--33.6]}} & \cellstack{$3/30$\\{\scriptsize[3.5--25.6]}} & \cellstack{215\\{\scriptsize[0--$\infty$]}} & \cellstack{7.17\\{\scriptsize[0--$\infty$]}} & \textit{NR} & \textit{NR}\\
\bottomrule
\end{tabular}
\end{table*}
\FloatBarrier
\section{Pick-and-place measurements}
\label{app:pick}
This appendix gives the training-seed uncertainty, the critic-comparison protocol, the candidate-count sweep, and the perturbation and filter settings behind Sections~\ref{sec:ceil}--\ref{sec:robustness}.

\subsection{Training-seed uncertainty}
\label{app:seeds}
The scaling study reports three independent training seeds per configuration, with pooled joint actors at $N\in\{2,3,4\}$ and factorized actors at $N\in\{3,4\}$; each policy has $50$ test episodes, giving $150$ pooled episodes per configuration. The cube-task policies use two disjoint initial-configuration test sets of the training layout with $80$ episodes each, giving $160$ episodes per seed and $480$ per actor path. Pooled Wilson $95\%$ intervals describe episode precision conditional on the trained policies. The seed mean receives a Student $t$ $95\%$ interval with two degrees of freedom, computed from the unrounded per-seed counts; it treats training seeds as independent, approximately normal observations, and its bounds may fall outside $[0,1]$.

Table~\ref{tab:seed-intervals} separates the two scales of uncertainty. The mean factorized-minus-pooled-joint success difference is $0.708$ on the cube task, with seed-paired Student $95\%$ interval $[0.605,0.812]$, and $0.507$ for four-arm scaling, with interval $[0.306,0.707]$. Three-arm scaling gives $0.380$ with interval $[-0.067,0.827]$, so its seed-level interval spans zero while the pooled episode intervals separate.

\begin{table}[!t]
\caption{\textbf{Episode and training-seed uncertainty:} Full-team success gives pooled $k/n$, rate, and Wilson $95\%$ interval beside the Student $95\%$ interval over three training-seed rates.}
\label{tab:seed-intervals}
\centering\small
\begin{tabular}{llcc}
\toprule
Task & System & Pooled $k/n$, rate [Wilson] & Seed mean [Student]\\
\midrule
Cube, $N=4$ & Factorized actor & $390/480$, $0.8125$ [0.775, 0.845] & $0.8125$ [0.584, 1.041]\\
Cube, $N=4$ & Pooled joint actor & $50/480$, $0.1042$ [0.080, 0.135] & $0.1042$ [-0.193, 0.401]\\
Scaling, $N=3$ & Factorized actor & $107/150$, $0.7133$ [0.636, 0.780] & $0.7133$ [0.506, 0.920]\\
Scaling, $N=3$ & Pooled joint actor & $50/150$, $0.3333$ [0.263, 0.412] & $0.3333$ [-0.112, 0.779]\\
Scaling, $N=4$ & Factorized actor & $87/150$, $0.5800$ [0.500, 0.656] & $0.5800$ [0.381, 0.779]\\
Scaling, $N=4$ & Pooled joint actor & $11/150$, $0.0733$ [0.041, 0.127] & $0.0733$ [-0.030, 0.177]\\
Scaling, $N=2$ & Pooled joint actor & $56/150$, $0.3733$ [0.300, 0.453] & $0.3733$ [0.043, 0.704]\\
Critic study & Invariant critic & $435/900$, $0.4833$ [0.451, 0.516] & $0.4833$ [0.293, 0.674]\\
Critic study & Flat critic & $371/900$, $0.4122$ [0.381, 0.445] & $0.4122$ [0.170, 0.655]\\
\bottomrule
\end{tabular}
\end{table}

The component study reports one training seed per control under its stated recipe, and its contrasts are descriptive. The full configuration reaches $147/160$ successes, against $0.100$ for the settings-matched joint actor and $0.413$ for Flow-BC; one-candidate, task-only, and one-step controls range from $0.631$ to $0.731$.

\subsection{Critic comparison protocol}
\label{app:critic}
The controlled critic comparison trains eight policies for $15{,}000$ offline updates on $189$ demonstration scenes. The six principal runs share $M=12$, $K=4$, $h=4$, critic weights $(1.0,1.0,0.9)$, full masking, waypoint-augmented records, and the same three training seeds; the selection-bias coefficients are $(0.12,0.08)$, and the ensemble reducer is the arithmetic mean. Each policy is evaluated on $100$ benchmark scenes (identifiers 300--399) with three policy-noise seeds per scene, giving $300$ episodes per policy and $900$ per critic; the same scenes served the architecture choice. The invariant-minus-flat differences at the three seeds are $29/300$, $12/300$, and $23/300$, with mean $0.0711$, seed-paired Student $95\%$ interval $[-0.000280,0.142503]$, and paired hierarchical-bootstrap interval $[0.0222,0.1178]$; the bootstrap resamples training seeds and scene clusters with each scene's three replicates kept together. Two structural controls at the first seed replace the factorized actor with the ordered joint actor or the four-step chunk with one-step actions. A control enters the critic analysis when it reaches at least $5$ successes in its first $90$ evaluation episodes, a criterion fixed before evaluation: the one-step control qualifies with $7/90$ ($23/300$ overall), and the ordered joint actor records $0/90$ ($1/300$ overall).

\subsection{Candidate-count sweep}
\label{app:candidates}
Table~\ref{tab:candidate-sweep} evaluates the same trained factorized policies with $1$ to $32$ candidates, using evaluation seeds separate from the actor-path scaling comparison. The training setting $M=8$ gives the highest mean at both team sizes, and larger candidate counts give nonmonotonic completion.

\begin{table}[!t]
\caption{\textbf{Candidate-count sweep:} Full-team success of the three- and four-arm factorized policies, with $50$ episodes per training seed for each candidate count.}
\label{tab:candidate-sweep}
\centering\small
\begin{tabular}{lcc}
\toprule
Candidates & $N=3$ & $N=4$\\
\midrule
$M=1$ & $101/150$ ($67.3\%$) & $72/150$ ($48.0\%$)\\
$M=4$ & $105/150$ ($70.0\%$) & $68/150$ ($45.3\%$)\\
$M=8$ & $\mathbf{107/150}$ ($71.3\%$) & $\mathbf{80/150}$ ($53.3\%$)\\
$M=16$ & $101/150$ ($67.3\%$) & $71/150$ ($47.3\%$)\\
$M=32$ & $97/150$ ($64.7\%$) & $76/150$ ($50.7\%$)\\
\bottomrule
\end{tabular}
\end{table}

\subsection{Pose perturbation and separation filter settings}
\label{app:pose-filter}
The pose test fixes each selected policy and evaluates $50$ episodes per training seed at mild $(0.01\,\mathrm{m},0.05\,\mathrm{rad})$, training-level $(0.02\,\mathrm{m},0.10\,\mathrm{rad})$, and hard $(0.05\,\mathrm{m},0.30\,\mathrm{rad})$ position and yaw half-widths of uniform object-pose offsets. Cube perturbation resets use identifiers 50000--50049 for each of the three selected policies, and scaling-policy robustness uses 60000--60049.

The endpoint separation filter predicts each candidate's minimum pairwise end-effector link-frame separation across chunk endpoints in an isolated forward-kinematic copy of the current joint state, assuming exact tracking of the clipped, scaled joint increments. Selection takes the highest-scoring candidate that meets the threshold; when every candidate violates it, selection takes the candidate with the greatest predicted separation and records a fallback. Thresholds are $0$, $0.22$, and $0.33$\,m, with $0$ the pass-through control. Each cube policy uses the first $80$-episode reset set with initial-joint noise $0.04$\,rad, and one scaling policy uses $50$ resets with $0.08$\,rad.

The swept-geometry filter checks distinct robot bodies, carried objects, and their pairs in an isolated kinematic world at the initial state and at the midpoint and endpoint of each primitive joint-target segment. Among admissible candidates it selects the highest value; when every candidate violates the sampled clearance margin, it selects the candidate with the greatest prefix-minimum clearance, executes its first primitive, and replans. Its recorded latency of $357$--$570$\,ms per selection covers candidate prediction and filter selection on the loaded machine.
\FloatBarrier

\bibliographystyle{elsarticle-harv}
\bibliography{refs}
\end{document}